%% file: main.tex
\documentclass{article}

\usepackage[T1]{fontenc}
\usepackage{microtype}
\usepackage{graphicx}
\usepackage{booktabs}
\usepackage{array}
\usepackage{tabularx}
\usepackage{multirow}
\usepackage{enumitem}

\PassOptionsToPackage{hyphens}{url}
\usepackage{hyperref}
\usepackage[preprint]{icml2027}

\usepackage{amsmath}
\usepackage{amssymb}
\usepackage{mathtools}
\usepackage{xcolor}

\definecolor{ztblue}{HTML}{1E5B8A}
\definecolor{ztbluebg}{HTML}{F3F7FA}
\definecolor{ztbrown}{HTML}{8C4A15}
\definecolor{ztborder}{HTML}{CBD5E1}

\newcommand{\casebox}[2]{%
  \par\medskip\noindent
  \fcolorbox{ztblue}{ztbluebg}{%
    \begin{minipage}{\dimexpr\textwidth-2\fboxsep-2\fboxrule\relax}
      \vspace{2pt}
      {\small\textbf{\textcolor{ztblue}{#1}}}\par\vspace{2.5pt}
      \hrule height 0.4pt\vspace{4pt}
      {\footnotesize #2}
      \vspace{2pt}
    \end{minipage}%
  }\par\medskip
}

\newcommand{\fitwidth}[1]{\resizebox{\ifdim\width>\textwidth\textwidth\else\width\fi}{!}{#1}}

\AtBeginDocument{%
  \setlength{\abovedisplayskip}{4pt plus 1pt minus 1pt}%
  \setlength{\belowdisplayskip}{4pt plus 1pt minus 1pt}%
  \setlength{\abovedisplayshortskip}{2.5pt plus 1pt minus 1pt}%
  \setlength{\belowdisplayshortskip}{3pt plus 1pt minus 1pt}%
}
\icmltitlerunning{Is Bias-Free Architecture Really Free?}

\begin{document}

\twocolumn[
  \icmltitle{Is Bias-Free Architecture Really Free?}

  \icmlsetsymbol{corr}{*}

  \begin{icmlauthorlist}
    \icmlauthor{Ke Cheng}{tencent,buaa}
    \icmlauthor{Xin Xu}{tencent,pku}
    \icmlauthor{Bohao Li}{buaa}
    \icmlauthor{Zhisheng Zhong}{hunyuan}
    \icmlauthor{Yue Liu}{tencent}
    \icmlauthor{Jun Zhang}{tencent,corr}
    \icmlauthor{Heng Chang}{thu,corr}
  \end{icmlauthorlist}

  \icmlaffiliation{tencent}{Tencent AMS, China}
  \icmlaffiliation{buaa}{Beihang University, China}
  \icmlaffiliation{pku}{Peking University, China}
  \icmlaffiliation{hunyuan}{Tencent Hunyuan, China}
  \icmlaffiliation{thu}{Tsinghua University, China}

  \icmlcorrespondingauthor{Jun Zhang}{neoxzhang@tencent.com}
  \icmlcorrespondingauthor{Heng Chang}{changh17@tsinghua.org.cn}

  \icmlkeywords{Bias-Free Transformers, Sparse Attention, Chain-of-Thought Reasoning, Mixture-of-Experts, Linear Attention}

  \vskip 0.18in
]

\printAffiliationsAndNotice{First-author contact: Ke Cheng \textless{}ckpassenger@buaa.edu.cn\textgreater{}. \textsuperscript{*}Corresponding authors. }

\begin{abstract}
Modern Transformers omit additive bias parameters (\texttt{bias=False}) and cross-token centering, yet still rely on effective offsets to threshold gates and route signals. These offsets persist as a shared cross-token activation mean with a sharp functional duality: classical Softmax cancels key means while passing value means to calibrate feed-forward gates, and frozen sparse selectors rely on unrotated and low-frequency mean priors to anchor structural context. Newer interfaces, however, turn other components of this shared mean into failure modes---creating periodic blind zones and step-by-step flickering inside rotary Top-$B$ selectors, while exposing virtual attention sinks, dual-bank Softmax, query--key normalization, low-bit linear states, and steep routing or memory gates to common-mode drift. We introduce \textbf{ZeroTrain}, a parameter-free, closed-form entrance projection for streaming KV caches that cancels oscillatory and drift interference without disturbing co-adapted priors, recovering blind zones, improving long-context reasoning accuracy while shortening generation traces on frozen \textbf{Qwen4-35B}, and stabilizing exposed modules across five frontier families. Code is available at \url{https://github.com/ckpassenger/BiasFree}.
\end{abstract}

\input{sections/01_intro}
\input{sections/02_mechanism}
\input{sections/03_method}
\input{sections/04_experiments}
\input{sections/05_conclusion}

\clearpage
\bibliography{references}
\bibliographystyle{icml2027}

\newpage
\appendix
\onecolumn
\input{sections/06_appendix_theory_modules}
\input{sections/07_appendix_frontier_models}
\input{sections/08_appendix_training_conjectures}

\end{document}

%% file: sections/01_intro.tex
\section{Introduction}
\label{sec:intro}

\begin{figure*}[t]
  \centering
  \includegraphics[width=\textwidth]{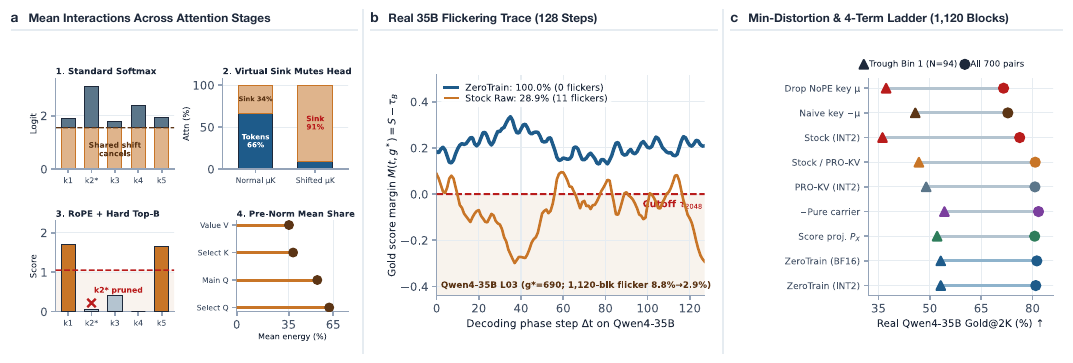}
  \vspace{-0.13in}
  \caption{\textbf{How downstream operators interact with shared activation means, multi-step flickering, and minimum-distortion repair.}
  \textbf{a:} Standard Softmax cancels key shifts while passing value offsets (1); adding a virtual attention sink breaks cancellation so downward key-mean shifts mute the head (2); rotary encoding before hard Top-$B$ pruning drops evidence in anti-phase troughs (3); and large shared energy before \texttt{QK-Norm} compresses angular resolution (4).
  \textbf{b:} Across consecutive decoding steps on frozen \textbf{Qwen4-35B}, a relevant block repeatedly crosses the Top-$B$ cutoff under stock scoring, whereas rotary-key \textbf{ZeroTrain} keeps it continuously visible.
  \textbf{c:} Controlled ablations on untouched \textbf{Qwen4-35B} activations show that naively erasing the unrotated key mean or full-spectrum rotary mean hurts recall, whereas selectively attenuating multi-cycle rotary key waves while leaving query probes and unrotated anchors untouched recovers trough recall across full-precision and 2-bit caches.}
  \label{fig:intro}
\end{figure*}

Modern large language models omit additive bias parameters across linear layers (\texttt{bias=False}) and replace centered normalization with per-token root-mean-square scaling (\texttt{RMSNorm})~\cite{zhang2019root,touvron2023llama,liu2024deepseekv3}. Removing explicit bias parameters, however, does not remove a neural network's need for effective biases. Because asymmetric activations and residual connections maintain a nonzero cross-token mean vector $x_t = \mu + \delta x_t$ across sequence positions, every linear projection $W x_t = W\mu + W\delta x_t$ naturally acquires an implicit bias $b_{\mathrm{eff}} = W\mu$ (Appendix~\ref{sec:app_why_bias}).

In classical dense Transformers, this shared activation mean exhibits a clean \textbf{functional duality}. Standard single-bank Softmax cancels uniform key shifts identically while passing shared value offsets down the residual stream to set selective feed-forward gate thresholds (Figure~\ref{fig:intro}a, panel~1). Even when rotary position embeddings (\texttt{RoPE})~\cite{su2024roformer} turn the shared mean into a distance-varying wave, dense Softmax assigns strictly positive weights to every token across dozens of heads, acting as a smooth locality prior rather than erasing distant context.

Recent frontier architectures replace or augment dense Softmax with new computational interfaces: hard Top-$B$ sparse-attention selectors~\cite{yuan2025native}, post-projection query--key normalization (\texttt{QK-Norm}), learnable virtual attention sinks, dual-bank local--distant attention, fine-grained Mixture-of-Experts (MoE) routers~\cite{wang2024auxiliary}, linear-attention recurrent states~\cite{yang2025gated,zhang2025kimilinear}, hashed $N$-gram lookup memories~\cite{cheng2026engram}, and multi-stream or cross-depth residual mixers~\cite{zhu2025hyper,xie2025mhc,chen2026attnres}. Because simply subtracting sequence means on the main residual backbone breaks feed-forward gate selectivity and erases document-level topic context (Appendix~\ref{sec:app_why_bias}), the shared vector $\mu$ enters every module intact and triggers three distinct classes of behavior:
\begin{itemize}[leftmargin=1.25em,itemsep=1.0pt,topsep=1.4pt]
  \item \textbf{Beneficial versus harmful faces inside sparse selectors:} In native sparse attention~\cite{qwen2026qwen4,hunyuan2026hy4,glm2026glm54,deepseek2026v41}, a lightweight selector scores token blocks via multi-head $\operatorname{ReLU}$ inner products and prunes blocks outside budget $B$. Decomposing pre-\texttt{RoPE} scores on untouched \textbf{Qwen4-35B} activations reveals two opposing faces (Figure~\ref{fig:intro}c): negatively, rotating the shared key mean creates periodic blind zones~\cite{zhu2026periodic}, step-by-step evidence flickering (Figure~\ref{fig:intro}b), and candidate crowding under tight or quantized budgets; positively, low-frequency rotary components supply smooth recency, the unrotated mean--mean baseline sets multi-head $\operatorname{ReLU}$ sparsity, and frozen weights co-adapt to unrotated and query-side static means to anchor file headers, imports, and schemas. Erasing the shared mean indiscriminately breaks both $\operatorname{ReLU}$ calibration and co-adapted anchors.
  \item \textbf{Softmax sink gating and \texttt{QK-Norm} compression:} Adding a fixed virtual attention-sink logit breaks Softmax shift invariance, allowing a downward shift in key-mean alignment to divert attention mass into the empty sink and mute the head (Figure~\ref{fig:intro}a, panel~2). Merging local and distant caches with mismatched means inside one Softmax similarly skews probability toward one bank, while dominant shared energy ahead of \texttt{QK-Norm} shrinks token-to-token semantic margins (panel~4).
  \item \textbf{Conditional drift and low-bit state sensitivity:} When activation means drift along sensitive weight axes or states undergo low-bit quantization, common-mode offsets perturb MoE specialist competition, dominate 4-bit linear-attention scales, and miscalibrate steep lookup-memory or residual-stream gates.
\end{itemize}

To separate structural susceptibility from natural end-to-end behavior across trillion-parameter releases, we pair a \textbf{three-level evaluation paradigm} across eight open-weight checkpoints from five frontier families (\textbf{Qwen4}, \textbf{Tencent HY4}, \textbf{DeepSeek-V4.1}, \textbf{GLM-5.4}, and \textbf{Kimi-K3.1})---(1) \emph{Level~1 weight-only audits}, (2) \emph{Level~2 directional real-weight counterfactuals}, and (3) \emph{Level~3 natural validation} on frozen \textbf{Qwen4-35B}---with \textbf{ZeroTrain} minimum-distortion entrance projection. Formulated as constrained least-squares projection, \textbf{ZeroTrain} cancels only the operator's exposed oscillatory or drift subspace---attenuating multi-cycle rotary key waves once upon KV insertion while leaving co-adapted query probes, unrotated structural anchors, and stationary operating points strictly untouched. With zero learned parameters, zero query-time overhead, and zero historical KV re-encoding, \textbf{ZeroTrain} recovers anti-phase blind zones across full-precision and 2-bit caches, improves full-budget and tight-budget reasoning across nine long-context benchmarks while shortening generation traces, and stabilizes exposed modules across frontier architectures.

%% file: sections/02_mechanism.tex
\section{Common-Mode Offsets and Operator Interactions}
\label{sec:mechanism}

\begin{table*}[t]
  \centering
  \caption{\textbf{Level~1 weight-only structural census across eight official open-weight checkpoints from five frontier families.} Every metric is computed directly from official Safetensors weights without input data: $\mathcal{S}_{\mathrm{router}} = \sigma_{\max}(P W_r)$ ($P = I - \frac{1}{E}\mathbf{1}\mathbf{1}^\top$) bounds worst-case expert-differential router gain; $\|b_k\|_2$ is the explicit pre-\texttt{RoPE} selector key-bias norm; $|H(0)|$ is the depthwise convolution zero-frequency (DC) pass gain; and $\mathrm{SV}_1$ is the leading singular-value energy share. Standalone per-family technical reports appear in Appendices~\ref{sec:app_qwen4_card}--\ref{sec:app_kimi_card}.}
  \label{tab:frontier_census}
  \vspace{2pt}
  \fitwidth{\footnotesize
  \renewcommand{\arraystretch}{1.04}
  \setlength{\tabcolsep}{4.2pt}
  \begin{tabular}{@{}llllll@{}}
    \toprule
    \textbf{Family} & \textbf{Checkpoint (Depth)} & \textbf{Explicit Biases \& Sinks} & \textbf{Sparse Selector} & \textbf{Other Offset-Sensitive Modules} & \textbf{Representative Weight Audit} \\
    \midrule
    \multirow{3}{*}{Qwen4}
      & \texttt{Qwen3.8-2.4T} (92L) & None (0 sinks)          & None (dense global)     & Softmax MoE, linear GDN, QK-Norm      & $\mathcal{S}_{\mathrm{router}} = 4.71$, Conv $|H(0)| = 0.97$ \\
      & \texttt{Qwen4-Exp} (48L)    & None (0 sinks)          & Rotary Top-$B$ (QSA)    & Softmax MoE, GDN, 4-stream HC, PLE    & $\mathcal{S}_{\mathrm{router}} = 2.99$, Stream $\mathrm{SV}_1 = 67.3\%$ \\
      & \texttt{Qwen4-35B} (40L)    & None (0 sinks)          & Rotary Top-$B$ (QSA)    & Softmax MoE, GDN, 4-stream HC, PLE    & $\mathcal{S}_{\mathrm{router}} = 2.19$, QK-Norm DC $= 62.3\%$ \\
    \midrule
    \multirow{2}{*}{HY4}
      & \texttt{Hy4} (78L)          & 21 pre-RoPE $b_k$, 83 sinks & Shared rotary ($1{:}4$) & Sigmoid MoE, virtual sink, 4-stream iHC & $\|b_k\|_2 = 1.07$, $\mathcal{S}_{\mathrm{router}} = 6.02$ \\
      & \texttt{Hy4-flash} (42L)    & None (47 virtual sinks) & Pooled rotary (4-tok)   & Sigmoid MoE, sink, iHC, Engram memory & Stream $\mathrm{SV}_1 = 80.5\%$, $\mathcal{S}_{\mathrm{router}} = 5.69$ \\
    \midrule
    DeepSeek
      & \texttt{V4.1-Flash} (40L)   & None (43 virtual sinks) & 4-bit shared ($1{:}20$) & Dual-bank Softmax, Sinkhorn mHC, Engram & $\mathcal{S}_{\mathrm{router}} = 6.70$, Selector $\mathrm{SV}_1 = 44.9\%$ \\
    \midrule
    GLM-5.4
      & \texttt{GLM-5.4} (78$\to$106L) & 23 pre-RoPE $b_k$, 0 sinks & Looped rotary ($1{:}8$) & 2-cycle Sigmoid MoE, loop gate, 2-bank & $\|b_k\|_2 = 2.23$, $\mathcal{S}_{\mathrm{router}} = 4.15$ \\
    \midrule
    Kimi-K3.1
      & \texttt{K3.1-Pro} (93L)     & 24 NoPE $b_k$, 0 sinks  & Unrotated Top-$B$       & Sigmoid MoE, linear KDA, depth AttnRes & $\mathcal{S}_{\mathrm{router}} = 13.64$, Conv $|H(0)| = 0.78$ \\
    \bottomrule
  \end{tabular}}
  \vspace{-2pt}
\end{table*}

Rather than attributing diverse model behaviors to a single defect, our framework characterizes \emph{how each downstream operator responds when a shared cross-token offset enters its input}. Across the eight frontier checkpoints in Table~\ref{tab:frontier_census}, three common-mode offsets appear at module entrances: (i) the \textbf{stationary activation mean} $\mu_0 = \mathbb{E}_t[x_t]$, around which pretrained projections calibrate implicit biases $W\mu_0$; (ii) \textbf{context- or depth-dependent drift} $\Delta\mu_t = \mu_t - \mu_0$; and (iii) \textbf{explicit pre-operator biases} $b_k$ placed ahead of rotary embeddings in \textbf{HY4-78L} and \textbf{GLM-5.4}. Below, we explain why $\mu_0$ persists (Section~\ref{sec:offset_census}) and derive exact interaction conditions for sparse selectors (Section~\ref{sec:regime1_indexer}) and non-rotary or multi-bank modules (Section~\ref{sec:regime2_five}).

\subsection{Why Shared Means Persist, How Values Carry Bias, and \texttt{QK-Norm} Compression}
\label{sec:offset_census}

Three structural properties explain why $\mu_0$ arises and persists even in bias-free networks (proofs in Appendix~\ref{sec:app_why_bias}):
\begin{enumerate}[leftmargin=1.25em,itemsep=1.0pt,topsep=1.2pt]
  \item \textbf{Asymmetric generation:} Even for zero-mean symmetric inputs $(z, u) = (W_g x, W_u x)$, $\operatorname{SwiGLU}$ breaks zero-mean symmetry via $\operatorname{SiLU}(z) - \operatorname{SiLU}(-z) \equiv z$, yielding $\mathbb{E}[\operatorname{SiLU}(z)u] = \frac{1}{2}\mathbb{E}[zu]$ whenever gate and up branches correlate. Skewed token frequencies and shared initial sink tokens reinforce this common axis.
  \item \textbf{Implicit bias channel:} For $z_t = w^\top(\mu_0 + \delta x_t)$ with gradient $g_t = \partial\mathcal{L}_t/\partial z_t$, a gradient step shifts $b_{\mathrm{eff}} = w^\top\mu_0$ by $\Delta b_{\mathrm{eff}}^{\mathrm{common}} = -\eta\,\mathbb{E}_t[g_t]\|\mu_0\|_2^2$. A single vector $\mu_0$ thus acts as a high-gain bias bus supplying thresholds ($W_g\mu_0$, $W_q\mu_0$, $W_k\mu_0$, $W_o\mu_0$) across the layer.
  \item \textbf{Key cancellation, Value transmission, and \texttt{QK-Norm} squeezing:} Residuals accumulate means across depth ($\mu_{\ell+1} = \mu_\ell + \mathbb{E}_t[F_\ell(x_{\ell,t})]$), while \texttt{RMSNorm} omits centering and \texttt{LayerNorm} removes only $\mathbf{1}_d$. In unrotated single-bank Softmax, a shared key mean $\mu_K$ adds $q_t^\top\mu_K$ uniformly and cancels out, whereas a value mean $\mu_V$ passes straight through ($\sum_s \alpha_{ts} = 1$):
  \begin{equation}
    \alpha_{ts} = \operatorname{softmax}_s\!\big(q_t^\top\delta k_s\big), \quad
    o_t = \mu_V + \sum_s \alpha_{ts}\delta v_s.
    \label{eq:softmax_cancel}
  \end{equation}
  Under post-projection \texttt{QK-Norm}, however, a dominant mean inflates $\|\mu + \delta k_t\|_2$: first-order expansion $k_t \approx \hat{\mu} + (I - \hat{\mu}\hat{\mu}^\top)\delta k_t / \|\mu\|_2$ erases variations along $\hat{\mu}$ and shrinks orthogonal differences by $1/\|\mu\|_2$ before scoring (Figure~\ref{fig:intro}a, panel~4).
\end{enumerate}

\subsection{Sparse-Attention Selectors: Rotary Waves Meet Hard Top-$B$ Pruning}
\label{sec:regime1_indexer}

\begin{figure*}[t]
  \centering
  \includegraphics[width=\textwidth]{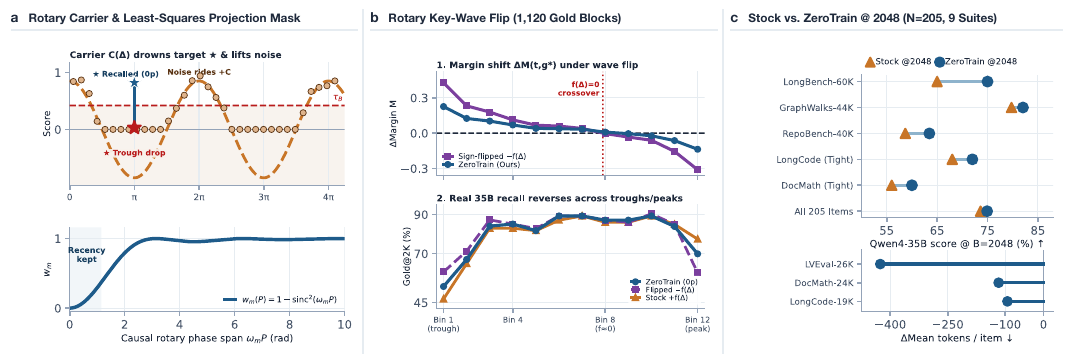}
  \vspace{-0.13in}
  \caption{\textbf{Rotary carrier blind zones, least-squares frequency mask, rotary key-wave counterfactual, and reasoning efficiency.}
  \textbf{a:} Rotating a static key mean creates a cosine wave $C(\Delta)$ that lifts noise above $\tau_B$ at peaks while pulling true evidence ($\star$) below $\tau_B$ in troughs (top); our least-squares mask $w_m^*(P) = 1 - \operatorname{sinc}^2(\omega_m P)$ preserves slow recency trends while attenuating multi-cycle waves (bottom).
  \textbf{b:} Phase-inversion counterfactual on untouched \textbf{Qwen4-35B} activations: holding content matching, query probes, and unrotated channels fixed while flipping the oscillatory rotary key-mean wave ($+f^{\mathrm{osc}} \to -f^{\mathrm{osc}}$) reverses margin shifts across the zero-wave crossover (top) and inverts recall between troughs and peaks (bottom), whereas \textbf{ZeroTrain} lifts troughs without collapsing peaks.
  \textbf{c:} Official \texttt{BF16} sparse decoding ($B{=}2048$) across nine long-context benchmarks ($N{=}205$) on frozen \textbf{Qwen4-35B}: preserving co-adapted query and unrotated anchors while attenuating multi-cycle rotary key waves improves scattered-retrieval and code-repository accuracy while shortening reasoning traces.}
  \label{fig:helix_cot}
\end{figure*}

Once rotary embeddings $R_t$ are introduced, dense attention no longer cancels shared key means: the inner product $q_t^\top R_{s-t}\mu_K$ oscillates and takes negative values across relative distance $\Delta = t - s$. In dense attention, Softmax exponentials keep every candidate weight strictly positive across independent heads, so distant evidence remains accessible. Native sparse-attention selectors~\cite{yuan2025native} fundamentally change this behavior by pooling token blocks into a single shared key head, summing rectified $\operatorname{ReLU}$ head scores, and applying hard Top-$B$ truncation:
\begin{equation}
  \begin{aligned}
    S(t, g) &= \sum_{h=1}^{H} w_{t,h}\operatorname{ReLU}\!\Big(\tfrac{(R_t q_{t,h}^R)^\top (R_{s_g} k_g^R) + q_{t,h}^{N\top} k_g^N}{\sqrt{d_{\mathrm{idx}}}}\Big), \\[-1pt]
    \mathcal{I}_t &= \operatorname{Top-}B_{g}\, S(t, g),
  \end{aligned}
  \label{eq:indexer_score}
\end{equation}
where superscripts $R$ and $N$ denote the rotated (\texttt{RoPE}) and unrotated (\texttt{NoPE}) channel slices of dimension $d_{\mathrm{idx}}$. Splitting pre-rotary queries $q_{t,h} = \mu_{q,h} + \delta q_{t,h}$ and keys $k_g = \mu_k + \delta k_g$ into shared means and token-specific content separates the rotary inner product at distance $\Delta = t - s_g$ into four exact bilinear terms:
\begin{equation}
  \begin{aligned}
    (R_t q_{t,h}^R)^\top (R_{s_g} k_g^R)
    &= \underbrace{\delta q_{t,h}^{R\top} R_{-\Delta}\delta k_g^R}_{\text{(1) content match}}
     + \underbrace{\mu_{q,h}^{R\top} R_{-\Delta}\mu_k^R}_{C_h(\Delta):\text{ (4) pure carrier}} \\[-2pt]
    &\quad + \underbrace{\delta q_{t,h}^{R\top} R_{-\Delta}\mu_k^R + \mu_{q,h}^{R\top} R_{-\Delta}\delta k_g^R}_{\text{(2)--(3) mean--content cross-waves}},
  \end{aligned}
  \label{eq:helix_exact}
\end{equation}
alongside four analogous unrotated products $\delta q_{t,h}^{N\top}\delta k_g^N + \delta q_{t,h}^{N\top}\mu_k^N + \mu_{q,h}^{N\top}\delta k_g^N + \mu_{q,h}^{N\top}\mu_k^N$. When a selector includes an explicit pre-rotary key bias $b_k$ (\textbf{HY4-78L}, \textbf{GLM-5.4}), $b_k$ enters $\mu_k^R$ directly and induces a deterministic distance kernel $K_b(\Delta) = b_k^\top R_\Delta b_k$ identifiable purely from model weights. Across candidate blocks, these mean-related terms split sharply between destructive interference and constructive priors:

\paragraph{1. Periodic blind zones and step-by-step flickering ($C_h(\Delta)$).}
The pure carrier $C_h(\Delta)$ depends only on relative distance $\Delta$, whereas averaging tokens inside each block dampens content residuals $\delta k_g$ relative to $\mu_k$ (Appendix~\ref{sec:app_visual_atlas}). Whenever a relevant block $g^*$ falls into a negative carrier trough, its selection margin $M(t, g^*) = S(t, g^*) - \tau_B(t)$ drops below zero and $g^*$ is pruned completely---across four to twenty consecutive layers when masks are shared (\textbf{HY4-78L}, \textbf{GLM-5.4}, \textbf{DeepSeek-V4.1}). As autoregressive generation steps forward ($t \to t{+}1$), the relative phase shifts and sweeps $M(t, g^*)$ repeatedly across the cutoff $\tau_B(t)$, causing distant evidence to flicker on and off during multi-step reasoning (Figure~\ref{fig:intro}b). Models that remove rotary embeddings from their selector (\textbf{Kimi-K3.1}) satisfy $C_h(\Delta) \equiv 0$ and eliminate periodic blind troughs by construction.

\paragraph{2. Global candidate crowding (cross-waves and hubness).}
Even outside deep carrier troughs, rotary mean--content cross-waves and unrotated key hubness ($\mu_{q,h}^{N\top}\delta k_g^N$) award extra score to generic formatting or boilerplate blocks aligned with the mean query direction, crowding genuine evidence out of tight selection budgets.

\paragraph{3. Constructive priors: $\operatorname{ReLU}$ operating point, recency, and structural anchors.}
Counterbalancing these two failure modes, shared means simultaneously supply three constructive priors: (i)~\emph{multi-head $\operatorname{ReLU}$ calibration:} unlike single-head Top-$B$, a rectified sum $\sum_{h=1}^H w_{t,h}\operatorname{ReLU}(s_{h,g} + c_h)$ is not shift-invariant---for two equal-weight heads, shifting candidate A's scores $(4,-3)$ and B's scores $(1,2)$ by $+3$ flips their rectified totals from $4 > 3$ to $7 < 9$, so $N_{4,h} = \mu_{q,h}^{N\top}\mu_k^N$ sets active-head density; (ii)~\emph{low-frequency recency:} sub-cycle rotary planes ($\omega_m\Delta \ll 1$) provide smooth locality; and (iii)~\emph{co-adapted structural anchors:} frozen models co-adapt to unrotated (\texttt{NoPE}) and query-mean projections to keep file headers, import preambles, and table schemas visible---a convenience native training-time centering could move into content channels, but post-hoc inference repair must preserve.

\subsection{Non-Rotary and Multi-Bank Interaction Conditions}
\label{sec:regime2_five}

\paragraph{1. Virtual attention sinks and dual-bank Softmax.}
Many frontier models append a learnable virtual sink logit $s_{\mathrm{sink}}$ to the Softmax denominator (\textbf{DeepSeek-V4.1}, \textbf{HY4}) so heads can dump attention when no token is relevant. Because $s_{\mathrm{sink}}$ does not shift when real keys shift by $+c = q_t^\top\mu_k/\sqrt{d_h}$, Softmax cancellation breaks: real tokens retain total probability $M(c) = e^c Z / (e^c Z + e^{s_{\mathrm{sink}}})$, turning key-mean alignment into an implicit head-readout gate (Figure~\ref{fig:intro}a, panel~2) that also scales value-mean writeback $M(c)\mu_V$. Similarly, when one Softmax merges a same-layer local window ($k_{\mathrm{loc}} = \mu_{\mathrm{loc}} + \delta k_{\mathrm{loc}}$) with a cross-layer distant bank ($k_{\mathrm{far}} = \mu_{\mathrm{far}} + \delta k_{\mathrm{far}}$) in \textbf{DeepSeek-V4.1} and looped \textbf{GLM-5.4}, any cross-bank mean mismatch $\Delta_{\mathrm{cm}} = q_t^\top(\mu_{\mathrm{loc}} - \mu_{\mathrm{far}})/\sqrt{d_h}$ tilts total local-to-distant attention mass exponentially:
\begin{equation}
  \frac{P_{\mathrm{loc}}}{P_{\mathrm{far}}} \;=\; e^{\Delta_{\mathrm{cm}}}\,\frac{Z_{\mathrm{loc}}^{\mathrm{res}}}{Z_{\mathrm{far}}^{\mathrm{res}}}.
  \label{eq:dual_bank_cliff}
\end{equation}

\paragraph{2. MoE routers, linear recurrent states, and steep gates.}
Three additional interfaces respond conditionally when offsets align with sensitive directions or compress numeric range:
(i)~\emph{MoE routers:} Under $x_t = \mu_0 + \Delta\mu_t + \delta x_t$, neither \texttt{Softmax} nor \texttt{Sigmoid} cancels the expert-varying vector $W_r\mu_0 \in \mathbb{R}^E$; specialist rankings flip when centered drift $P W_r\Delta\mu_t$ exceeds pairwise expert margins, with worst-case gain $\mathcal{S}_{\mathrm{router}} = \sigma_{\max}(P W_r)$.
(ii)~\emph{Linear recurrent states:} In gated delta updates $S_t = \alpha_t S_{t-1} + \beta_t(v_t - S_{t-1}k_t)k_t^\top$ (\textbf{Qwen4} \texttt{GDN}, \textbf{Kimi-K3.1} \texttt{KDA}), nonzero post-convolution means conditionally build a rank-one background spike inside $S_t$ that dominates quantization step sizes under low-bit state compression~\cite{cheng2026hybrid}.
(iii)~\emph{Steep memory and stream gates:} Signed square-root lookup gates $g(z) = \sigma(\operatorname{sign}(z)\sqrt{|z|})$ (infinite slope at $z{=}0$) and rank-concentrated stream controllers (\texttt{HC}, \texttt{iHC}, \texttt{mHC}, \texttt{AttnRes}, loop gates) saturate or miscalibrate when mean offsets project onto their leading singular axes.

%% file: sections/03_method.tex
\section{Minimum-Distortion Entrance Correction}
\label{sec:method}

\begin{table*}[t]
  \centering
  \caption{\textbf{Causal rotary key-mean ablations, negative controls, and 2-bit key compression under pure rotary-key \textbf{ZeroTrain} (Eq.~\ref{eq:zerotrain_key_only}) on frozen \textbf{Qwen4-35B}.} All rows evaluate identical untouched activations ($N{=}1{,}120$ ground-truth evidence blocks across $700$ layer--query pairs from $70$ documents) with queries and unrotated anchors undisturbed unless noted. \textbf{Trough $@512$}, \textbf{Trough $@2048$}, and \textbf{Trough Margin} ($S - \tau_{2048}$) are measured in the deepest anti-phase oscillatory key-mean bin (Bin~1 of 12, $N{=}94$). Statistical significance uses $10{,}000$-resample \textbf{70-document cluster bootstrap} ($^* p{<}.05$, $^{**} p{<}.01$ vs.\ \textbf{Stock} at matching precision; $^\dagger p{<}.01$ vs.\ \textbf{PRO-KV} in \texttt{INT2}). Query-side projection ablations appear in Appendix~\ref{sec:app_qk_ablation}.}
  \label{tab:e2e_sparse_main}
  \vspace{1pt}
  \fitwidth{\footnotesize
  \renewcommand{\arraystretch}{0.99}
  \setlength{\tabcolsep}{4.6pt}
  \begin{tabular}{@{}lcrrrrr@{}}
    \toprule
    \textbf{Selector Configuration on Frozen Qwen4-35B} & \textbf{Key Cache} & \textbf{Trough $@512$ (\%)} & \textbf{Trough $@2048$ (\%)} & \textbf{Trough Margin} & \textbf{All $@512$ (\%)} & \textbf{All $@2048$ (\%)} \\
    \midrule
    Stock Selector (\texttt{BF16} baseline; identical to \textbf{PRO-KV}~\cite{mohamed2026prokv}) & \texttt{BF16} & 9.57 & 46.81 & $+0.041$ & 55.98 & 80.80 \\
    Counterfactual: Sign-Flipped Rotary Key Wave ($+f^{\mathrm{osc}} \to -f^{\mathrm{osc}}$)       & \texttt{BF16} & $20.21^{**}$ & $60.64^{**}$ & $+0.469$ & $57.83^*$ & 81.92 \\
    Ablation: Remove Pure Mean--Mean Carrier Only ($-C^{\mathrm{osc}}$)                           & \texttt{BF16} & 12.77 & $54.26^*$ & $+0.235$ & 56.26 & 81.75 \\
    Negative Control: Naive Full-Spectrum Key Mean Removal ($-\bar{\mu}_k$)                       & \texttt{BF16} & 7.45 & 45.74 & $+0.105$ & 52.53 & 72.79 \\
    Negative Control: Drop Unrotated Key Baseline ($-\bar{\mu}_k^N$)                              & \texttt{BF16} & 6.38 & 37.23 & $+0.002$ & 50.94 & 71.54 \\
    Score-Space Projection: Protect Linear Distance Trend ($P_X$, Eq.~\ref{eq:score_proj})        & \texttt{BF16} & $\mathbf{19.15}^{**}$ & $52.13^*$ & $+0.229$ & 56.54 & 80.64 \\
    \textbf{ZeroTrain (Ours, Closed-Form Rotary-Key Projection, Eq.~\ref{eq:zerotrain_key_only})} & \texttt{BF16} & $17.02^{**}$ & $\mathbf{53.19}^{*}$ & $\mathbf{+0.267}$ & $\mathbf{56.95}^{**}$ & $\mathbf{81.26}$ \\
    \midrule
    Low-Bit Key Cache: Stock Selector                                                             & \texttt{INT2} & 4.26 & 36.17 & $-0.257$ & 49.96 & 76.26 \\
    Low-Bit Key Cache: \textbf{PRO-KV} Full Rotary Carrier Restoration~\cite{mohamed2026prokv}    & \texttt{INT2} & $11.70^{**}$ & $48.94^{**}$ & $+0.090$ & $57.52^{**}$ & 80.72 \\
    \textbf{Low-Bit Key Cache: ZeroTrain (Ours, Eq.~\ref{eq:zerotrain_key_only})}                 & \texttt{INT2} & $\mathbf{19.15}^{**,\dagger}$ & $\mathbf{53.19}^{**}$ & $\mathbf{+0.314}$ & $\mathbf{59.11}^{**,\dagger}$ & $\mathbf{80.95}^{**}$ \\
    \bottomrule
  \end{tabular}}
  \vspace{-4pt}
\end{table*}

Section~\ref{sec:mechanism} and Table~\ref{tab:e2e_sparse_main} show why shared activation means cannot simply be subtracted everywhere: erasing every mean component destroys slow rotary recency priors, scrambles multi-head $\operatorname{ReLU}$ baselines, and perturbs co-adapted anchors. Instead, on a frozen checkpoint we seek a minimal adjustment $r$ at each exposed entrance that \emph{removes only harmful common-mode interference while disturbing intact computation as little as possible}:
\begin{equation}
  \begin{aligned}
    \min_{r}\;\tfrac{1}{2}r^\top H r \quad\text{s.t.}\quad Ar = b \\[-2pt]
    \Longrightarrow\quad r^* = H^{-1}A^\top(A H^{-1}A^\top)^\dagger b,
  \end{aligned}
  \label{eq:min_distortion}
\end{equation}
where metric $H \succ 0$ penalizes functional perturbation and constraint $Ar = b$ cancels interference strictly along the operator's sensitive subspace while leaving its nullspace $\ker(A)$ untouched. Under streaming KV-cache constraints, this single principle yields closed-form least-squares projections requiring \textbf{zero learned parameters, zero query-time overhead, and zero historical KV re-encoding}.

\subsection{Closed-Form Rotary-Key Projection for Sparse Selectors}
\label{sec:method_indexer}

Let $\bar{\mu}_k$ denote the strictly causal prefix key mean computed prior to \texttt{RoPE} (skipping initial sink block $g{=}0$). Notice an immediate bilinear asymmetry in Eq.~\eqref{eq:helix_exact}: both distance-oscillating key-mean interference terms---the pure carrier $C_h(\Delta) = \mu_{q,h}^{R\top}R_{-\Delta}\mu_k^R$ and the query-content cross-wave $\delta q_{t,h}^{R\top}R_{-\Delta}\mu_k^R$---enter linearly through $R_{s_g}\mu_k^R$. Attenuating \emph{only} the multi-cycle rotary planes of $\bar{\mu}_k^R$ once upon KV-cache insertion therefore eliminates periodic blind zones without touching query vectors or unrotated (\texttt{NoPE}) anchors (proofs and query-side ablations in Appendices~\ref{sec:app_sinc_proof} and~\ref{sec:app_qk_ablation}):

\paragraph{1. Least-squares stable-rotary frequency mask.}
In rotary plane $m$ (frequency $\omega_m$), a rotated key mean $r_m(\Delta) = R_{-\Delta,m}\mu_{k,m}$ over candidate distances $\Delta$ (weights $\sum_g p_g = 1$) splits into a stable average $\bar{r}_m = \mathbb{E}_\Delta[r_m(\Delta)]$ (smooth recency) plus a zero-mean oscillation $r_m(\Delta) - \bar{r}_m$ (periodic troughs). Scaling the pre-rotary key mean once at insertion by $(1 - w_m)$ to minimize expected squared error against $\bar{r}_m$ yields an exact closed-form mask:
\begin{equation}
  \begin{aligned}
    w_m^* &= \arg\min_{w_m}\,\mathbb{E}_\Delta\!\big[\|(1 - w_m)r_m(\Delta) - \bar{r}_m\|_2^2\big] \\[-1pt]
    &= 1 - \Big|\sum_g p_g e^{i\omega_m\Delta_g}\Big|^2
     = 1 - \left(\frac{\sin(N\omega_m s/2)}{N\sin(\omega_m s/2)}\right)^{\!2},
  \end{aligned}
  \label{eq:sinc_mask}
\end{equation}
reducing over $\Delta \sim \mathrm{Uniform}[0, 2P]$ to $w_m^*(P) = 1 - \operatorname{sinc}^2(\omega_m P)$. Sub-cycle planes ($\omega_m P \ll 1$) satisfy $w_m^* \to 0$ and retain recency, while multi-cycle planes ($\omega_m P \gg 1$) satisfy $w_m^* \to 1$ and suppress blind-zone waves in $\mathcal{O}(d_{\mathrm{idx}})$ time without rewriting historical keys (Figure~\ref{fig:helix_cot}a, bottom).

\paragraph{2. Asymmetric rotary-key \textbf{ZeroTrain} operator.}
Leaving queries and unrotated key means untouched ($\tilde{q}_{t,h} \equiv q_{t,h}$, $\tilde{k}_g^N \equiv k_g^N$) defines a single unified \textbf{ZeroTrain} selector projection across both full-precision and quantized KV caches:
\begin{equation}
  \begin{aligned}
    \tilde{k}_g^{\mathrm{rot}} &= R_{s_g}\!\Big[\mathcal{Q}\big(k_g^{\mathrm{pre}} - \bar{\mu}_k\big)
      + \begin{bmatrix} (\mathbf{1} - \mathbf{w}_{\mathrm{rot}}^*)\odot\bar{\mu}_k^R \\[2pt] \bar{\mu}_k^N \end{bmatrix}\Big], \\[-1pt]
    \tilde{S}(t, g) &= \sum_{h=1}^{H} w_{t,h}\operatorname{ReLU}\!\Big(\tfrac{(R_t q_{t,h}^{\mathrm{pre}})^\top \tilde{k}_g^{\mathrm{rot}}}{\sqrt{d_{\mathrm{idx}}}}\Big),
  \end{aligned}
  \label{eq:zerotrain_key_only}
\end{equation}
where $\mathcal{Q}(\cdot)$ is identity in \texttt{BF16} and per-block residual quantization under low-bit compression. Unlike \textbf{CarrierKV}~\cite{luo2026carrierkv} and \textbf{PRO-KV}~\cite{mohamed2026prokv}, which restore the full rotary mean $\bar{\mu}_k^R$ after dequantization and thereby re-inject anti-phase blind zones, Eq.~\eqref{eq:zerotrain_key_only} restores only the stable sub-cycle rotary envelope $(\mathbf{1} - \mathbf{w}_{\mathrm{rot}}^*)\odot\bar{\mu}_k^R$ alongside the exact unrotated baseline $\bar{\mu}_k^N$. It preserves all unrotated structural anchors ($q_{t,h}^{N\top}k_g^N$), keeps multi-head $\operatorname{ReLU}$ operating points $N_{4,h}$ calibrated, and incurs \textbf{zero query-time overhead} during autoregressive decoding. Where pre-rotary states are inaccessible, projecting key-mean wave $f_g = q_{t,h}^{R\top}R_{-\Delta_g}\bar{\mu}_k^R$ away from linear distance basis $X = [\mathbf{1}, \boldsymbol{\Delta}]$ ($P_X = X(X^\top X)^\dagger X^\top$),
\begin{equation}
  s' \;=\; s - (I - P_X) f,
  \label{eq:score_proj}
\end{equation}
provides the direct score-space counterpart.

\subsection{Entrance Projections Across Non-Rotary and Multi-Bank Modules}
\label{sec:method_regime2}

Across non-rotary and multi-bank interfaces, Eq.~\eqref{eq:min_distortion} ($H = I$) similarly cancels only the exposed drift or rank-one subspace while leaving stationary operating points intact (catalog in Appendix Table~\ref{tab:app_dual_repairs}):
\begin{enumerate}[leftmargin=1.25em,itemsep=1.1pt,topsep=1.1pt]
  \item \textbf{Routers and stream controllers:} For linear/Softmax routers ($A = P W_r$), minimal-norm projection $\tilde{x}_t = x_t - A^\dagger A\Delta\mu_t$ cancels relative logit drift while preserving specialist priors $P W_r\bar{\mu}_{\mathrm{anc}}$ and all $D - E + 1$ nullspace axes. When large drift also inflates \texttt{RMSNorm} denominators or drives nonlinear \texttt{Sigmoid} / \texttt{HC} / \texttt{mHC} gates, side-branch anchor locking matches running mean and scalar variance to the initial anchor window $(\bar{\mu}_{\mathrm{anc}}, \sigma_{\mathrm{anc}}^2)$:
  \begin{equation}
    \tilde{x}_t \;=\; \big(x_t - \bar{\mu}(t)\big)\sqrt{\frac{\sigma_{\mathrm{anc}}^2}{\sigma^2(t) + \varepsilon}} \;+\; \bar{\mu}_{\mathrm{anc}}.
    \label{eq:anchor_lock}
  \end{equation}
  \item \textbf{Linear states, virtual sinks, dual-bank Softmax, and lookup gates:}
  (i)~\emph{Linear states:} full-precision states stay untouched, while post-$\operatorname{SiLU}(\mathrm{Conv1d})$ causal centering before $L_2$ normalization (or rank-one side-accumulator splitting) prevents 4-bit state saturation;
  (ii)~\emph{Virtual sinks and dual-bank Softmax:} Q/K vectors stay untouched while a scalar drift offset $\Delta c(t)$ restores anchor readout mass $\operatorname{logit}(M_0) - \operatorname{logit}(M)$ or cross-bank alignment $-\frac{1}{\sqrt{d_h}}\langle q_t, \Delta\bar{\mu}_{\mathrm{loc}} - \Delta\bar{\mu}_{\mathrm{far}}\rangle$;
  (iii)~\emph{Lookup gates:} relative drift subtraction $z_t - \Delta\bar{\mu}(t)$ (or pre-norm gating-branch centering under severe collision drift) recalibrates gate openness.
\end{enumerate}

%% file: sections/04_experiments.tex
\section{Experimental Verification}
\label{sec:experiments}

\begin{table*}[t]
  \centering
  \caption{\textbf{End-to-end long-context reasoning across nine benchmarks under official \texttt{BF16} sparse decoding ($B{=}2048$) on frozen \textbf{Qwen4-35B-A3B}.} Paired greedy decoding compares unmodified \textbf{Stock $@2048$} against minimal-perturbation \textbf{ZeroTrain $@2048$} (Eq.~\ref{eq:zerotrain_key_only}) on identical forty-layer weights ($N{=}205$ items, $19\mathrm{K}\text{--}81\mathrm{K}$ prompt tokens). Columns report \textbf{Full Budget} score ($\le 8{,}000$ generated tokens; exact-match \% in brackets where primary metric is F1 or edit similarity), \textbf{Tight Budget} scores requiring closed \texttt{<think>} completion within $1{,}536$ or $2{,}048$ tokens, and \textbf{Gen.\ Length} (mean and median tokens). Multi-variant ablations and boxed verbatim traces appear in Appendices~\ref{sec:app_qk_ablation}--\ref{sec:app_qwen4_cases}.}
  \label{tab:e2e_cot_main}
  \vspace{1pt}
  \fitwidth{\footnotesize
  \renewcommand{\arraystretch}{0.99}
  \setlength{\tabcolsep}{4.3pt}
  \begin{tabular}{@{}lcrrrrrrrr@{}}
    \toprule
    & & \multicolumn{2}{c}{\textbf{Full Budget ($\le 8\mathrm{K}$)}} & \multicolumn{2}{c}{\textbf{Tight $@1536$ (\%)}} & \multicolumn{2}{c}{\textbf{Tight $@2048$ (\%)}} & \textbf{Mean Len.\ (tok)} & \textbf{Median Len.\ (tok)} \\
    \cmidrule(lr){3-4} \cmidrule(lr){5-6} \cmidrule(lr){7-8}
    \textbf{Downstream Benchmark (Official \texttt{BF16}, $B{=}2048$)} & \textbf{Mean $P$} & \textbf{Stock} & \textbf{ZeroTrain} & \textbf{Stock} & \textbf{ZeroTrain} & \textbf{Stock} & \textbf{ZeroTrain} & \textbf{Stock $\to$ ZT} & \textbf{Stock $\to$ ZT} \\
    \midrule
    \multicolumn{10}{@{}l}{\textbf{(a) Distance-Scattered Multi-Hop, Graph, State-Tracking \& Ultra-Long QA ($N = 135$, mean $P = 48.0\mathrm{K}$)}} \\
    \texttt{RULER-80K} 8-Hop Variable Tracking ($N{=}20$) & $80.6\mathrm{K}$ & 100.0 & \textbf{100.0} & 100.0 & \textbf{100.0} & 100.0 & \textbf{100.0} & $\mathbf{886} \to \phantom{0}895$ & $932 \to \mathbf{899}$ \\
    \texttt{MuSiQue-64K} 4-Hop Reasoning QA ($N{=}20$)$^\dagger$ & $66.4\mathrm{K}$ & \textbf{65.09} {\scriptsize [\textbf{55}]} & 60.67 {\scriptsize [50]} & 51.79 & \textbf{54.00} & 51.79 & \textbf{54.00} & $\mathbf{2922} \to 3012$ & $\mathbf{808} \to 864$ \\
    \texttt{LongBench-v2} Ultra-Long QA ($N{=}20$)        & $60.2\mathrm{K}$ & 65.00 & \textbf{75.00} & 50.00 & \textbf{55.00} & \textbf{60.00} & 55.00 & $1880 \to \mathbf{1854}$ & $1006 \to \mathbf{890}$ \\
    \texttt{OpenAI GraphWalks} 44K BFS ($N{=}25$)         & $44.6\mathrm{K}$ & 79.76 & \textbf{82.03} & \textbf{66.67} & 58.67 & 74.67 & \textbf{78.67} & $2274 \to \mathbf{2249}$ & $797 \to \mathbf{756}$ \\
    \texttt{LVEval} Multi-Hop QA ($N{=}25$)               & $25.9\mathrm{K}$ & 60.88 {\scriptsize [44]} & \textbf{61.02} {\scriptsize [\textbf{44}]} & 60.88 & \textbf{61.02} & 60.88 & \textbf{61.02} & $1277 \to \phantom{0}\mathbf{851}$ & $570 \to \mathbf{551}$ \\
    \texttt{RULER-23K} 8-Hop Variable Tracking ($N{=}25$) & $22.9\mathrm{K}$ & 100.0 & \textbf{100.0} & 92.00 & \textbf{96.00} & 96.00 & \textbf{100.0} & $1088 \to \mathbf{1043}$ & $\mathbf{946} \to 965$ \\
    \textbf{Distance-Scattered Regime Mean ($N{=}135$)}   & $48.0\mathrm{K}$ & 78.65 {\scriptsize [73.3]} & \textbf{79.92} {\scriptsize [\textbf{74.1}]} & 70.55 & \textbf{70.90} & 74.25 & \textbf{75.35} & $1702 \to \mathbf{1621}$ & $917 \to \mathbf{856}$ \\
    \midrule
    \multicolumn{10}{@{}l}{\textbf{(b) Fixed-Layout Structural-Anchor Code \& Financial-Schema Tasks ($N = 70$, mean $P = 26.9\mathrm{K}$)}} \\
    \texttt{RepoBench-P} Cross-File Completion ($N{=}20$) & $40.0\mathrm{K}$ & 58.69 {\scriptsize [35]} & \textbf{63.46} {\scriptsize [\textbf{35}]} & 45.03 & \textbf{47.34} & 47.12 & \textbf{50.26} & $\mathbf{1783} \to 2037$ & $1064 \to \mathbf{979}$ \\
    \texttt{DocMath-CompLong} Financial QA ($N{=}25$)     & $24.1\mathrm{K}$ & 60.00 & \textbf{60.00} & 52.00 & \textbf{56.00} & 56.00 & \textbf{60.00} & $1040 \to \phantom{0}\mathbf{923}$ & $876 \to \mathbf{786}$ \\
    \texttt{LongCodeQA} Repository QA ($N{=}25$)          & $19.2\mathrm{K}$ & 72.00 & \textbf{72.00} & 68.00 & \textbf{72.00} & 68.00 & \textbf{72.00} & $781 \to \phantom{0}\mathbf{687}$ & $\mathbf{690} \to 722$ \\
    \textbf{Structural-Anchor Regime Mean ($N{=}70$)}     & $26.9\mathrm{K}$ & 63.91 {\scriptsize [57.1]} & \textbf{65.27} {\scriptsize [\textbf{57.1}]} & 55.72 & \textbf{59.24} & 57.75 & \textbf{61.50} & $1160 \to \mathbf{1157}$ & $775 \to \mathbf{766}$ \\
    \midrule
    \textbf{All 9 Benchmarks Overall ($N{=}205$)}         & $40.8\mathrm{K}$ & 73.62 {\scriptsize [67.8]} & \textbf{74.92} {\scriptsize [\textbf{68.3}]} & 65.49 & \textbf{66.92} & 68.62 & \textbf{70.62} & $1517 \to \mathbf{1462}$ & $876 \to \mathbf{821}$ \\
    \bottomrule
  \end{tabular}}
  \vspace{1pt}
  {\scriptsize $^\dagger$On \texttt{MuSiQue-64K}, attenuating high-frequency query cross-waves via plane-wise Wiener-2D projection (Appendix~\ref{sec:app_qk_ablation}) further lifts full-budget score to $\mathbf{66.79}$ at $2{,}456$ tokens.}
  \vspace{-3pt}
\end{table*}

We evaluate our framework across the three evidence levels in Section~\ref{sec:intro}: Section~\ref{sec:exp_e2e} tests Level~3 natural activations, causal four-term interventions, and end-to-end reasoning on frozen \textbf{Qwen4-35B}, while Section~\ref{sec:exp_regime2} pairs Level~1 weight audits with Level~2 directional counterfactuals across all five frontier families.

\subsection{Level 3: Causal Selector Decomposition and End-to-End Reasoning}
\label{sec:exp_e2e}

\begin{figure*}[t]
  \centering
  \includegraphics[width=\textwidth]{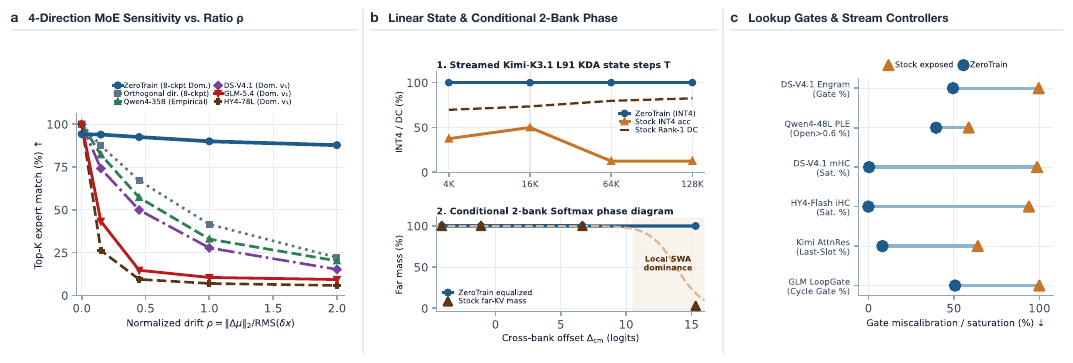}
  \vspace{-0.13in}
  \caption{\textbf{Level~2 counterfactual evaluations on official single-layer Safetensors weights across five frontier families.}
  \textbf{a:} Four-direction MoE routing sensitivity across normalized drift $\rho = \|\Delta\mu\|_2 / \mathrm{RMS}(\delta x)$: dominant $v_1(P W_r)$ drift rapidly degrades specialist overlap across \texttt{Sigmoid} and \texttt{Softmax} routers, whereas orthogonal, random, and empirical drift degrade gradually; side-branch restoration preserves specialist routing under worst-case drift.
  \textbf{b:} On \textbf{Kimi-K3.1} linear attention (top), rank-one background dominance degrades 4-bit state recall over streamed sequences unless post-convolution causal centering is applied; on \textbf{DeepSeek-V4.1} hybrid attention (bottom), the cross-bank phase diagram shows a sharp transition into local dominance once $\Delta_{\mathrm{cm}}$ crosses threshold, prevented by cross-bank equalization.
  \textbf{c:} Lookup-memory collision gates and stream or depth controllers before (brown) and after (blue) entrance centering.}
  \label{fig:regime2_proof}
\end{figure*}

\begin{table*}[t]
  \centering
  \caption{\textbf{Level~2 isolated real-weight counterfactuals across non-rotary and multi-bank interfaces.} Every row runs the exact module operator on official Safetensors parameters under seed-locked inputs. For MoE routers under normalized drift $\rho{=}0.45$, separate columns compare equal-norm \textbf{Random}-direction drift, worst-case \textbf{Dominant} $v_1(P W_r)$ drift, and \textbf{ZeroTrain} under dominant drift (full sweeps in Appendix~\ref{sec:app_modules}).}
  \label{tab:regime2_summary}
  \vspace{1pt}
  \fitwidth{\footnotesize
  \renewcommand{\arraystretch}{0.98}
  \setlength{\tabcolsep}{4.0pt}
  \begin{tabular}{@{}llllrrr@{}}
    \toprule
    \textbf{Interface Class} & \textbf{Official Checkpoint \& Layer} & \textbf{Counterfactual Condition} & \textbf{Evaluation Metric} & \textbf{Stock (Rand.)} & \textbf{Stock (Dom.)} & \textbf{ZeroTrain} \\
    \midrule
    \multirow{4}{*}{MoE Router}
      & \texttt{HY4-78L} L21 (256E \texttt{Sigmoid})       & Drift ratio $\rho{=}0.45$ & Top-8 expert match (\%) $\uparrow$  & 62.8 &  9.4 & \textbf{93.4} \\
      & \texttt{GLM-5.4} L50 (256E 2-cycle \texttt{Sigmoid})& Drift ratio $\rho{=}0.45$ & Top-8 expert match (\%) $\uparrow$  & 64.8 & 14.7 & \textbf{92.2} \\
      & \texttt{Kimi-K3.1} L93 (896E \texttt{Sigmoid})     & Drift ratio $\rho{=}0.45$ & Top-16 expert match (\%) $\uparrow$ & 69.0 & 14.8 & \textbf{93.1} \\
      & \texttt{Qwen3.8-2.4T} L90 (512E \texttt{Softmax})  & Drift ratio $\rho{=}0.45$ & Top-10 expert match (\%) $\uparrow$ & 62.6 &  2.9 & \textbf{90.8} \\
    \midrule
    \multirow{2}{*}{Linear State}
      & \texttt{Kimi-K3.1} L91 (\texttt{KDA} recurrent)    & 128K stream, 4-bit state  & Early-needle Top-1 acc (\%) $\uparrow$ & -- & 12.5 & \textbf{100.0} \\
      & \texttt{Qwen3.8-2.4T} L90 (\texttt{GDN} recurrent) & 128K stream, 4-bit state  & Early-needle Top-1 acc (\%) $\uparrow$ & -- & 12.5 & \textbf{100.0} \\
    \midrule
    \multirow{2}{*}{Sink \& 2-Bank}
      & \texttt{DeepSeek-V4.1} L36 (virtual sink, 1-bank)  & Key-mean shift $c{=}-3.0$ & Real-token readout mass (\%) $\uparrow$ & -- &  8.9 & \textbf{66.2} \\
      & \texttt{DeepSeek-V4.1} L20 far + L36 local         & Mismatch $\Delta_{\mathrm{cm}}{=}+15.3$ & Distant-evidence mass (\%) $\uparrow$ & -- &  2.9 & \textbf{99.9} \\
    \midrule
    \multirow{2}{*}{Lookup Memory}
      & \texttt{DeepSeek-V4.1} L01 (\texttt{Engram} Head~2)& Unrelated hash collisions & Mean gate value (neutral $0.50$)    & -- & 0.996 & \textbf{0.495} \\
      & \texttt{Qwen4-Exp} L01 (\texttt{PLE} lookup)       & Unrelated hash collisions & False-open rate $>0.6$ (\%) $\downarrow$ & -- & 58.7 & \textbf{39.6} \\
    \midrule
    \multirow{3}{*}{Stream / Depth}
      & \texttt{DeepSeek-V4.1} L02 (Sinkhorn 4-stream)     & $v_1$-aligned stream drift & Pre-Sinkhorn saturation (\%) $\downarrow$ & -- & 98.7 & \textbf{0.4} \\
      & \texttt{HY4-Flash} L00 (4-stream \texttt{iHC})     & $v_1$-aligned stream drift & Gate saturation rate (\%) $\downarrow$ & -- & 93.9 & \textbf{0.0} \\
      & \texttt{Kimi-K3.1} L92 (12-block \texttt{AttnRes}) & Cross-depth slot drift     & Depth-distribution KL $\downarrow$  & -- & 4.338 & \textbf{0.001} \\
    \bottomrule
  \end{tabular}}
  \vspace{-2pt}
\end{table*}

\paragraph{Causal phase inversion and operating-point protection under rotary-key projection.}
Evaluating untouched evidence blocks cached across all ten sparse layers of frozen \textbf{Qwen4-35B} (Table~\ref{tab:e2e_sparse_main} and Figure~\ref{fig:helix_cot}b) isolates the opposing roles of key means in Section~\ref{sec:regime1_indexer} using the exact same rotary-key operator deployed end-to-end. Holding content matching, query vectors, and unrotated channels fixed while inverting the oscillatory rotary key-mean wave ($+f^{\mathrm{osc}} \to -f^{\mathrm{osc}}$) reverses margin shifts monotonically across the zero-wave crossover: former anti-phase troughs become peaks while former peaks drop into troughs. Conversely, naively erasing the full-spectrum key mean destroys sub-cycle recency, and dropping the unrotated key baseline $\bar{\mu}_k^N$ scrambles multi-head $\operatorname{ReLU}$ sparsity---both collapsing recall far below the stock selector (Table~\ref{tab:e2e_sparse_main} and Figure~\ref{fig:intro}c). By attenuating only multi-cycle rotary key planes via $w_m^*$ (Eq.~\ref{eq:zerotrain_key_only}), \textbf{ZeroTrain} lifts anti-phase trough recall and overall tight-budget selection significantly in \texttt{BF16}, and under 2-bit key compression (\texttt{INT2}) outperforms both uncentered quantization and \textbf{PRO-KV} full-carrier restoration---which re-injects blind zones upon dequantization---while recovering trough visibility across official \textbf{DeepSeek-V4.1}, \textbf{Qwen4-Exp}, \textbf{GLM-5.4}, and \textbf{HY4} selectors (Appendix Table~\ref{tab:app_indexer_matrix}).

\paragraph{End-to-end reasoning across scattered retrieval and fixed-layout repositories.}
Across consecutive decoding steps, rotary-key \textbf{ZeroTrain} sharply reduces multi-flicker trajectories on frozen \textbf{Qwen4-35B} (Figure~\ref{fig:intro}b). In native forty-layer \texttt{BF16} greedy decoding at the official selection budget ($B{=}2048$; Table~\ref{tab:e2e_cot_main} and Figure~\ref{fig:helix_cot}c), this exact same operator (Eq.~\ref{eq:zerotrain_key_only}) directly validates functional duality:
\begin{itemize}[leftmargin=1.25em,itemsep=1.2pt,topsep=1.2pt]
  \item \textbf{Consistent gains in accuracy, tight-budget completion, and reasoning length:} Removing multi-cycle rotary key waves while keeping unrotated (\texttt{NoPE}) anchors and query probes untouched outperforms \textbf{Stock $@2048$} across \emph{both} task regimes---lifting overall full-budget accuracy, exact-match rate, and tight-budget completion ($@1536$ and $@2048$) while shortening both mean and median generation traces. Gains are especially pronounced on ultra-long understanding (\texttt{LongBench-v2}), multi-hop graph search (\texttt{GraphWalks}), and cross-file code completion (\texttt{RepoBench-P}), while financial tables (\texttt{DocMath}) and repository QA (\texttt{LongCodeQA}) retain full-budget accuracy alongside faster tight-budget completion.
  \item \textbf{Why leaving query probes and \texttt{NoPE} untouched is decisive on frozen weights:} Controlled five-way ablations in Appendix~\ref{sec:app_qk_ablation} compare rotary-key \textbf{ZeroTrain} against two-sided rotary centering, plane-wise Wiener-2D query weighting, and four-slice (\texttt{RoPE}+\texttt{NoPE}) centering across both cached blocks and all $205$ end-to-end tasks. While additionally subtracting query means boosts isolated single-step recall and rescues distractor-heavy four-hop chains (\texttt{MuSiQue-64K}), altering unrotated or mid-frequency query means post-hoc disturbs file-header, changelog, and class-cast anchors co-adapted during pretraining (boxed verbatim traces in Appendix~\ref{sec:app_qwen4_cases}). Eliminating rotary mean interference \emph{during training} would instead let the network bind structural anchors through dedicated content channels without trading off rotary visibility.
\end{itemize}

\subsection{Levels 1 and 2: Weight Audits and Conditional Counterfactuals}
\label{sec:exp_regime2}

Figure~\ref{fig:regime2_proof} and Table~\ref{tab:regime2_summary} map conditional structural sensitivity across official single-layer weights of all five families:
\begin{itemize}[leftmargin=1.25em,itemsep=1.0pt,topsep=1.0pt]
  \item \textbf{Directional MoE router sensitivity:} Along worst-case direction $v_1(P W_r)$, both \texttt{Sigmoid} (\textbf{HY4}, \textbf{GLM-5.4}, \textbf{Kimi-K3.1}) and \texttt{Softmax} (\textbf{Qwen4}) routers lose specialist overlap rapidly at moderate drift, whereas orthogonal, random, and empirical \textbf{Qwen4-35B} drift degrade far more gradually until large offsets compress \texttt{RMSNorm} variance (Figure~\ref{fig:regime2_proof}a). Pre-norm subspace projection and side-branch anchor locking (Eq.~\ref{eq:anchor_lock}) preserve specialist routing across all eight checkpoints without disturbing the router nullspace.
  \item \textbf{Low-bit linear states, virtual sinks, dual-bank Softmax, and steep gates:} Post-convolution causal centering prevents rank-one background dominance from saturating 4-bit recurrent states on \textbf{Kimi-K3.1} and \textbf{Qwen3.8-2.4T} (Figure~\ref{fig:regime2_proof}b, top; matching end-to-end online hybrid state compression in \citealp{cheng2026hybrid}); anchor key-to-sink and cross-bank equalization prevent virtual-sink shutoff (\textbf{DeepSeek-V4.1}, \textbf{HY4}) and two-bank local hijacking (Figure~\ref{fig:regime2_proof}b, bottom); and entrance centering recalibrates lookup collision gates and stream or depth mixers (Figure~\ref{fig:regime2_proof}c).
\end{itemize}

%% file: sections/05_conclusion.tex
\section{Related Work, Limitations, and Conclusion}
\label{sec:conclusion}

\paragraph{Related work.}
Bias-free projections with per-token normalization~\cite{zhang2019root,chowdhery2023palm,touvron2023llama,liu2024deepseekv3} are standard in modern LLMs, where prior work studied token anisotropy~\cite{ethayarajh2019contextual,timkey2021all,su2021whitening} and attention sinks~\cite{xiao2024efficient,sun2024massive,gu2025when,qiu2025gated}. Concurrent dense KV compression studies observe pre-\texttt{RoPE} Q/K concentration around nonzero means: \textbf{TriAttention}~\cite{mao2026triattention} scores dense KV importance via the resulting trigonometric series, while \textbf{CarrierKV}~\cite{luo2026carrierkv} and \textbf{PRO-KV}~\cite{mohamed2026prokv} center keys pre-quantization and restore the full rotary carrier afterward. Whereas those methods \emph{preserve} the carrier, we show when preserving it turns a continuous dense prior into a discrete pruning barrier inside hard sparse selectors~\cite{yuan2025native,lu2025moba}. Our analysis complements post-\texttt{RoPE} pooling studies (\textbf{Prism}, \citealp{wang2026prism}; \citealp{zhu2026periodic}) by explaining blind zones in unpooled selectors, extends online hybrid recurrent-state and KV compression~\cite{cheng2026hybrid} across frontier routing and gating interfaces, and differs from \textbf{WavePrune}~\cite{du2026waveprune} by attenuating static mean interference rather than high-frequency content.

\paragraph{Open training-lifecycle questions and limitations.}
Beyond frozen inference, shared activation means inject rank-one outer products $\bar{g}\mu^\top$ into backward gradients and impose distance-periodic credit-assignment masks during sparse training---motivating falsifiable hypotheses for matrix-orthogonalizing versus coordinate-adaptive optimizers (\textbf{Muon}~\cite{jordan2024muon,liu2025muon}, \textbf{AdamW}~\cite{loshchilov2019decoupled}), pretraining circuit bootstrapping~\cite{olsson2022context}, and RL working-memory restatement~\cite{guo2025deepseek} in Appendix~\ref{sec:app_training_conjectures}. Three scope boundaries remain: (i) Level-2 single-layer audits map conditional sensitivity under directional drift or low-bit compression rather than natural failure rates across full trillion-parameter runs; (ii) while stationary-preserving projection preserves file and schema anchors co-adapted on frozen \textbf{Qwen4-35B}, native training-time integration remains open to test whether models relocate these anchors into content channels; and (iii) closed-form masks optimize stable-component geometry rather than task loss.

\paragraph{Conclusion.}
Omitting explicit bias parameters does not remove effective biases; modern Transformers rely on shared cross-token activation geometry that supplies constructive static priors alongside operator-specific interference. Formulating entrance repair as minimum-distortion projection---canceling oscillatory rotary waves, relative drift subspaces, and low-bit common-mode spikes while leaving co-adapted query probes, unrotated anchors, and stationary priors intact---recovers sparse-selector blind zones, improves full-budget and tight-budget reasoning while shortening generation traces on frozen \textbf{Qwen4-35B}, and stabilizes exposed interfaces across frontier models without retraining or KV re-encoding.

%% file: sections/06_appendix_theory_modules.tex
\section{Why Neural Networks Need Bias, and How Shared Activation Means Arise and Persist}
\label{sec:app_why_bias}

The main text builds on a functional duality: Transformer blocks without explicit additive biases still require effective affine offsets to operate selectively, and standard per-token normalizers preserve a cross-token shared vector $x_t = \mu + \delta x_t$ that supplies those offsets across internal projections and therefore cannot simply be subtracted from the main residual stream. This opening appendix establishes the generation, utilization, and persistence of $\mu$ empirically before Appendix~\ref{sec:app_theory} presents our mathematical derivations and module geometry.

\subsection{Utilization: Why Internal Projections Rely on Implicit Bias $W\mu_\ell$ and Value Transmission}
\label{sec:app_why_bias_needed}

\begin{figure}[h!]
  \centering
  \includegraphics[width=\textwidth]{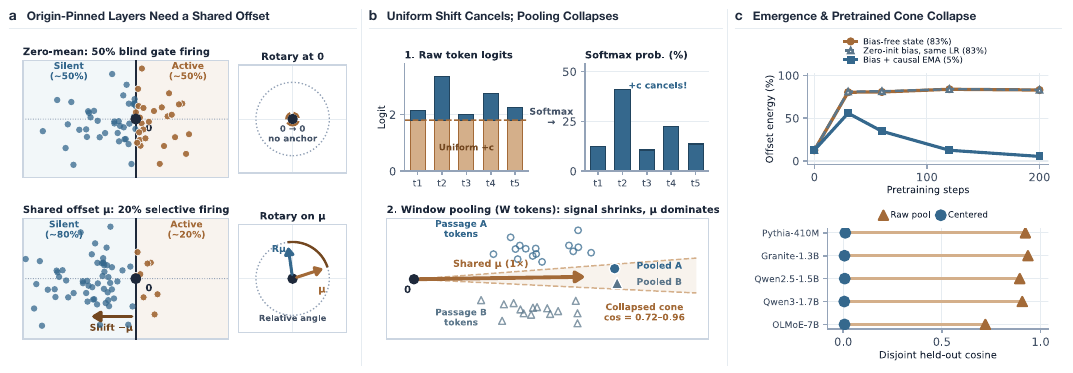}
  \vspace{-0.12in}
  \caption{\textbf{Functional roles of the shared cross-token vector $\mu$, single-bank Key cancellation, and unrotated pooling collapse.}
  \textbf{a:} Without an explicit bias or shared mean $\mu$, origin-pinned $\operatorname{SwiGLU}$ or $\operatorname{GELU}$ gates fire indiscriminately around the origin and rotary vectors lack a smooth relative-distance prior (top). Projecting a shared mean $W_{\mathrm{gate}}\mu < 0$ shifts gates into selective sparsity while low-frequency rotary mean components form a smooth locality envelope (bottom).
  \textbf{b:} Single-bank unrotated Softmax cancels uniform key logit shifts $+c = q^\top\mu_K$ identically while passing value means $\mu_V$ downstream (top), whereas unrotated $W$-token window pooling shrinks zero-mean token variation as $1/\sqrt{W}$ while keeping $\mu$ at full scale, squeezing unrelated passages into a narrow common cone (bottom).
  \textbf{c:} Even on zero-skew synthetic pretraining, networks rapidly maintain a large shared offset unless explicit biases are paired with cross-token running centering (top); removing $\hat{\mu}_\ell$ at the pooling interface eliminates held-out passage cone collapse across pretrained backbones (bottom).}
  \label{fig:app_why_bias_needed}
\end{figure}

\begin{table}[h!]
  \centering
  \caption{\textbf{Module-isolated mean knockouts across five pretrained models (including Value-channel transmission).}
  Entries report held-out HotpotQA perplexity ($\downarrow$) when the disjoint-corpus post-norm mean $\hat{\mu}_\ell$ is subtracted solely before one module site across all layers. Subtracting $\hat{\mu}_\ell$ before \textbf{Gate-Only} collapses gate selectivity and subtracting $\hat{\mu}_\ell$ before \textbf{Value-Only} removes implicit attention-output biases $W_o\mu_V$, both inducing severe perplexity degradation compared with equal-norm random-direction subtraction (\textbf{Rand.\ Dir.}).}
  \label{tab:app_internal_knockout}
  \vspace{3pt}
  \fitwidth{\footnotesize
  \renewcommand{\arraystretch}{1.03}
  \setlength{\tabcolsep}{4.0pt}
  \begin{tabular}{@{}lrrrrrrrrc@{}}
    \toprule
    \textbf{Pretrained Model} & \textbf{Intact} & \textbf{Readout} & \textbf{Dense Q/K} & \textbf{Value-Only} & \textbf{Up-Only} & \textbf{Gate-Only} & \textbf{Full FFN} & \textbf{Rand.\ Dir.} & \textbf{Gate Pos.\ Rate} \\
    \midrule
    Pythia-410M (LN)     & 16.11 & 127.8 & 2,153             & 67.9              & N/A   & N/A              & $6.4{\times}10^4$ & 451.1 & $17.3\% \to 48.9\%$ \\
    Granite-1.3B (RMS)   &  7.76 &  40.7 & $1.3{\times}10^4$ & $3.2{\times}10^5$ & 1,439 & $1.9{\times}10^6$ & $8.6{\times}10^4$ &  11.1 & $35.5\% \to 58.0\%$ \\
    Qwen2.5-1.5B (RMS)   &  9.82 &  98.2 & 1,392             & 4,381             &   885 & $3.3{\times}10^6$ & $3.3{\times}10^6$ &  88.1 & $19.5\% \to 48.1\%$ \\
    Qwen3-1.7B (RMS+QKN) & 13.44 &  88.3 & $3.5{\times}10^5$ & $3.3{\times}10^6$ & 3,364 & $3.3{\times}10^6$ & $2.2{\times}10^6$ & 107.0 & $21.0\% \to 49.8\%$ \\
    OLMoE-7B (RMS+QKN)   &  8.53 &  47.8 & 1,786             & $1.0{\times}10^6$ &  40.9 & 627.0            & $5.3{\times}10^3$ &   9.4 & $36.4\% \to 47.3\%$ \\
    \bottomrule
  \end{tabular}}
\end{table}

Decomposing any post-normalization state $x_{\ell,t} \in \mathbb{R}^d$ into its cross-token expectation $\mu_\ell = \mathbb{E}_t[x_{\ell,t}]$ and zero-mean variation $\delta x_{\ell,t} = x_{\ell,t} - \mu_\ell$ yields $W x_{\ell,t} = W\mu_\ell + W\delta x_{\ell,t}$. A single shared vector $\mu_\ell$ thus supplies distinct \textbf{implicit bias vectors} $b_{\mathrm{eff}} = W\mu_\ell$ simultaneously to every downstream projection in the block. Figure~\ref{fig:app_why_bias_needed}a and Table~\ref{tab:app_internal_knockout} demonstrate three distinct functional roles empirically:
\begin{enumerate}[leftmargin=1.3em,itemsep=1.5pt,topsep=1.5pt]
  \item \textbf{Selective feed-forward gate thresholds:} Gated nonlinearities ($\operatorname{SiLU}(z) = z\sigma(z)$) have their transition pinned at $z = 0$. Across all pretrained $\operatorname{SwiGLU}$ models in Table~\ref{tab:app_internal_knockout}, subtracting disjoint $\hat{\mu}_\ell$ solely before \textbf{Gate-Only} shifts empirical gate-opening rates from selective sparsity toward nearly half of all channels (Figure~\ref{fig:app_internal_mechanisms}a) and degrades perplexity orders of magnitude more severely than subtracting $\hat{\mu}_\ell$ before the linear \textbf{Up-Only} branch or along an equal-norm random direction. To test static bias substitution without algebraic tautology, when we center live evaluation documents per sequence ($x_t - \bar{x}^{(D)}$) at the FFN entrance and add back a \emph{disjoint} corpus static vector $+W_{\mathrm{gate}}\hat{\mu}_{\mathrm{cal}}$, perplexity recovers by roughly three orders of magnitude across $\operatorname{SwiGLU}$ backbones while leaving a moderate residual gap relative to intact execution---confirming that $\bar{x}^{(D)}$ carries both a static implicit gate bias and document-specific domain context.
  \item \textbf{Value-channel bias transmission alongside dense rotary priors:} While unrotated Softmax cancels $\mu_K$, its normalized convex combination passes $\mu_V = W_v\mu_\ell$ at unit gain ($\sum_s \alpha_{ts} v_s = \mu_V + \sum_s \alpha_{ts}\delta v_s$), supplying an attention-independent output bias $W_o\mu_V$ to the residual stream. Knocking out $\hat{\mu}_\ell$ solely before \textbf{Value-Only} causes catastrophic perplexity failure across every RMSNorm backbone in Table~\ref{tab:app_internal_knockout}, directly confirming active reliance on Value-channel mean transmission. Meanwhile, in \textbf{Dense Q/K} with RoPE, low-frequency rotary mean products act as a continuous, strictly positive locality prior, while $W_{\mathrm{out}}\mu_L$ provides token frequency priors at \textbf{Readout}.
\end{enumerate}

\subsection{Generation, Gradient Amplification, Persistence, and Why Residual Centering Fails}
\label{sec:app_why_bias_causes_it}

\begin{figure}[h!]
  \centering
  \includegraphics[width=\textwidth]{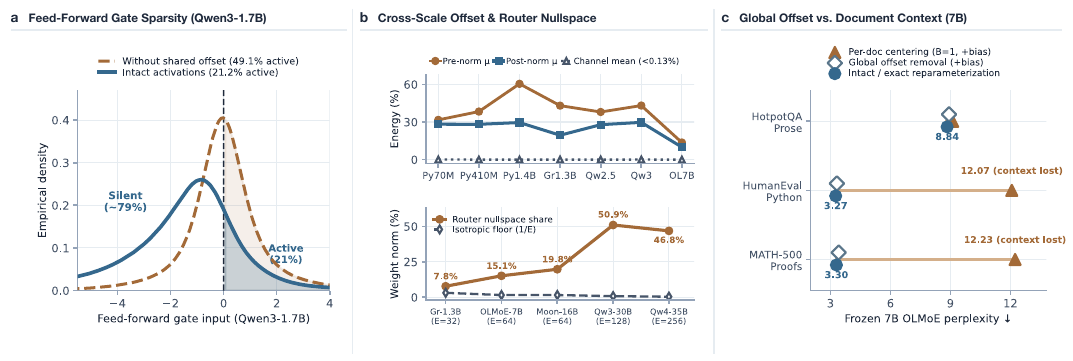}
  \vspace{-0.12in}
  \caption{\textbf{Empirical gate-threshold shifts, persistence of $\mu_\ell$ across per-token normalizers, and loss of document context under residual centering.}
  \textbf{a:} Empirical $\operatorname{SwiGLU}$ gate pre-activation density on \textbf{Qwen3-1.7B}: intact states keep most gates closed and selective (blue), whereas removing $\hat{\mu}_\ell$ centers pre-activations near zero (brown).
  \textbf{b:} Substantial cross-token mean energy persists across model scales because LayerNorm's per-token channel-mean direction $\mathbf{1}_d$ is nearly orthogonal to $\mu_\ell$ (top); in MoE routers, substantial router weight norm aligns with the common-mode subspace (bottom).
  \textbf{c:} On frozen \textbf{OLMoE-7B} evaluated per document, subtracting each document's sequence mean directly inside the residual stream erases domain context and severely degrades code and math perplexity.}
  \label{fig:app_internal_mechanisms}
\end{figure}

\begin{figure}[h!]
  \centering
  \includegraphics[width=\textwidth]{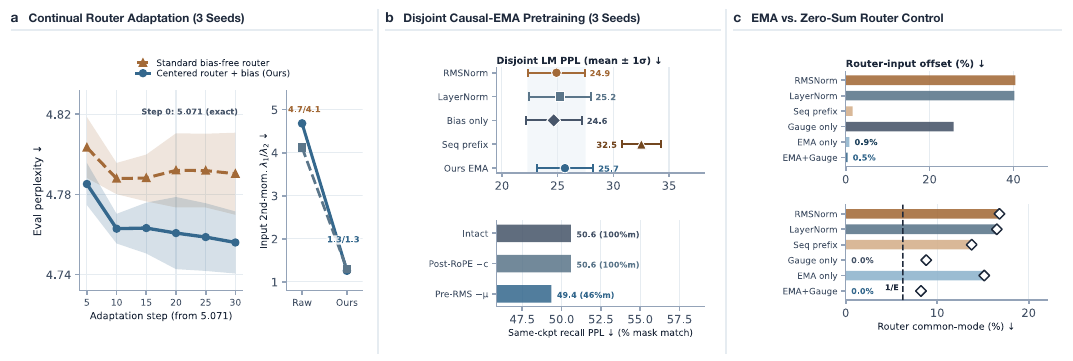}
  \vspace{-0.12in}
  \caption{\textbf{Controlled pretraining and router-adaptation verification of shared-mean persistence and implicit bias reliance.}
  \textbf{a:} Continual MoE router adaptation: centering router inputs with explicit bias restoration preserves exact initial equivalence while improving the input second-moment condition number and accelerating perplexity reduction.
  \textbf{b--c:} Controlled block-sparse MoE pretraining: standard \texttt{RMSNorm}, per-token \texttt{LayerNorm}, and naive \texttt{Bias only} (without cross-token centering) all retain large router-input common-mode energy, whereas pairing explicit biases with cross-token running EMA centering eliminates the shared offset.}
  \label{fig:app_pretrain_causal}
\end{figure}

Figures~\ref{fig:app_internal_mechanisms} and~\ref{fig:app_pretrain_causal} clarify how $\mu_\ell$ arises and persists across training and inference:
\begin{enumerate}[leftmargin=1.3em,itemsep=1.2pt,topsep=1.2pt]
  \item \textbf{Initial generation from asymmetric computation:} Even if upstream states were zero-mean and centrally symmetric, $\operatorname{SwiGLU}$ outputs $y = W_d[\operatorname{SiLU}(W_g x)\odot W_u x]$ do not preserve zero mean: because $\operatorname{SiLU}(z) - \operatorname{SiLU}(-z) \equiv z$, pairing $(z,u)$ with $(-z,-u)$ gives $\mathbb{E}[\operatorname{SiLU}(z)u] = \frac{1}{2}\mathbb{E}[(z)(u)] = \frac{1}{2}\mathbb{E}[zu]$, which is strictly non-zero whenever gate and up projections correlate. Skewed token embeddings, attention aggregation over shared sink tokens, explicit normalization biases (such as pre-\texttt{RoPE} $b_k$ in \textbf{GLM-5.4} and \textbf{HY4-78L}), and per-token \texttt{RMSNorm} reweighting of skewed distributions further contribute initial common-mode offsets without requiring \texttt{bias=False}.
  \item \textbf{Gradient utilization and the role of \texttt{bias=False}:} Under gradient descent on $z_t = w^\top(\mu + \delta x_t)$ with loss derivative $g_t = \partial\mathcal{L}_t/\partial z_t$, the common-mode component of $\nabla_w\mathcal{L} = \mathbb{E}_t[g_t]\mu + \mathbb{E}_t[g_t\delta x_t]$ updates $b_{\mathrm{eff}} = w^\top\mu$ by $\Delta b_{\mathrm{eff}}^{\mathrm{common}} = -\eta\,\mathbb{E}_t[g_t]\|\mu\|_2^2$, providing a $\|\mu\|_2^2$-amplified bias channel relative to a unit scalar bias update $\Delta b = -\eta\,\mathbb{E}_t[g_t]$. Because this shared channel remains effective even when \texttt{bias=True}, simply turning on additive biases does not eliminate $\mu_\ell$; only pairing \texttt{bias=True} with cross-token running EMA centering redirects offset learning into explicit biases (Figure~\ref{fig:app_why_bias_needed}c and Figure~\ref{fig:app_pretrain_causal}c). Removing explicit biases (\texttt{bias=False}) eliminates the explicit channel altogether and locks in functional dependence on $W\mu_\ell$.
  \item \textbf{Persistence across residuals and per-token norms, and why residual centering fails:} Residual connections propagate expectations directly ($\mu_{\ell+1} = \mu_\ell + \mathbb{E}_t[F_\ell(x_{\ell,t})]$), while \texttt{RMSNorm} omits centering and per-token \texttt{LayerNorm} removes only $\mathbf{1}_d/\sqrt{d}$, which is nearly orthogonal to balanced-sign $\mu_\ell$ (Figure~\ref{fig:app_internal_mechanisms}b). Furthermore, within any document $D$, the sequence mean $\bar{x}_\ell^{(D)} = \mu_\ell + \Delta\bar{x}_{\ell,\mathrm{ctx}}^{(D)}$ mixes static $\mu_\ell$ with genuine document-level domain context $\Delta\bar{x}_{\ell,\mathrm{ctx}}^{(D)}$; subtracting $\bar{x}_\ell^{(D)}$ on the residual backbone erases domain context and degrades code and math perplexity (Figure~\ref{fig:app_internal_mechanisms}c and Table~\ref{tab:app_aux_summary}). Thus, interventions on frozen models must operate selectively at exposed module entrances.
\end{enumerate}

\section{Visual Geometry, Mathematical Derivations, and Resolution/Sink Analyses}
\label{sec:app_theory}

We next visualize how $\mu$ distorts exposed modules geometrically and spectrally (Section~\ref{sec:app_visual_atlas}), and then present complete derivations for the four-term bilinear attenuation, the $1 - \operatorname{sinc}^2$ variance mask, multi-head $\operatorname{ReLU}$ ranking sensitivity, \texttt{QK-Norm} resolution compression, virtual attention sinks, and cross-layer feedback (Section~\ref{sec:app_sinc_proof}).

\subsection{Geometric and Spectral Visualizations of Exposed Modules}
\label{sec:app_visual_atlas}

\begin{figure}[h!]
  \centering
  \includegraphics[width=\textwidth]{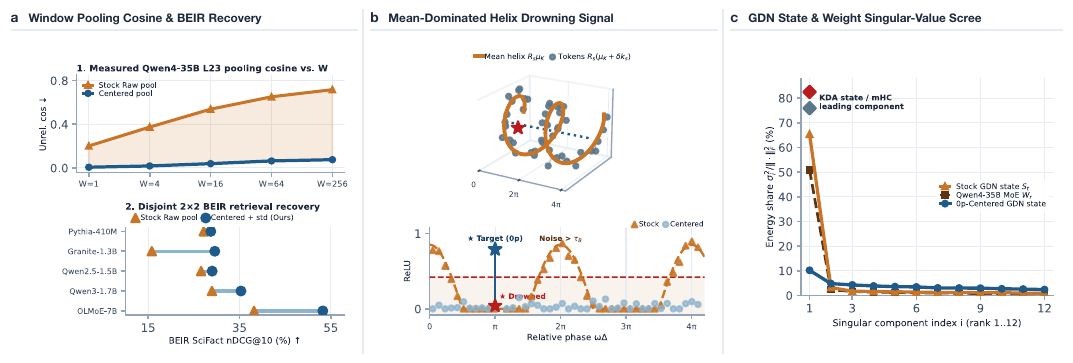}
  \vspace{-0.12in}
  \caption{\textbf{Geometric and singular-value spectral visualizations of how a dominant mean $\mu$ distorts downstream operations.}
  \textbf{a:} \emph{Window pooling empirical scaling and BEIR recovery:} Across unrelated genres on frozen \textbf{Qwen4-35B} activations, widening the pooling window $W$ attenuates zero-mean token variations as $1/\sqrt{W}$ and drives unrelated-document cosine similarity upward, whereas entrance centering keeps unrelated representations nearly orthogonal (top); disjoint centering and variance scaling consistently improve BEIR SciFact retrieval across all five backbones (bottom).
  \textbf{b:} \emph{Mean-dominated 3D rotary helix:} Token keys $R_s(\mu_K + \delta k_s)$ form a narrow tube orbiting the large rotating mean helix $R_s\mu_K$ (top); after query projection and $\operatorname{ReLU}$/Top-$B$ pruning (bottom), the mean carrier promotes unrelated noise above $\tau_B$ at peaks while pulling a true target ($\star$) below $\tau_B$ in troughs---recovered once the oscillatory mean helix is removed (blue $\star$).
  \textbf{c:} \emph{Singular-value scree:} Stock linear-attention states, multi-stream residual mixers, and MoE router weights concentrate Frobenius energy heavily in their leading singular component $\sigma_1$, whereas post-convolution causal centering flattens the state spectrum.}
  \label{fig:app_failure_spectra}
\end{figure}

\begin{table}[h!]
  \centering
  \caption{\textbf{Auxiliary interface controls across pretrained backbones} covering residual context preservation (OLMoE-7B), unrotated BEIR passage pooling, page-centroid KV routing (following Quest~\cite{tang2024quest}), and mid-depth early-exit speculative alignment.}
  \label{tab:app_aux_summary}
  \vspace{3pt}
  {\footnotesize
  \renewcommand{\arraystretch}{1.05}
  \setlength{\tabcolsep}{5.2pt}
  \begin{tabular}{@{}llccc@{}}
    \toprule
    \textbf{Control Task \& Model} & \textbf{Evaluation Metric} & \textbf{Stock Raw} & \textbf{Residual $-\bar{x}^{(D)}$} & \textbf{Entrance Centered} \\
    \midrule
    OLMoE-7B Router Surgery      & HumanEval / MATH-500 PPL $\downarrow$     & 3.265 / 3.301 & 12.071 / 12.235 & \textbf{3.265} / \textbf{3.301} \\
    Granite-1.3B BEIR Pooling    & SciFact nDCG@10 $\uparrow$ (Doc Cos $\downarrow$) & 15.79 ($0.94$) & 14.00 ($0.01$) & \textbf{29.59} ($\le 0.01$) \\
    OLMoE-7B BEIR Pooling        & SciFact nDCG@10 $\uparrow$ (Doc Cos $\downarrow$) & 38.18 ($0.72$) & 36.77 ($0.01$) & \textbf{53.24} ($\le 0.01$) \\
    Qwen2.5-1.5B / Qwen3-1.7B KV & 25\%-Budget Page QA Macro-F1 $\uparrow$   & 46.5 / 51.1   & --              & \textbf{56.2} / \textbf{59.6} \\
    Qwen2.5 / Qwen3 / OLMoE-7B   & 50\%-Depth Draft Acceptance (\%) $\uparrow$ & 5.8 / 4.1 / 3.5 & --            & \textbf{19.0} / \textbf{12.0} / \textbf{10.9} \\
    \bottomrule
  \end{tabular}}
\end{table}

Figure~\ref{fig:app_failure_spectra} and Table~\ref{tab:app_aux_summary} illustrate three geometric distortions caused by uncentered shared means: (1) unrotated $W$-token window pooling shrinks zero-mean token spread as $\mathcal{O}(1/\sqrt{W})$ while leaving $\mu$ intact, collapsing unrelated passage centroids or page-level KV representations into a narrow cone until entrance centering is applied; (2) planar rotation $R_s\mu_K$ traces a wide cylinder helix whose phase modulates Top-$B$ survival; and (3) outer-product state updates and low-rank gating matrices concentrate spectral energy into a dominant rank-one singular direction.

\subsection{Proofs of Minimum-Distortion Projections, \texttt{QK-Norm} Loss, and Virtual Sinks}
\label{sec:app_sinc_proof}
\label{sec:app_lifecycle}

\paragraph{1. Constrained least-squares derivation of discrete Dirichlet, $1 - \operatorname{sinc}^2$, and query-adaptive masks.}
In rotary plane $m$ (frequency $\omega_m > 0$), modifying pre-rotary queries and keys as $q'_m = q_m - a_m\mu_{q,m}$ and $k'_m = k_m - b_m\mu_{k,m}$ scales the four bilinear terms of Eq.~\eqref{eq:helix_exact} (ignoring quantization rounding) to
\begin{equation}
  \begin{aligned}
    q_m^{\prime\top} R_{-\Delta,m} k'_m \;=\;&
    \delta q_m^\top R_{-\Delta,m}\delta k_m
    + (1 - b_m)\,\delta q_m^\top R_{-\Delta,m}\mu_{k,m} \\
    &+ (1 - a_m)\,\mu_{q,m}^\top R_{-\Delta,m}\delta k_m
    + (1 - a_m)(1 - b_m)\,\mu_{q,m}^\top R_{-\Delta,m}\mu_{k,m}.
  \end{aligned}
  \label{eq:app_four_term_scaled}
\end{equation}
To derive $b_m = w_m^*$ from minimum-distortion reconstruction rather than heuristic variance matching, decompose the rotated key mean $r_m(\Delta) = R_{-\Delta,m}\mu_{k,m}$ over candidate lags $\Delta_g$ (weights $\sum_g p_g = 1$) into its stable expectation $\bar{r}_m = \mathbb{E}_\Delta[r_m(\Delta)]$ plus distance-varying oscillation. Under streaming KV-cache compatibility (allowing only pre-rotary scalar scaling $\tilde{r}_m(\Delta) = (1 - w_m)r_m(\Delta)$), the least-squares objective expands as $J(w_m) = \mathbb{E}_\Delta[\|(1 - w_m)r_m(\Delta) - \bar{r}_m\|_2^2] = (1 - w_m)^2\|\mu_{k,m}\|_2^2 - 2(1 - w_m)\|\bar{r}_m\|_2^2 + \|\bar{r}_m\|_2^2$ since $\|R_{-\Delta,m}\mu_{k,m}\|_2 \equiv \|\mu_{k,m}\|_2$. Setting $\partial J/\partial w_m = 0$ yields the unique optimum
\begin{equation}
  w_m^* \;=\; 1 - \frac{\|\bar{r}_m\|_2^2}{\|\mu_{k,m}\|_2^2}
  \;=\; 1 - \Big|\sum_g p_g e^{i\omega_m\Delta_g}\Big|^2
  \;\xrightarrow{\Delta_j = j s}\; 1 - \left(\frac{\sin(N\omega_m s/2)}{N\sin(\omega_m s/2)}\right)^{\!2}
  \;\xrightarrow{\Delta \sim U[0,2P]}\; 1 - \operatorname{sinc}^2(\omega_m P),
  \label{eq:app_sinc_exact}
\end{equation}
recovering the discrete Dirichlet kernel on uniform block stride $s$ and Eq.~\eqref{eq:sinc_mask} in the continuous limit (at $s{=}4$ on \textbf{Qwen4-35B}, discrete Dirichlet and continuous $1 - \operatorname{sinc}^2$ differ by at most two-thousandths and produce identical recall). If instead one optimizes per-query score stability directly in score space for $f_{g,m} = q_{t,h,m}^\top R_{-\Delta_g,m}\bar{\mu}_{k,m}$, minimizing $\sum_g [(1 - w)f_{g,m} - \bar{f}_m]^2$ yields the \textbf{query-adaptive score-variance mask} $w_{t,h,m}^* = 1 - (\mathbb{E}_g[f_{g,m}])^2 / \mathbb{E}_g[f_{g,m}^2] = \operatorname{Var}_g(f_{g,m}) / \mathbb{E}_g[f_{g,m}^2]$ evaluated in Table~\ref{tab:app_extended_projections}.

\paragraph{2. Constrained orthogonal query projection, boundary behavior, and $\operatorname{ReLU}$ operating-point restoration.}
When optional query-side centering is evaluated alongside rotary-key projection (Appendix~\ref{sec:app_qk_ablation}), let $P_q = q q^\top / \|q\|_2^2$. Removing only the background mean component orthogonal to $q$, $(I - P_q)\bar{\mu}_q$, while restricting the correction to scalar scaling $\gamma\bar{\mu}_q$ minimizes $\|\gamma\bar{\mu}_q - (I - P_q)\bar{\mu}_q\|_2^2 = \gamma^2\|\bar{\mu}_q\|_2^2 - 2\gamma\bar{\mu}_q^\top(I - P_q)\bar{\mu}_q + \|(I - P_q)\bar{\mu}_q\|_2^2$, whose stationary point is
\begin{equation}
  \gamma^* \;=\; \frac{\bar{\mu}_q^\top(I - P_q)\bar{\mu}_q}{\|\bar{\mu}_q\|_2^2}
  \;=\; 1 - \frac{(q^\top\bar{\mu}_q)^2}{\|q\|_2^2\|\bar{\mu}_q\|_2^2}
  \;=\; \sin^2\theta(q, \bar{\mu}_q).
  \label{eq:self_gate}
\end{equation}
Two exact boundary properties hold: (i) when $\gamma^* = 0$ ($q \parallel \pm\bar{\mu}_q$), query-side subtraction vanishes ($a_m = 0$), reducing the two-sided score directly to our default rotary-key \textbf{ZeroTrain} projection $(1 - b_m) = 1 - w_m^*$ in Eq.~\eqref{eq:app_four_term_scaled}; and (ii) on the unrotated slice, $(q_{t,h}^N - \gamma\bar{\mu}_{q,h}^N)^\top k_g^N + \gamma\bar{\mu}_{q,h}^{N\top}\bar{\mu}_k^N(g) \equiv q_{t,h}^{N\top}k_g^N - \gamma\bar{\mu}_{q,h}^{N\top}(k_g^N - \bar{\mu}_k^N(g))$ subtracts local causal key hubness around prefix mean $\bar{\mu}_k^N(g) = \frac{1}{g}\sum_{r=1}^g k_r^N$ (approximating exact per-head $\operatorname{ReLU}$ active-count $K_+$ restoration $b^* = -(u_{(K_+)} + u_{(K_++1)})/2$ without per-step quantile sorting; Table~\ref{tab:app_extended_projections}).

\paragraph{3. Minimum-distortion subspace solutions, \texttt{QK-Norm} resolution loss, virtual sinks, and multi-layer feedback.}
Under Eq.~\eqref{eq:min_distortion} with $H = I$, eliminating relative router drift $A\Delta\mu_t$ ($A = P W_r$ for Softmax routers) with minimum Euclidean input change yields $r^* = A^\dagger A\Delta\mu_t$, preserving all $D - \operatorname{rank}(A)$ nullspace coordinates identically. For \texttt{QK-Norm} on $k_t = \mu + \delta k_t$ ($\|\delta k_t\|_2 \ll \|\mu\|_2$, $\hat{\mu} = \mu/\|\mu\|_2$), first-order expansion gives
\begin{equation}
  \frac{\mu + \delta k_t}{\|\mu + \delta k_t\|_2}
  \;=\; \hat{\mu} + \frac{I - \hat{\mu}\hat{\mu}^\top}{\|\mu\|_2}\,\delta k_t + \mathcal{O}\!\left(\frac{\|\delta k_t\|_2^2}{\|\mu\|_2^2}\right),
  \label{eq:app_qknorm_compression}
\end{equation}
annihilating longitudinal variation along $\hat{\mu}$ and shrinking orthogonal margins by $1/\|\mu\|_2$. In single-bank Softmax with virtual sink $s_{\mathrm{sink}}$, real-token readout mass $M(c) = e^c Z / (e^c Z + e^{s_{\mathrm{sink}}})$ has sensitivity $\partial M/\partial c = M(1 - M)$ and exact target-$M_0$ logit shift $\Delta c = \operatorname{logit}(M_0) - \operatorname{logit}(M)$ (analogous to dual-bank log-ratio restoration $\Delta c = R_0 - R$ for $R = \ln(P_{\mathrm{loc}}/P_{\mathrm{far}})$). Across $L$ layers with local mean Jacobians $J_\ell = \partial\mu_{\ell+1}/\partial\mu_\ell - I$, small mean shifts propagate as $\Delta\mu_L \approx \prod_{\ell=0}^{L-1}(I + J_\ell)\Delta\mu_0$ (training-time implications in Appendix~\ref{sec:app_training_conjectures}).

\section{Module-by-Module Taxonomy, Entrance Projections, and Level-2 Counterfactuals}
\label{sec:app_modules}

Table~\ref{tab:app_master_check_matrix} summarizes at a glance which architectural subsystems are unaffected ($\checkmark$), conditionally sensitive under drift or low-bit compression ($\checkmark\!/\!\boldsymbol{\times}$), or directly exposed ($\boldsymbol{\times}$) across all eight audited checkpoints. Under Eq.~\eqref{eq:min_distortion}, post-hoc entrance correction naturally spans two operating regimes summarized in Table~\ref{tab:app_dual_repairs}: \textbf{Stationary-Preserving Projection} cancels only oscillatory waves or relative drift subspaces while leaving co-adapted priors ($\mu_0$, query probes, unrotated anchors, and router nullspaces) intact for native full-precision inference, whereas \textbf{Dynamic-Range Centering} removes dominant common-mode energy prior to nonlinearities or quantization while restoring scalar baselines under low-bit compression or severe drift. Tables~\ref{tab:app_extended_projections}--\ref{tab:app_linear_engram_hc} then report real-weight counterfactual evaluations across all six module categories, before Appendices~\ref{sec:app_qwen4_card}--\ref{sec:app_kimi_card} examine each model family in a standalone technical report.

\begin{table}[h!]
  \centering
  \caption{\textbf{Closed-form entrance projections across all six exposed module interfaces.} \emph{Stationary-Preserving Projection} leaves co-adapted priors and nullspaces untouched in full-precision decoding; \emph{Dynamic-Range Centering} reclaims numeric range under 2-bit/4-bit compression or severe common-mode drift.}
  \label{tab:app_dual_repairs}
  \vspace{3pt}
  \fitwidth{\footnotesize
  \renewcommand{\arraystretch}{1.18}
  \setlength{\tabcolsep}{5.0pt}
  \begin{tabular}{@{}llll@{}}
    \toprule
    \textbf{Module Interface} & \textbf{Exposed Subspace} & \textbf{Stationary-Preserving Projection (Full Precision)} & \textbf{Dynamic-Range Centering (Low-Bit / Severe Drift)} \\
    \midrule
    1.\ Rotary Selector      & Multi-cycle $R_{-\Delta}\mu_k^R$ & $\tilde{q} = q,\; \tilde{k}^N = k^N,\; \tilde{k}^R = (\mathbf{1} - \mathbf{w}^*)\odot\bar{\mu}_k^R + \delta k^R$ (Eq.~\ref{eq:zerotrain_key_only}) & Two-sided $\sin^2\theta$ query gate + $\mathcal{Q}(\delta k)$ + $\gamma^N N_4$ restore \\
    2.\ Unrotated Selector   & Key hubness $\mu_q^{N\top}\delta k^N$ & Key-drift cancellation $\tilde{k}^N = k^N - (\bar{\mu}_k(t) - \bar{\mu}_{k,\mathrm{anc}})$ & $\tilde{q}^N = q^N - \gamma^N\bar{\mu}_q^N$ with $+\gamma^N N_4$ $\operatorname{ReLU}$ baseline \\
    3.\ MoE Router           & Centered logits $P W_r\Delta\mu_t$ & Nullspace-preserving $\tilde{x}_t = x_t - A^\dagger A\Delta\mu_t$ ($A = P W_r$) & Side-branch anchor mean \& variance lock (Eq.~\ref{eq:anchor_lock}) \\
    4.\ Sink \& Dual-Bank    & Sink / cross-bank $\Delta_{\mathrm{cm}}$ & Untouched Q/K; scalar logit shift $+\Delta c(t)$ to anchor $M_0$ & Per-bank pre-scoring key centering $k_b - \bar{\mu}_b$ \\
    5.\ Linear State         & Rank-1 spike $\mu_v\mu_k^\top$ & Untouched \texttt{FP32}/\texttt{BF16}; rank-1 side split at 4-bit & Post-$\operatorname{SiLU}(\mathrm{Conv1d})$ causal centering before $L_2$ norm \\
    6.\ Lookup \& Mixers     & Origin / $v_1$ gate drift & Relative drift subtraction $\tilde{z}_t = z_t - \Delta\bar{\mu}(t)$ & Pre-norm gating-branch centering $z_t - \bar{\mu}(t)$ \\
    \bottomrule
  \end{tabular}}
\end{table}

\begin{table}[h!]
  \centering
  \caption{\textbf{Master module-by-module status matrix across eight open-weight frontier checkpoints.} $\checkmark$ indicates structural immunity or calibrated single-bank cancellation; $\boldsymbol{\times}$ indicates direct sensitivity to shared activation means or dominant drift stabilized by \textbf{ZeroTrain}; $\checkmark\!/\!\boldsymbol{\times}$ indicates stationary tolerance paired with conditional vulnerability under directional drift, virtual-sink shift gating, low-bit state compression, or pre-norm resolution loss.}
  \label{tab:app_master_check_matrix}
  \vspace{3pt}
  \fitwidth{\footnotesize
  \renewcommand{\arraystretch}{1.12}
  \setlength{\tabcolsep}{3.6pt}
  \begin{tabular}{@{}llccccccc@{}}
    \toprule
    \textbf{Family} & \textbf{Checkpoint} & \textbf{1.\ MoE Router} & \textbf{2.\ Sparse Selector} & \textbf{3.\ Softmax \& Sink} & \textbf{4.\ QK-Norm \& MQA} & \textbf{5.\ Linear State} & \textbf{6.\ Residual / Depth} & \textbf{7.\ Lookup / Readout} \\
    \midrule
    \multirow{3}{*}{Qwen4}
      & \texttt{Qwen3.8-2.4T} & $\checkmark\!/\!\boldsymbol{\times}$ {\scriptsize (Softmax)} & $\checkmark$ {\scriptsize (None)} & $\checkmark$ {\scriptsize (1-bank, Swish gate)} & $\checkmark\!/\!\boldsymbol{\times}$ {\scriptsize (Head QKN)} & $\checkmark\!/\!\boldsymbol{\times}$ {\scriptsize (4-bit GDN)} & $\checkmark$ {\scriptsize (1-stream)} & $\checkmark$ {\scriptsize (No lookup / Softmax)} \\
      & \texttt{Qwen4-Exp} (48L) & $\checkmark\!/\!\boldsymbol{\times}$ {\scriptsize (Softmax)} & $\boldsymbol{\times}$ {\scriptsize (Rotary QSA)} & $\checkmark$ {\scriptsize (1-bank, Sig.\ gate)} & $\checkmark\!/\!\boldsymbol{\times}$ {\scriptsize (Head+Idx QKN)} & $\checkmark\!/\!\boldsymbol{\times}$ {\scriptsize (4-bit GDN)} & $\boldsymbol{\times}$ {\scriptsize (4-stream HC)} & $\boldsymbol{\times}$ {\scriptsize (PLE)} / $\checkmark$ {\scriptsize (Readout)} \\
      & \texttt{Qwen4-35B} (40L) & $\checkmark\!/\!\boldsymbol{\times}$ {\scriptsize (Softmax)} & $\boldsymbol{\times}$ {\scriptsize (Rotary QSA)} & $\checkmark$ {\scriptsize (1-bank, Sig.\ gate)} & $\checkmark\!/\!\boldsymbol{\times}$ {\scriptsize (62\% DC QKN)} & $\checkmark\!/\!\boldsymbol{\times}$ {\scriptsize (4-bit GDN)} & $\boldsymbol{\times}$ {\scriptsize (4-stream HC)} & $\boldsymbol{\times}$ {\scriptsize (PLE)} / $\checkmark$ {\scriptsize (Readout)} \\
    \midrule
    \multirow{2}{*}{HY4}
      & \texttt{HY4-78L}      & $\boldsymbol{\times}$ {\scriptsize (Sigmoid)} & $\boldsymbol{\times}$ {\scriptsize ($1{:}4$ Pre-RoPE)} & $\checkmark\!/\!\boldsymbol{\times}$ {\scriptsize (1-bank + 83 sinks)} & $\checkmark\!/\!\boldsymbol{\times}$ {\scriptsize (Latent + $b_k$)} & $\checkmark$ {\scriptsize (None)} & $\boldsymbol{\times}$ {\scriptsize (4-stream iHC)} & $\checkmark$ {\scriptsize (No lookup / Softmax)} \\
      & \texttt{HY4-Flash} (42L)& $\boldsymbol{\times}$ {\scriptsize (Sigmoid)} & $\boldsymbol{\times}$ {\scriptsize (4-tok M-RoPE)} & $\checkmark\!/\!\boldsymbol{\times}$ {\scriptsize (1-bank + 47 sinks)} & $\checkmark\!/\!\boldsymbol{\times}$ {\scriptsize (Latent QKN)} & $\checkmark$ {\scriptsize (None)} & $\boldsymbol{\times}$ {\scriptsize (4-stream iHC)} & $\boldsymbol{\times}$ {\scriptsize (Engram)} / $\checkmark$ {\scriptsize (Readout)} \\
    \midrule
    DeepSeek
      & \texttt{V4.1-Flash}   & $\checkmark\!/\!\boldsymbol{\times}$ {\scriptsize (softplus / MTP)} & $\boldsymbol{\times}$ {\scriptsize (FP4 $1{:}20$)} & $\boldsymbol{\times}$ {\scriptsize (2-bank + 43 sinks)} & $\checkmark\!/\!\boldsymbol{\times}$ {\scriptsize (Latent + FP4 MQA)} & $\checkmark$ {\scriptsize (None)} & $\boldsymbol{\times}$ {\scriptsize (Sinkhorn mHC)} & $\boldsymbol{\times}$ {\scriptsize (Engram)} / $\checkmark$ {\scriptsize (Readout)} \\
    \midrule
    GLM-5.4
      & \texttt{GLM-5.4} (Loop)& $\boldsymbol{\times}$ {\scriptsize (2-cycle Sigmoid)} & $\boldsymbol{\times}$ {\scriptsize ($1{:}8$ Pre-RoPE)} & $\boldsymbol{\times}$ {\scriptsize (Cycle-1 2-bank, 0 sink)} & $\boldsymbol{\times}$ {\scriptsize (Biased Idx + MQA)} & $\checkmark$ {\scriptsize (None)} & $\checkmark$ {\scriptsize (Layer)} / $\boldsymbol{\times}$ {\scriptsize (Loop)} & $\checkmark$ {\scriptsize (No lookup / Softmax)} \\
    \midrule
    Kimi-K3.1
      & \texttt{K3.1-Pro}     & $\boldsymbol{\times}$ {\scriptsize (896E Sigmoid)} & $\checkmark$ {\scriptsize (NoPE)} / $\boldsymbol{\times}$ {\scriptsize (ReLU+Hub)} & $\checkmark$ {\scriptsize (1-bank, Out gate)} & $\boldsymbol{\times}$ {\scriptsize (Unnorm MQA + $L_2$)} & $\checkmark\!/\!\boldsymbol{\times}$ {\scriptsize (4-bit KDA)} & $\checkmark$ {\scriptsize (Layer)} / $\boldsymbol{\times}$ {\scriptsize (AttnRes)} & $\checkmark$ {\scriptsize (No lookup / Softmax)} \\
    \bottomrule
  \end{tabular}}
\end{table}

\subsection{Category 1: Sparse-Attention Block Selectors}
\label{sec:app_mod_indexer}

Sparse selectors across our census fall into three designs: (1) \textbf{Bias-free \texttt{RMSNorm} + \texttt{RoPE}} (\textbf{Qwen4}, \textbf{DeepSeek-V4.1}, and \textbf{HY4-Flash}), where uncentered post-norm cones enter planar rotations directly; (2) \textbf{Pre-\texttt{RoPE} \texttt{LayerNorm.bias} + cross-layer mask sharing} (\textbf{GLM-5.4} and \textbf{HY4-78L}), where an explicit bias vector $b_k$ is rotated directly and shared across four to eight effective passes; and (3) \textbf{Unrotated multi-head $\operatorname{ReLU}$ selector} (\textbf{Kimi-K3.1}), which is free of rotary cosine troughs while remaining sensitive to static key hubness and uniform-shift $\operatorname{ReLU}$ head competition. Table~\ref{tab:app_indexer_matrix} reports anti-phase trough recall across native floating-point, 4-bit floating-point, and 2-bit integer formats on official frontier selector weights, while Table~\ref{tab:app_extended_projections} reports the complete projection variant ladder and scale-sensitivity audit on frozen \textbf{Qwen4-35B}. Across a sixteenfold sweep of reference half-span $P$, overall selection recall remains tightly stable without tuning, natural query self-gates $\gamma^*$ span a broad non-saturated operating distribution across both rotary and unrotated slices, discrete Dirichlet and continuous $1 - \operatorname{sinc}^2$ masks agree identically at block stride $s{=}4$, and causal baseline restoration $+N_4$ closely matches exact per-head $\operatorname{ReLU}$ active-count ($K_+$) quantile matching while requiring only a single running vector per sparse layer ($256$ bytes in \texttt{BF16}) and zero historical block re-encoding.

\begin{table}[h!]
  \centering
  \caption{\textbf{Extended single-step projection variants, two-sided query/key ablations, and reference-scale stability on frozen \textbf{Qwen4-35B}} ($N{=}1{,}120$ gold blocks across $70$ documents; complementing main-text rotary-key Table~\ref{tab:e2e_sparse_main} along the same anti-phase key-mean trough Bin~1, $N{=}94$). Sweeping reference scale $P \in \{1\mathrm{K}, 2\mathrm{K}, 4\mathrm{K}, 8\mathrm{K}, 16\mathrm{K}\}$ keeps $@2048$ recall tightly stable.}
  \label{tab:app_extended_projections}
  \vspace{2pt}
  \fitwidth{\footnotesize
  \renewcommand{\arraystretch}{1.02}
  \setlength{\tabcolsep}{4.8pt}
  \begin{tabular}{@{}lcrrrrr@{}}
    \toprule
    \textbf{Extended Single-Step Projection Variant (Frozen Qwen4-35B)} & \textbf{Key Cache} & \textbf{Trough $@512$ (\%)} & \textbf{Trough $@2048$ (\%)} & \textbf{Trough Margin} & \textbf{All $@512$ (\%)} & \textbf{All $@2048$ (\%)} \\
    \midrule
    Ablation: Remove Query-Content $\times$ Key-Mean Cross-Wave Only & \texttt{BF16} &  9.57 & 44.68 & $+0.051$ & 55.87 & 79.38 \\
    Ablation: Remove Cross-Waves \& Unrotated Key Hubness Only      & \texttt{BF16} & 15.96 & 50.00 & $+0.296$ & \textbf{59.30} & 82.99 \\
    Score-Space Projection: Constant Mean Only ($P_0$)              & \texttt{BF16} & \textbf{21.28} & 54.26 & $+0.263$ & 56.88 & 81.43 \\
    Pre-Rotary Rotary-Key: Discrete Dirichlet Kernel ($s{=}4$)      & \texttt{BF16} & 17.02 & 53.19 & $+0.267$ & 56.95 & 81.26 \\
    Two-Sided Ablation (\texttt{RoPE}+\texttt{NoPE}, $\sin^2\theta$, $+N_4$; Section~\ref{sec:app_qk_ablation}) & \texttt{BF16} & 20.21 & \textbf{62.77} & $\mathbf{+0.468}$ & 58.93 & \textbf{85.35} \\
    Two-Sided Low-Bit Ablation (\texttt{RoPE}+\texttt{NoPE}, $\sin^2\theta$, $+N_4$) & \texttt{INT2} & \textbf{22.34} & \textbf{68.09} & $\mathbf{+0.501}$ & \textbf{61.10} & \textbf{85.09} \\
    \bottomrule
  \end{tabular}}
\end{table}

\begin{table}[h!]
  \centering
  \caption{\textbf{Category~1 (Sparse Selectors):} Multi-precision anti-phase trough recall on official frontier weights.}
  \label{tab:app_indexer_matrix}
  \vspace{3pt}
  \fitwidth{\footnotesize
  \renewcommand{\arraystretch}{1.03}
  \setlength{\tabcolsep}{4.4pt}
  \begin{tabular}{@{}llcrrrrrr@{}}
    \toprule
    & & & \multicolumn{2}{c}{\textbf{16-Bit (\texttt{BF16})}} & \multicolumn{2}{c}{\textbf{4-Bit (\texttt{FP4})}} & \multicolumn{2}{c}{\textbf{2-Bit (\texttt{INT2})}} \\
    \cmidrule(lr){4-5} \cmidrule(lr){6-7} \cmidrule(lr){8-9}
    \textbf{Checkpoint \& Layer} & \textbf{Offset Source \& Mask Share} & \textbf{Gate $\bar{\gamma}$} & \textbf{Stock} & \textbf{Ours} & \textbf{Stock} & \textbf{Ours} & \textbf{Stock} & \textbf{Ours} \\
    \midrule
    DeepSeek-V4.1 L14 & \texttt{RMSNorm}, $W_k$ $\mathrm{SV}_1{=}44.9\%$ ($1{:}6$) & 0.956 & 0.0 & \textbf{60.9} & 0.0 & \textbf{59.4} & 0.0 & \textbf{45.3} \\
    Qwen4-Exp (48L) L47 & \texttt{RMSNorm}, $W_k$ cone ($1{:}1$)             & 0.926 & 0.0 & \textbf{43.8} & 0.0 & \textbf{38.3} & 0.8 & \textbf{27.3} \\
    GLM-5.4 L38       & Pre-RoPE $\|b_k\|{=}2.23$ ($1{:}8$ loop)          & 0.991 & 0.0 & \textbf{32.8} & 0.0 & \textbf{28.9} & 0.0 & \textbf{21.1} \\
    HY4-78L L77       & Pre-RoPE $\|b_k\|{=}1.07$ ($1{:}4$ share)         & 0.982 & 0.0 & \textbf{21.9} & 0.0 & \textbf{24.2} & 0.0 & \textbf{14.1} \\
    \bottomrule
  \end{tabular}}
\end{table}

\subsection{Category 2: Mixture-of-Experts Routers Under Directional Drift}
\label{sec:app_mod_moe}

Table~\ref{tab:app_moe_full} evaluates eight official router tensors across moderate and severe normalized perturbation ratios $\rho = \|\Delta\mu\|_2 / \mathrm{RMS}(\delta x)$, reporting centered weight sensitivity $\mathcal{S}_{\mathrm{router}} = \sigma_{\max}(P W_r)$, Top-$K$ specialist overlap with clean $\rho{=}0$ routing along the \textbf{Dominant} right singular vector $v_1(P W_r)$ versus an equal-norm \textbf{Random} direction, completely starved experts (\textbf{Dom.\ Unused}), and \textbf{ZeroTrain} anchor restoration (Eq.~\ref{eq:anchor_lock}, using an initial $256$-token in-sequence anchor window) evaluated under worst-case dominant drift. Complementing post-norm anchor locking, applying the minimum-norm subspace projection $\tilde{z}_t = z_t - A^\dagger A\Delta\mu_z$ ($A = P W_r$) prior to \texttt{RMSNorm} on \textbf{Qwen4-35B} L27 keeps Top-$10$ specialist overlap flat across the entire drift sweep while leaving the vast majority of hidden coordinates in the router nullspace completely untouched.

\begin{table}[h!]
  \centering
  \caption{\textbf{Category~2 (MoE Routers):} Directional sensitivity across eight official router tensors at normalized drift $\rho = 0.45\;/\;2.0$.}
  \label{tab:app_moe_full}
  \vspace{3pt}
  \fitwidth{\footnotesize
  \renewcommand{\arraystretch}{1.01}
  \setlength{\tabcolsep}{4.0pt}
  \begin{tabular}{@{}lcrrrrr@{}}
    \toprule
    & & \multicolumn{3}{c}{\textbf{Stock Uncentered ($\rho = 0.45\;/\;2.0$)}} & \multicolumn{2}{c}{\textbf{ZeroTrain on Dom.\ ($\rho = 0.45\;/\;2.0$)}} \\
    \cmidrule(lr){3-5} \cmidrule(lr){6-7}
    \textbf{Official Router Tensor} & $\mathcal{S}_{\mathrm{router}}$ & \textbf{Dom.\ Match} & \textbf{Rand.\ Match} & \textbf{Dom.\ Unused} & \textbf{Match (\%)} & \textbf{Unused} \\
    \midrule
    Qwen3.8-2.4T L90 (512E \texttt{Softmax})   & 4.71 &  2.9 /  0.9 & 62.6 / 17.0 & 434 / 489 & \textbf{90.8} / \textbf{82.2} &  \textbf{22} /  \textbf{82} \\
    Qwen4-Exp 48L L23 (512E \texttt{Softmax})  & 2.99 & 14.8 /  3.6 & 62.4 / 17.9 & 338 / 474 & \textbf{91.3} / \textbf{83.8} &   \textbf{3} /   \textbf{2} \\
    Qwen4-35B L27 (256E \texttt{Softmax})      & 2.19 &  7.0 /  4.8 & 66.8 / 21.9 & 232 / 245 & \textbf{92.7} / \textbf{86.7} &   \textbf{0} /   \textbf{1} \\
    HY4-78L L21 (256E \texttt{Sigmoid})        & 6.02 &  9.4 /  5.8 & 62.8 / 19.0 & 210 / 240 & \textbf{93.4} / \textbf{91.6} &  \textbf{13} /  \textbf{11} \\
    HY4-Flash L17 (512E \texttt{Sigmoid})      & 5.69 & 11.1 /  7.7 & 65.7 / 22.4 & 456 / 489 & \textbf{94.0} / \textbf{90.5} &  \textbf{52} /  \textbf{54} \\
    DeepSeek-V4.1 L36 (384E \texttt{softplus}) & 6.70 & 49.9 / 15.2 & 60.9 / 16.8 & 171 / 340 & \textbf{92.8} / \textbf{90.9} &  \textbf{24} /  \textbf{22} \\
    GLM-5.4 L50 (256E 2-cycle \texttt{Sigmoid})& 4.15 & 14.7 /  9.3 & 64.8 / 21.0 & 215 / 245 & \textbf{92.2} / \textbf{88.6} &  \textbf{29} /  \textbf{29} \\
    Kimi-K3.1 L93 (896E \texttt{Sigmoid})      & 13.64& 14.8 / 11.4 & 69.0 / 30.0 & 850 / 874 & \textbf{93.1} / \textbf{87.9} & \textbf{552} / \textbf{561} \\
    \bottomrule
  \end{tabular}}
\end{table}

\subsection{Categories 3--6: Linear States, Sink/Dual-Bank Softmax, Lookup Gates, and Mixers}
\label{sec:app_mod_rest}

Table~\ref{tab:app_linear_engram_hc} compiles Level-2 real-weight evaluations across Categories~3--6: streamed linear-attention recurrent states under 4-bit state quantization, virtual attention-sink single-bank readout modulation and conditional two-bank Softmax phase transitions, conditional lookup-memory gate miscalibration on unrelated hash collisions, and multi-stream or cross-depth residual controllers.

\begin{table}[h!]
  \centering
  \caption{\textbf{Categories 3--6 Level-2 real-weight counterfactual evaluations} across linear-attention states, virtual-sink and dual-bank Softmax, lookup-memory gates, and residual mixers.}
  \label{tab:app_linear_engram_hc}
  \vspace{3pt}
  \fitwidth{\footnotesize
  \renewcommand{\arraystretch}{1.00}
  \setlength{\tabcolsep}{4.2pt}
  \begin{tabular}{@{}llrrrr@{}}
    \toprule
    \textbf{Module \& Official Tensor} & \textbf{Counterfactual Condition} & \textbf{Stock Primary} & \textbf{Ours Primary} & \textbf{Stock Aux.} & \textbf{Ours Aux.} \\
    \midrule
    \multicolumn{6}{@{}l}{\textbf{(a) Category 3: Linear Recurrent States --- Primary: 4-Bit State Acc (\%) $\uparrow$;\; Aux.: Rank-1 DC Share (\%) $\downarrow$}} \\
    Kimi-K3.1 L91 \texttt{KDA} (conv $|H(0)|{=}0.78$)   & 16K streamed tokens  &  50.0 & \textbf{100.0} & 73.5 & \textbf{13.5} \\
    Kimi-K3.1 L91 \texttt{KDA} (conv $|H(0)|{=}0.78$)   & 128K streamed tokens &  12.5 & \textbf{100.0} & 82.5 & \textbf{14.1} \\
    Qwen3.8-2.4T L90 \texttt{GDN} (conv $|H(0)|{=}0.97$)& 128K streamed tokens &  12.5 & \textbf{100.0} & 83.8 & \textbf{13.6} \\
    \midrule
    \multicolumn{6}{@{}l}{\textbf{(b) Category 4: Virtual-Sink \& Hybrid Dual-Bank Softmax --- Primary: Real / Far Mass (\%) $\uparrow$;\; Aux.: Sink / Local Share (\%) $\downarrow$}} \\
    DeepSeek-V4.1 L36 \texttt{attn\_sink} (1-bank)      & Key-mean shift $c{=}-3.0$      &   8.9 &  \textbf{66.2} & 91.1 & \textbf{33.8} \\
    HY4-78L L00 \texttt{learnable\_sink} ($s_{\mathrm{med}}{=}{+}1.02$) & Key-mean shift $c{=}-3.0$      &   5.6 &  \textbf{54.6} & 94.4 & \textbf{45.4} \\
    DeepSeek-V4.1 L20 far + L36 local                   & Sub-threshold ($\Delta_{\mathrm{cm}}{=}+6.7$) &  99.9 & \textbf{100.0} &  0.1 &  \textbf{0.0} \\
    DeepSeek-V4.1 L20 far + L36 local                   & Super-threshold ($\Delta_{\mathrm{cm}}{=}+15.3$) &   2.9 &  \textbf{99.9} & 97.1 &  \textbf{0.0} \\
    \midrule
    \multicolumn{6}{@{}l}{\textbf{(c) Category 5: Lookup-Memory Gates --- Primary: Collision Gate ($\to 0.50$);\; Aux.: Open Rate $>0.6$ (\%) $\downarrow$}} \\
    DeepSeek-V4.1 L01 \texttt{Engram} Head~2 & Unrelated hash collisions & 0.996 & \textbf{0.495} & 100.0 & \textbf{21.4} \\
    Qwen4-Exp 48L L01 \texttt{PLE} Memory    & Unrelated hash collisions & 0.575 & \textbf{0.499} &  58.7 & \textbf{39.6} \\
    Qwen4-35B L01 \texttt{PLE} Memory        & Unrelated hash collisions & 0.592 & \textbf{0.505} &  62.6 & \textbf{43.1} \\
    HY4-Flash L01 \texttt{Engram} Head~0     & Unrelated hash collisions & 0.573 & \textbf{0.501} &  59.0 & \textbf{41.2} \\
    \midrule
    \multicolumn{6}{@{}l}{\textbf{(d) Category 6: Stream \& Depth Mixers --- Primary: Gate Saturation / Hijack (\%) $\downarrow$;\; Aux.: Gate MAE / KL $\downarrow$}} \\
    DeepSeek-V4.1 L02 Sinkhorn 4-Stream & $v_1$-aligned drift ($\mathrm{SV}_1{=}75.9\%$) &  98.7 &  \textbf{0.4} & 0.133 & \textbf{0.000} \\
    HY4-78L L00 4-Stream \texttt{iHC}   & $v_1$-aligned drift ($\mathrm{SV}_1{=}74.7\%$) &  70.8 & \textbf{13.6} & 0.095 & \textbf{0.001} \\
    HY4-Flash L00 4-Stream \texttt{iHC} & $v_1$-aligned drift ($\mathrm{SV}_1{=}80.5\%$) &  93.9 &  \textbf{0.0} & 0.123 & \textbf{0.001} \\
    Qwen4-Exp 48L L23 Low-Rank \texttt{HC} & $v_1$-aligned drift ($\mathrm{SV}_1{=}50.2\%$) &  25.0 &  \textbf{0.0} & 0.180 & \textbf{0.003} \\
    Kimi-K3.1 L92 12-Block \texttt{AttnRes}& Cross-depth drift ($\|p\|{=}6.18$)             &  64.0 &  \textbf{8.2} & 4.338 & \textbf{0.001} \\
    GLM-5.4 Cycle-1 Loop Region Gate    & 2-cycle drift ($b{=}-0.033$)                   & 100.0 & \textbf{50.7} & 0.503 & \textbf{0.010} \\
    \bottomrule
  \end{tabular}}
\end{table}

%% file: sections/07_appendix_frontier_models.tex

\section{Alibaba Qwen4 Family Technical Report (\texttt{2.4T}, \texttt{48L Exp}, and \texttt{35B-A3B})}
\label{sec:app_qwen4_card}

\subsection{Architectural Design and Key Innovations}

Alibaba's fourth-generation hybrid family~\cite{qwen2026qwen4} spans three open-weight releases that illustrate the transition from dense-global hybrid backbones to fully sparse multi-stream architectures (Table~\ref{tab:app_card_qwen4}). At the top of the scale, \textbf{\texttt{Qwen3.8-2.4T-A95B}} pairs a single-stream residual backbone and dense grouped-query global attention layers (equipped with per-head \texttt{QK-Norm} and \texttt{Swish} output gating) with linear-cost Gated DeltaNet (\texttt{GDN})~\cite{yang2025gated} layers in a three-to-one ratio and a fine-grained \texttt{Softmax} Mixture-of-Experts (MoE) feed-forward network. The fourth-generation sparse checkpoints---\textbf{\texttt{Qwen4-Exp}} (\texttt{Qwen3.8-Flash-Next}) and \textbf{\texttt{Qwen4-35B-A3B}}---retain this three-to-one \texttt{GDN} schedule, per-head \texttt{QK-Norm}, \texttt{Sigmoid} attention output gating, and \texttt{Softmax} MoE, while introducing three additional sparse and multi-path primitives: (i) independent per-layer Query-Aware Sparse Attention (\texttt{QSA}) block selectors (with their own internal \texttt{q\_layernorm} and \texttt{k\_layernorm}) on every global attention layer; (ii) four-stream low-rank Hyper-Connections (\texttt{HC})~\cite{zhu2025hyper} replacing single-stream additive residuals; and (iii) Per-Layer Embedding (\texttt{PLE}) conditional $N$-gram lookup tables gated into every block. Across all three checkpoints, every linear projection, normalization layer, router, selector, residual controller, and output head omits additive bias parameters and virtual attention-sink scalars (leaving only the scalar recurrent step offset \texttt{dt\_bias}).

\begin{table}[h!]
  \centering
  \caption{\textbf{Official Safetensors structural measurements across Alibaba \texttt{Qwen3.8-2.4T} and \texttt{Qwen4-Exp}.}}
  \label{tab:app_card_qwen4}
  \vspace{2pt}
  \fitwidth{\footnotesize
  \renewcommand{\arraystretch}{1.02}
  \setlength{\tabcolsep}{4.3pt}
  \begin{tabular}{@{}lrrrrrr@{}}
    \toprule
    \textbf{Checkpoint \& Layer} & \textbf{Conv DC Ratio} & \textbf{Lag-0/1 Opp.\ (\%)} & \textbf{Main \texttt{q/k\_norm} $\bar{\gamma}$} & \textbf{Sink / Out Gate} & \textbf{4-Stream Inject $\mathrm{SV}_1$} & \textbf{MoE Router $\mathrm{SV}_1$} \\
    \midrule
    \texttt{Qwen3.8-2.4T} L02 (Linear) & 0.894 & 55.8 & $L_2$ norm ($W_b$ 12.6\%) & 0 sink / \texttt{Swish} & Single-stream & 34.9\% \\
    \texttt{Qwen3.8-2.4T} L03 (Dense)  & --    & --   & $0.225\;/\;0.217$         & 0 sink / \texttt{Swish} & Single-stream & 36.4\% \\
    \texttt{Qwen3.8-2.4T} L90 (Linear) & \textbf{0.967} & 57.1 & $L_2$ norm ($W_b$ 13.8\%) & 0 sink / \texttt{Swish} & Single-stream & \textbf{44.9\%} \\
    \texttt{Qwen4-Exp} L01 (Linear)    & \textbf{0.995} & 52.0 & $L_2$ norm                & 0 sink / \texttt{Swish} & 52.1\%        & 26.8\% \\
    \texttt{Qwen4-Exp} L03 (Sparse)    & --    & --   & Head + Idx ($W_k$ 3.0\%)  & 0 sink / \texttt{Sigmoid} & \textbf{67.3\%} & 32.6\% \\
    \texttt{Qwen4-Exp} L23 (Sparse)    & --    & --   & $\mathbf{0.485\;/\;0.485}$ & 0 sink / \texttt{Sigmoid} & 50.2\%        & \textbf{32.7\%} \\
    \texttt{Qwen4-Exp} L47 (Sparse)    & --    & --   & Head + Idx ($W_k$ 2.1\%)  & 0 sink / \texttt{Sigmoid} & 54.0\%        & 29.9\% \\
    \bottomrule
  \end{tabular}}
  \vspace{-6pt}
\end{table}

\subsection{Mixture-of-Experts Routing ($\checkmark\!/\!\boldsymbol{\times}$ Calibrated Stationary Baseline; Directional Drift Sensitivity)}

Unlike contemporary frontier MoE models that adopt unnormalized per-expert \texttt{Sigmoid} or \texttt{softplus} gates, the \textbf{Qwen4} family retains globally normalized \texttt{Softmax} routing prior to top-expert selection, $p_t = \operatorname{softmax}(W_r\,\mathrm{RMSNorm}(z_t))$. Crucially, Softmax does \emph{not} automatically cancel the input mean $\mu_0$: because $W_r\mu_0 \in \mathbb{R}^E$ varies across experts, Softmax cancels only the expert-average scalar $\frac{1}{E}\mathbf{1}^\top W_r\mu_0$ while leaving the centered projection $P W_r\mu_0$ ($P = I - \frac{1}{E}\mathbf{1}\mathbf{1}^\top$) active as a learned specialist prior. Our four-direction sensitivity audit (Table~\ref{tab:app_moe_full}) confirms that if perturbation drift $\Delta\mu_t$ aligns directly with the dominant right singular vector $v_1(P W_r)$ (where $\mathcal{S}_{\mathrm{router}} = \sigma_{\max}(P W_r)$ is substantial), \textbf{Qwen4}'s \texttt{Softmax} routers degrade just as sharply as \texttt{Sigmoid} routers.

Why, then, does \textbf{Qwen4-35B} remain well balanced on ordinary short-to-medium sequences? Evaluating real empirical activation drift on \textbf{Qwen4-35B} reveals that natural drift aligns only weakly with $v_1(P W_r)$, tracking random and orthogonal perturbation curves closely until large normalized drift $\rho$ inflates the \texttt{RMSNorm} denominator $\sqrt{\|\mu_z(t)\|_2^2/D + \sigma_{\mathrm{AC}}^2}$ and compresses dynamic AC routing margins relative to $P W_r\mu_z(t)$. Restoring router inputs to their short-context anchor mean and AC variance on the routing side-branch (Eq.~\ref{eq:anchor_lock}) eliminates both directional drift and variance compression without touching expert feed-forward inputs.

\subsection{Sparse Block Selection and Main Softmax Attention ($\boldsymbol{\times}$ \texttt{QSA} Selector; $\checkmark$ Single-Bank Main Softmax)}

Comparing \textbf{\texttt{Qwen3.8-2.4T}} against \textbf{\texttt{Qwen4-Exp}} and \textbf{\texttt{Qwen4-35B}} cleanly isolates how rotary means transition from soft priors into hard pruning barriers. In \textbf{\texttt{Qwen3.8-2.4T}}, every global attention layer runs single-bank dense Softmax over all preceding tokens without an intermediate pruning gate. While unrotated single-bank Softmax cancels shared key offsets $\mu_K$ identically, rotary dense attention does \emph{not} cancel $q_t^\top R_{s-t}\mu_K$; instead, across independent heads with strictly positive Softmax weights, rotary mean products act as a continuous locality prior that never zeroes candidate visibility.

By contrast, \textbf{\texttt{Qwen4-Exp}} and \textbf{\texttt{Qwen4-35B}} gate global attention through \texttt{QSA}, which pools fixed-stride token blocks, splits channels evenly into rotary (\texttt{RoPE}) and unrotated (\texttt{NoPE}) subspaces, and selects top blocks after $\operatorname{ReLU}$ rectification:
\begin{equation}
  S(t, g) = \sum_{h=1}^{H} w_{t,h}\,\operatorname{ReLU}\!\left(
    \frac{1}{\sqrt{d_{\mathrm{idx}}}}\Big[
      (R_t q_{t,h}^{\mathrm{RoPE}})^\top (R_{s_g} k_g^{\mathrm{RoPE}})
      + (q_{t,h}^N)^\top k_g^N
    \Big]\right).
  \label{eq:rep_qwen4_qsa}
\end{equation}
Pooling across a multi-token block attenuates zero-mean semantic variations while preserving the cross-token key mean $\mu_k$ at full amplitude. Once planar rotations $R_{s_g}$ act on $\mu_k^{\mathrm{RoPE}}$, the shared mean becomes a distance-dependent cosine carrier wave prior to $\operatorname{ReLU}$ and Top-$B$ pruning. Targets sitting in anti-phase troughs drop out of $\mathcal{I}_t$ (and inflate quantization scales under low-bit key compression), while advancing CoT decoding steps sweep distant facts repeatedly across peaks and troughs. Once $\mathcal{I}_t$ is selected, \textbf{Qwen4}'s main attention normalizes over a single unified KV bank and exhibits no two-bank local repetition cliff. Applying asymmetric rotary-key \textbf{ZeroTrain} at the \texttt{QSA} entrance (Eq.~\ref{eq:zerotrain_key_only}) eliminates rotary blind zones while preserving unrotated structural anchors and query probes intact, improving both scattered-retrieval and code-repository reasoning while shortening generation traces (Tables~\ref{tab:e2e_sparse_main} and~\ref{tab:e2e_cot_main}; Sections~\ref{sec:app_qk_ablation}--\ref{sec:app_qwen4_cases}).

\subsection{Attention Sinks, Output Gating, and \texttt{QK-Norm} Geometry ($\checkmark$ Sink-Free Output Gate; $\checkmark\!/\!\boldsymbol{\times}$ Two-Tier \texttt{QK-Norm})}

Inspecting official Safetensors parameters confirms that the entire \textbf{Qwen4} family contains \emph{zero} virtual attention-sink tensors (\texttt{attn\_sink} absent across all layers; Table~\ref{tab:app_card_qwen4}). Instead, following sink-free gated attention~\cite{qiu2025gated}, every global attention layer multiplies its Softmax readout by an input-dependent gate $g_t = \phi(W_g x_t)$ (\texttt{Swish} in \textbf{\texttt{Qwen3.8-2.4T}}, \texttt{Sigmoid} in \textbf{\texttt{Qwen4-Exp}} and \textbf{\texttt{Qwen4-35B}}):
\begin{equation}
  y_t = W_o\!\left[\phi(W_g x_t) \odot \sum_{s \in \mathcal{I}_t} \alpha_{ts}(\mu_V + \delta v_s)\right]
      = W_o\big(\phi(W_g\mu + W_g\delta x_t)\odot\mu_V\big) + W_o\!\left[\phi(W_g x_t)\odot\sum_{s \in \mathcal{I}_t}\alpha_{ts}\delta v_s\right].
  \label{eq:rep_qwen4_gate_qkn}
\end{equation}
Omitting virtual sink logits preserves exact unrotated key-shift cancellation inside single-bank Softmax ($\checkmark$), while $W_g\mu$ calibrates each head's baseline openness and modulates Value-mean transmission $W_o(g_t\odot\mu_V)$ without zeroing attention scores. Simultaneously, \textbf{Qwen4} applies bias-free \texttt{RMSNorm} \texttt{QK-Norm} at \emph{two} separate tiers: per-head \texttt{self\_attn.q\_norm} and \texttt{k\_norm} ($256$-d) on main attention, plus \texttt{indexer.q\_layernorm} and \texttt{k\_layernorm} inside \texttt{QSA}. On untouched \textbf{Qwen4-35B} prefixes, pre-norm shared DC energy accounts for well over half of query norm energy in both \texttt{QSA} and main attention (Figure~\ref{fig:intro}a, panel~4), compressing orthogonal semantic margins by $1/\|\mu\|_2$ via Eq.~\eqref{eq:app_qknorm_compression} ($\checkmark\!/\!\boldsymbol{\times}$). Because pretrained post-norm scales $\gamma$ are calibrated around stationary $\|\mu_0\|_2$, \textbf{ZeroTrain} leaves stationary main-attention \texttt{QK-Norm} intact while centering selector keys after \texttt{k\_layernorm} (or stabilizing pre-norm drift relative to anchor magnitude under extreme domain shift).

\subsection{Linear Recurrent Sequence Modeling ($\checkmark$ Full-Precision Short/Mid; $\boldsymbol{\times}$ Low-Bit State)}

Across all three checkpoints, three-quarters of the network consists of \texttt{GDN} layers that pass projected queries, keys, and values through a four-tap depthwise convolution and $\operatorname{SiLU}$ nonlinearity before updating an associative matrix state $S_t = \alpha_t S_{t-1} + \beta_t(v_t - S_{t-1}k_t)k_t^\top$. Because \textbf{Qwen4} retains explicit rotary position encoding in every fourth global layer, its \texttt{GDN} convolutions faced little pretraining pressure to act as high-pass positional differentiators; Safetensors inspection shows that they pass nearly full DC amplitude (Table~\ref{tab:app_card_qwen4}). Over long sequences, non-zero post-convolution means $\mu_k, \mu_v$ conditionally form a dominant rank-one component $\propto \mu_v\mu_k^\top$ inside $S_t$ despite decay $\alpha_t$ and delta error correction. When $S_t$ is kept in full 32-bit floating-point precision, wide mantissa dynamic range buffers smaller semantic associations alongside this rank-one background spike. When $S_t$ is compressed to low-bit integers for memory-efficient long-context serving, however, the leading singular spike sets the quantization step size and erases early memories---consistent with end-to-end online hybrid \texttt{GDN} state compression~\cite{cheng2026hybrid} and resolved in 4-bit recurrent states by subtracting strictly-prior causal running means after $\operatorname{SiLU}(\mathrm{Conv1d}(\cdot))$ before $L_2$ key normalization (Table~\ref{tab:app_linear_engram_hc}a).

\subsection{Residual Backbone and Multi-Stream Mixing ($\checkmark$ \texttt{2.4T} Additive; $\boldsymbol{\times}$ \texttt{48L/35B} \texttt{HC})}

The residual backbone again highlights why linear identity paths are immune while data-dependent stream gates are exposed. \textbf{\texttt{Qwen3.8-2.4T}} uses classical single-stream additive residuals $z^{(\ell+1)}_t = z^{(\ell)}_t + f_\ell(\mathrm{RMSNorm}(z^{(\ell)}_t))$. Because vector addition applies no data-dependent nonlinear gate, a shared offset in $z^{(\ell)}_t$ neither saturates the residual highway nor blocks gradient propagation, requiring zero intervention. In \textbf{\texttt{Qwen4-Exp}} and \textbf{\texttt{Qwen4-35B}}, however, single-stream addition is replaced by four-stream low-rank Hyper-Connections whose writeback projection $W_{\mathrm{inj}}$ concentrates over half of its Frobenius energy along a single common-mode singular vector (Table~\ref{tab:app_card_qwen4}). Long-context drift along this direction drives sigmoid writeback gates toward boundary saturation; applying anchor restoration strictly on the controller side-branch restores balanced multi-stream mixing without altering the four residual streams themselves (Table~\ref{tab:app_linear_engram_hc}d).

\subsection{Conditional Lookup Memory and Vocabulary Readout ($\boldsymbol{\times}$ \texttt{PLE} Gate; $\checkmark$ \texttt{lm\_head})}

\textbf{\texttt{Qwen3.8-2.4T}} omits external lookup tables and relies entirely on its fine-grained routed experts for factual storage, making it free of memory-gate collision errors. \textbf{\texttt{Qwen4-Exp}} and \textbf{\texttt{Qwen4-35B}} attach per-layer $N$-gram lookup tables (\texttt{PLE}) gated by $g_t = \sigma(\operatorname{sign}(u_t)\sqrt{|u_t|})$, where $u_t$ is the weighted inner product between \texttt{RMSNorm}-scaled hidden states and retrieved memory keys. Because $\operatorname{sign}(u)\sqrt{|u|}$ has infinite derivative at $u{=}0$, uncentered shared-mean alignment magnifies near-zero hash collisions into open gates; centering the query and key inputs solely on the gating branch prior to \texttt{RMSNorm} restores neutral collision filtering (Table~\ref{tab:app_linear_engram_hc}c). Finally, across all three checkpoints, the vocabulary output head $\operatorname{softmax}(W_{\mathrm{vocab}}\,\mathrm{RMSNorm}(z_t))$ normalizes over a single fixed token bank: uniform logit shifts cancel identically, while $W_{\mathrm{vocab}}\mu_{\mathrm{final}}$ encodes a beneficial unigram log-frequency prior that should remain intact.

\subsection{Disentangling Query/Key and \texttt{RoPE}/\texttt{NoPE} Projections Across 205 End-to-End Tasks}
\label{sec:app_qk_ablation}

How do query-side versus key-side and rotary versus unrotated projections interact with frozen weights during multi-thousand-step autoregressive decoding on official \texttt{BF16} \textbf{\texttt{Qwen4-35B-A3B}}? Comparing two-sided four-slice centering (\textbf{Full 4-Slice}), two-sided rotary centering (\textbf{RoPE-Only}), plane-wise SNR-weighted rotary query projection (\textbf{Wiener-2D}), and stationary-preserving rotary-key projection (\textbf{Key-Only}, Eq.~\ref{eq:zerotrain_key_only}) isolates each channel slice cleanly. Rewriting the modified rotary inner product in plane $m$ under pre-rotary adjustments $\tilde{q}_m = q_m - a_m\bar{\mu}_{q,m}$ and $\tilde{k}_m = k_m - b_m\bar{\mu}_{k,m}$ reveals an exact bilinear asymmetry:
\begin{equation}
  \begin{aligned}
    \tilde{q}_m^\top R_{-\Delta,m}\tilde{k}_m
    &= \delta q_m^\top R_{-\Delta,m}\delta k_m
     + (1 - b_m)\,\delta q_m^\top R_{-\Delta,m}\bar{\mu}_{k,m} \\[-1pt]
    &\quad + (1 - a_m)\,\bar{\mu}_{q,m}^\top R_{-\Delta,m}\delta k_m
     + (1 - a_m)(1 - b_m)\,\bar{\mu}_{q,m}^\top R_{-\Delta,m}\bar{\mu}_{k,m}.
  \end{aligned}
  \label{eq:app_qk_asymmetry}
\end{equation}
Three structural consequences follow directly from Eq.~\eqref{eq:app_qk_asymmetry} and are verified across all $205$ benchmarks in Table~\ref{tab:app_qk_e2e_ablation}:
\begin{enumerate}[leftmargin=1.3em,itemsep=1.5pt,topsep=1.5pt]
  \item \textbf{Subtracting unrotated (\texttt{NoPE}) means post-hoc disturbs co-adapted file and header anchors:} Rotary blind troughs originate exclusively in the rotated slice (\texttt{RoPE}, channels $0\text{--}63$), whereas the unrotated slice (\texttt{NoPE}, channels $64\text{--}127$) contains zero distance oscillation ($R \equiv I$). In \textbf{Full 4-Slice} ($a^N = \gamma^N, b^N = 0$ with $+N_4$ restore), subtracting $\gamma^N\bar{\mu}_q^{N\top}\delta k_g^N$ boosts isolated single-step recall when static boilerplate crowds tight or 2-bit caches (Table~\ref{tab:e2e_sparse_main}), but during multi-thousand-step autoregressive code and table reasoning on frozen \texttt{BF16} weights it perturbs top-of-file \texttt{CHANGELOG}, \texttt{import}, and schema anchors that the model co-adapted to score via $\bar{\mu}_q^N$ (dropping \texttt{LongCodeQA} from $72.00$ to $64.00$ and \texttt{DocMath} from $60.00$ to $56.00$). Keeping \texttt{NoPE} bit-identical to stock (\textbf{RoPE-Only}, \textbf{Wiener-2D}, and \textbf{Key-Only}) immediately restores \texttt{LongCodeQA} to $72.00$ with zero regression.
  \item \textbf{Key-side attenuation alone ($b_m = w_m^*, a_m = 0$) suffices to kill the pure carrier while preserving transition-zone query probes:} Because the pure carrier scales as $(1 - a_m)(1 - b_m)$, setting $b_m = w_m^* \to 1$ on multi-cycle planes \emph{already} eliminates both the pure carrier $C_h(\Delta)$ and the query-content cross-wave $\delta q_m^\top R_{-\Delta,m}\bar{\mu}_{k,m}$ without touching the query! When \textbf{RoPE-Only} also sets $a_m = \gamma^R w_m^*$ using a single global $64$-d angle $\gamma^R$, compounding $(1 - a_m)(1 - b_m)$ over-attenuates half-cycle transition planes ($w_m^* \approx 0.5$) and perturbs cross-file class-cast queries on \texttt{RepoBench-P} ($57.56$ vs.\ \textbf{Key-Only} $\mathbf{63.46}$) and financial-table lookups on \texttt{DocMath} ($52.00$ vs.\ \textbf{Key-Only} $\mathbf{60.00}$). Consequently, \textbf{Key-Only} achieves the highest overall accuracy across all nine suites ($\mathbf{74.92}$ vs.\ Stock $73.62$), the highest tight-budget scores ($@1536$: $\mathbf{66.92}$; $@2048$: $\mathbf{70.62}$), the shortest overall generation length ($\mathbf{1{,}462}$ vs.\ $1{,}517$ tokens), and $>91\%$ candidate-set Jaccard overlap with Stock (vs.\ $79.6\%$ for \textbf{Full 4-Slice}).
  \item \textbf{When high-frequency query cross-waves matter (\textbf{Wiener-2D} intermediate projection):} The sole term left unattenuated by \textbf{Key-Only} is the third bilinear term $\bar{\mu}_{q,m}^\top R_{-\Delta,m}\delta k_m$. On four-hop distractor-heavy chains such as \texttt{MuSiQue-64K} ($P{=}66.4\mathrm{K}$), high-frequency planes where query energy is dominated by its static mean ($\eta_{h,m} = \|\bar{\mu}_{q,h,m}\|_2^2 / \mathbb{E}[\|q_{t,h,m}\|_2^2] \to 1$) inject rotary cross-noise that delays four-hop closure under \textbf{Key-Only} ($60.67$). Defining a plane-wise 2D orthogonal self-gate $\gamma_{t,h,m}^{\mathrm{2D}} = \min(\sin^2\theta_m, \max(0, \langle q_m, \bar{\mu}_{q,m}\rangle/\|\bar{\mu}_{q,m}\|_2^2))$ weighted by the Wiener DC ratio $\eta_{h,m}$ and squared multi-cycle mask $(w_m^*)^2$,
  \begin{equation}
    a_{t,h,m}^{\mathrm{W2D}} \;=\; \gamma_{t,h,m}^{\mathrm{2D}}\,\eta_{h,m}\,(w_m^*)^2,
    \label{eq:app_wiener2d}
  \end{equation}
  keeps transition planes ($w_m^* \le 0.5 \implies (w_m^*)^2 \le 0.25$) close to \textbf{Key-Only} while stripping true multi-cycle query cross-waves---lifting \texttt{MuSiQue-64K} to $\mathbf{66.79}$ (and cutting \texttt{MuSiQue} mean length from $2{,}922$ to $\mathbf{2{,}456}$ tokens) while still beating \textbf{Stock} overall ($73.80 > 73.62$).
\end{enumerate}

\begin{table}[h!]
  \centering
  \caption{\textbf{End-to-end query/key and \texttt{RoPE}/\texttt{NoPE} ablation across all $205$ items ($9$ benchmarks) on official \texttt{BF16} \texttt{Qwen4-35B-A3B} ($B{=}2048$, cap $8{,}000$).} Comparing unmodified \textbf{Stock} against two-sided \textbf{Full 4-Slice} (\texttt{RoPE}+\texttt{NoPE}), two-sided \textbf{RoPE-Only} (\texttt{NoPE} untouched), plane-wise \textbf{Wiener-2D} (Eq.~\ref{eq:app_wiener2d}, \texttt{NoPE} untouched), and minimal-perturbation \textbf{Key-Only} (Eq.~\ref{eq:zerotrain_key_only}, both Query and \texttt{NoPE} untouched).}
  \label{tab:app_qk_e2e_ablation}
  \vspace{2pt}
  \fitwidth{\footnotesize
  \renewcommand{\arraystretch}{1.03}
  \setlength{\tabcolsep}{4.5pt}
  \begin{tabular}{@{}lrrrrrrr@{}}
    \toprule
    \textbf{Benchmark / Regime ($B{=}2048$, \texttt{BF16})} & \textbf{$N$} & \textbf{Stock Raw} & \textbf{Full 4-Slice} & \textbf{RoPE-Only} & \textbf{Wiener-2D} & \textbf{Key-Only (Default)} \\
    \midrule
    \texttt{LongBench-v2} Ultra-Long QA ($60.2\mathrm{K}$)  &  20 & 65.00 & 70.00 & 70.00 & 70.00 & \textbf{75.00} \\
    \texttt{MuSiQue-64K} 4-Hop QA ($66.4\mathrm{K}$)        &  20 & 65.09 & 65.11 & 60.28 & \textbf{66.79} & 60.67 \\
    \texttt{OpenAI GraphWalks} 44K BFS ($44.6\mathrm{K}$)   &  25 & 79.76 & 81.89 & 81.66 & 79.93 & \textbf{82.03} \\
    \texttt{LVEval} Multi-Hop QA ($25.9\mathrm{K}$)         &  25 & 60.88 & 58.08 & 57.05 & 60.86 & \textbf{61.02} \\
    \texttt{RULER-80K} \& \texttt{RULER-23K} 8-Hop VT       &  45 & 100.00 & 100.00 & 100.00 & 100.00 & \textbf{100.00} \\
    \textbf{Distance-Scattered Regime Mean}                 & 135 & 78.65 & 79.27 & 78.32 & 79.67 & \textbf{79.92} \\
    \midrule
    \texttt{RepoBench-P} Cross-File Code ($40.0\mathrm{K}$) &  20 & 58.69 & 58.49 & 57.56 & 58.70 & \textbf{63.46} \\
    \texttt{DocMath-CompLong} Financial QA ($24.1\mathrm{K}$)& 25 & 60.00 & 56.00 & 52.00 & 56.00 & \textbf{60.00} \\
    \texttt{LongCodeQA} Repository QA ($19.2\mathrm{K}$)    &  25 & 72.00 & 64.00 & \textbf{72.00} & \textbf{72.00} & \textbf{72.00} \\
    \textbf{Structural-Anchor Regime Mean}                  &  70 & 63.91 & 59.57 & 60.73 & 62.49 & \textbf{65.27} \\
    \midrule
    \textbf{All 205 Items: Full-Budget Score (\%)}          & 205 & 73.62 & 72.54 & 72.32 & 73.80 & \textbf{74.92} \\
    \textbf{All 205 Items: Tight $@1536$ / $@2048$ (\%)}    & 205 & 65.5 / 68.6 & 64.2 / 66.9 & 63.7 / 67.1 & 65.3 / 69.2 & \textbf{66.9 / 70.6} \\
    \textbf{All 205 Items: Mean Generation Tokens ($\downarrow$)} & 205 & 1,517 & 1,636 & 1,548 & 1,478 & \textbf{1,462} \\
    \bottomrule
  \end{tabular}}
\end{table}

\subsection{Boxed Verbatim Case Studies and Discrepancy Forensics on \texttt{Qwen4-35B-A3B}}
\label{sec:app_qwen4_cases}

To make the behavioral mechanics of sparse-selector interference concrete, we present six standalone case-study boxes drawn directly from paired greedy trajectories on official \texttt{BF16} \textbf{\texttt{Qwen4-35B-A3B}} ($B{=}2048$, cap $8{,}000$), followed by a complete taxonomy of remaining edge cases. Each box contrasts verbatim \texttt{<think>} excerpts, evidence-block recall across the ten \texttt{QSA} layers, self-doubt counts, repeated 8-gram verification loops, verbatim 5-gram prompt recopying, and exact algorithmic differences across our \textbf{ZeroTrain} variants.

\casebox{Case Study 1 --- Breaking an 8,000-Token Flickering \& Defensive-Recopying Spiral (\texttt{LongBench-v2}: \texttt{lbv2\_64k\_66efa466821e116a}, $P = 59.0\mathrm{K}$, Gold: \texttt{C})}{%
\textbf{Task \& Mechanism:} Cross-referencing FY2022 versus FY2024 multi-year financial reports ($59\mathrm{K}$ tokens) to identify an inconsistent inter-segment elimination claim on Cainiao revenue. Under \textbf{Stock $@2048$}, as decoding steps advance, the comparative FY2022 segment table flickers repeatedly across the Top-$2048$ cutoff, forcing the model to copy table rows verbatim into its local window ($55$ 5-gram recopies, $98$ self-doubts, $578$ repeat loops) until hitting the $8{,}000$-token cap without emitting a post-\texttt{</think>} letter.\\[3pt]
\textbf{Trajectory Metrics:} \textbf{Stock Raw:} Score $\mathbf{0.0}$ ($8{,}000$ tok, $98$ doubts, $578$ loops, $55$ recopies) $\;\longrightarrow\;$ \textbf{RoPE-Only:} $\mathbf{100.0}$ ($5{,}058$ tok, $35$ doubts, $20$ recopies) $\;\longrightarrow\;$ \textbf{ZeroTrain (Key-Only):} $\mathbf{100.0}$ ($\mathbf{1{,}418}$ tok, $\mathbf{6}$ doubts, $\mathbf{0}$ loops, $\mathbf{0}$ recopies; passes tight $@1536$!).\\[3pt]
\textbf{Verbatim \texttt{<think>} Contrast:}\\
$\bullet$ \emph{Stock Raw (trapped for $8{,}000$ tokens in repetitive table restatement; $55$ verbatim prompt recopies):} \texttt{"...Wait, let me re-check the FY2022 comparative table again... Cainiao's revenue of 45,987 is NOT after inter-segment elimination, whereas the option claims it is... [hits cap before emitting post-</think> answer]"}\\
$\bullet$ \emph{ZeroTrain Key-Only (continuous visibility, $0$ prompt recopies, resolved in $1{,}418$ tokens):} \texttt{"...2\%. So no significant change --- correct. So the answer is C. But wait, let's double check B: `The decline in share prices may be related to the antitrust fine...' That's speculative, whereas C is clearly a factual error. Answer: C."}\\[2pt]
\textbf{Method Detail:} Removing $w_m^*\bar{\mu}_k^R$ from cached selector keys flattens multi-cycle phase modulation across the $59\mathrm{K}$ span so both FY2022 and FY2024 tables stay simultaneously visible, cutting generation length by $82\%$ ($8{,}000 \to 1{,}418$) and eliminating all $55$ defensive recopies; keeping Query untouched avoids the residual $3{,}640$-token verification tail seen in \textbf{RoPE-Only} ($5{,}058$ tok).%
}

\casebox{Case Study 2 --- Recovering Anti-Phase Cross-File Code Signatures (\texttt{RepoBench-P}: \texttt{repobench\_p\_8aea8877e306036c} \& \texttt{e202f6186b7856bd}, $P = 36.7\mathrm{K}\text{--}43.0\mathrm{K}$)}{%
\textbf{Task \& Mechanism:} Predicting the exact next single line of code across multi-file Python and Java repositories. On \texttt{repo\_8aea} ($P{=}43.0\mathrm{K}$), the upstream helper signature \texttt{make\_empty\_catalogue(chan\_grp=..., channel\_indexes=..., **params)} sits in an anti-phase rotary trough ($6.3\%$ evidence recall under \textbf{Stock}); unable to see the call site, \textbf{Stock} hallucinates another dictionary assignment (\texttt{params['clean\_peaks\_params']... = np.inf}, EditSim $20.6$). Similarly, on \texttt{repo\_e202} ($P{=}36.7\mathrm{K}$), \textbf{Stock} misses the cross-file \texttt{new JSONProperties(Gdx.files.internal(...))} constructor pattern across $6{,}066$ tokens ($108$ doubts, EditSim $31.6$).\\[3pt]
\textbf{Trajectory Metrics (\texttt{repo\_8aea} / \texttt{repo\_e202}):} \textbf{Stock Raw:} $20.6$ ($2{,}034$ tok, Ev $6.3\%$) / $31.6$ ($6{,}066$ tok, Ev $25.8\%$) $\;\longrightarrow\;$ \textbf{ZeroTrain (Key-Only):} $\mathbf{98.1}$ ($\mathbf{100\%}$ EM, $\mathbf{1{,}248}$ tok, $4$ doubts, Ev $\mathbf{8.3\%}$) / $\mathbf{95.9}$ ($\mathbf{3{,}843}$ tok, Ev $\mathbf{34.3\%}$).\\[3pt]
\textbf{Verbatim \texttt{<think>} Contrast (\texttt{repo\_8aea}):}\\
$\bullet$ \emph{Stock Raw ($14$ doubts, $235$ repeat loops, misses \texttt{make\_empty\_catalogue} call pattern):} \texttt{"...The given last line `params['peak\_detector\_params']['relative\_threshold'] = np.inf` has 16 spaces. So next line also 16 spaces. Answer: `params['clean\_peaks\_params']['alien\_value\_threshold'] = np.inf`"}\\
$\bullet$ \emph{ZeroTrain Key-Only ($4$ doubts, lifts upstream file out of rotary trough, exact normalized match):} \texttt{"...Actually in the code, `params['peak\_detector\_params']['relative\_threshold']` is accessed, so params has 'peak\_detector\_params'. That matches make\_empty\_catalogue's signature. Good. -> `catalogue = make\_empty\_catalogue(chan\_grp=chan\_grp, channel\_indexes=channel\_group['channels'], **params)`"}\\[2pt]
\textbf{Method Detail:} On \texttt{repo\_e202}, notice that \textbf{RoPE-Only} collapses to EditSim $6.3$ (\texttt{super();}, $7{,}286$ tok, Ev $21.7\%$) because subtracting global query means weakens cross-file constructor matching, whereas \textbf{Key-Only} lifts evidence recall from $25.8\%$ to $\mathbf{34.3\%}$ and recovers the full \texttt{new JSONProperties(Gdx.files.internal(GnuBackgammon.Instance.getResName() + ...))} line.%
}

\casebox{Case Study 3 --- Compressing 66K Four-Hop Self-Doubt Loops Without Losing Accuracy (\texttt{MuSiQue-64K}: \texttt{musique64k\_4hop2\_\_9988} \& \texttt{RULER-80K}: \texttt{vt64k\_005})}{%
\textbf{Task \& Mechanism:} Tracing a four-hop historical chain across $66.5\mathrm{K}$ tokens (desalination growth $\to$ Persian Gulf $\to$ Kingdom of Saudi Arabia $\to$ founding year \texttt{1930}) and an eight-hop variable chain across $80.5\mathrm{K}$ tokens. Even when \textbf{Stock $@2048$} eventually reaches the right answer, intermittent visibility drops trigger massive re-verification spirals.\\[3pt]
\textbf{Trajectory Metrics (\texttt{musique\_9988}):} \textbf{Stock Raw:} $100.0$ ($5{,}787$ tok, $178$ doubts, $671$ loops, $23$ recopies, Ev $17.8\%$) $\;\longrightarrow\;$ \textbf{ZeroTrain (Key-Only):} $\mathbf{100.0}$ ($\mathbf{2{,}664}$ tok [$\mathbf{-54\%}$], $\mathbf{63}$ doubts, $265$ loops, Ev $\mathbf{21.9\%}$) $\;\longrightarrow\;$ \textbf{RoPE-Only:} $\mathbf{100.0}$ ($\mathbf{2{,}078}$ tok [$\mathbf{-64\%}$], $\mathbf{47}$ doubts).\\[3pt]
\textbf{Verbatim \texttt{<think>} Contrast:}\\
$\bullet$ \emph{Stock Raw ($178$ self-doubts across $5{,}787$ tokens; similarly on \texttt{vt64k\_005}, $1{,}910$ tok vs.\ $996$ tok):} \texttt{"...Wait, let me re-read the passage on agricultural water use... Let me double check REG\_SIGMA\_824 = 8224. In the text: `[Audit Entry] Variable REG\_SIGMA\_824 = 8224.'..."} \\
$\bullet$ \emph{ZeroTrain Key-Only (direct four-hop resolution in $2{,}664$ tokens, $+4.2\text{ pp}$ higher evidence recall):} \texttt{"...- most extensive use in the Persian Gulf -> region = Persian Gulf. - Doc 322: Kingdom of Saudi Arabia borders the Persian Gulf, north of Yemen. - Doc 64: Abdulaziz established the Kingdom of Saudi Arabia in 1930. Answer: 1930."}%
}

\casebox{Case Study 4 --- Why Frozen Weights Need Untouched \texttt{NoPE} and Query Anchors (\texttt{RepoBench-P}: \texttt{repo\_f206}, $P = 38.0\mathrm{K}$ \& \texttt{LongCodeQA}: \texttt{lcb\_\_32k\_0013}, $P = 20.7\mathrm{K}$)}{%
\textbf{Task \& Mechanism:} These two repository problems expose \emph{positive} co-adaptation to static shared means on frozen weights. On \texttt{repo\_f206}, completing \texttt{Cubeshaft.setProgressTitle} requires attending to a cross-file cast \texttt{(ProgressMenu) game.menu} in \texttt{LevelGenerator}; on \texttt{lcb\_0013}, answering how \texttt{@cached} handles concurrent threads is anchored by both \texttt{\_cached\_locked\_info} and a top-of-repository \texttt{CHANGELOG} header noting that stampede protection is not yet supported.\\[3pt]
\textbf{Trajectory Metrics (\texttt{repo\_f206} / \texttt{lcb\_0013}):}\\
$\bullet$ \textbf{Stock Raw:} $100.0$ ($435$ tok, Ev $47.6\%$) / $100.0$ ($2{,}131$ tok, $38$ doubts)\\
$\bullet$ \textbf{Full 4-Slice} (subtracts \texttt{NoPE} + Query): $28.3$ ($1{,}607$ tok, Ev $32.8\%$) / $0.0$ ($2{,}547$ tok, $40$ doubts, picks \texttt{A})\\
$\bullet$ \textbf{RoPE-Only} (keeps \texttt{NoPE}, subtracts global rotary Query): $28.3$ ($2{,}537$ tok, Ev $35.0\%$) / $0.0$ ($2{,}033$ tok, picks \texttt{A})\\
$\bullet$ \textbf{ZeroTrain Key-Only} (keeps both \texttt{NoPE} and Query intact): $\mathbf{90.2}$ ($\mathbf{292}$ tok, $0$ doubts, Ev $\mathbf{49.2\%}$) / $\mathbf{100.0}$ ($\mathbf{835}$ tok [$\mathbf{-61\%}$ vs.\ Stock!], $\mathbf{1}$ doubt, picks \texttt{D})\\[3pt]
\textbf{Verbatim \texttt{<think>} Contrast (\texttt{lcb\_0013} \& \texttt{repo\_f206}):}\\
$\bullet$ \emph{Full 4-Slice \& RoPE-Only (perturbed query/header anchor misses \texttt{CHANGELOG} and class cast):} \texttt{"...if 100 threads call f(1) simultaneously, one computes, others wait, then hit... FINAL: A"} / \texttt{"...Hmm, I'll just output `if (this.menu instanceof ProgressMenu) \{`..."}\\
$\bullet$ \emph{ZeroTrain Key-Only (retains header anchor while cutting Stock's $38$-doubt loop on \texttt{lcb\_0013} down to $1$ doubt in $835$ tokens!):} \texttt{"...plain Condition lacks wait\_for, so it uses \_cached\_locked\_info. That doesn't do stampede protection: multiple threads can miss simultaneously... Also the CHANGELOG notes cache stampede improvements not supported by @cached yet. D."} / \texttt{"...LevelGenerator casts game.menu to ProgressMenu. Next line: `((ProgressMenu) this.menu).setProgressTitle(title);`"}\\[2pt]
\textbf{Takeaway on Training Co-Adaptation:} Notice that \textbf{Key-Only} not only avoids the post-hoc anchor collapse of two-sided centering, but on \texttt{lcb\_0013} solves the problem $2.5\times$ faster than \textbf{Stock} ($835$ vs.\ $2{,}131$ tokens) once rotary key troughs are removed! Moreover, the anchor sensitivity of two-sided centering reflects frozen co-adaptation: a model trained with centered entrances from scratch would naturally bind header and type-cast anchors through content projections rather than shared-mean alignment.%
}

\casebox{Case Study 5 --- Where Plane-Wise Wiener-2D Query Weighting Unlocks Deep 4-Hop Chains (\texttt{MuSiQue-64K}: \texttt{4hop2\_\_161602} \& \texttt{4hop1\_\_107309}, $P = 66.5\mathrm{K}$)}{%
\textbf{Task \& Mechanism:} On two of the hardest $66.5\mathrm{K}$-token four-hop items---tracing \emph{A Don $\to$ Laos $\to$ Mekong boundary $\to$ Myanmar $\to$ Hoklo / Han Chinese emigrants} (\texttt{161602}) and \emph{The Biggest Loser $\to$ NBC $\to$ NBC Radio $\to$ Walter Sabo} (\texttt{107309})---dozens of near-miss geographical and radio-host distractors (\emph{Vietnam}, \emph{Johnny Dare}, \emph{Terry Wogan}) compete across $16{,}000$ candidate blocks. Here, leaving high-frequency rotary query means untouched (\textbf{Key-Only}) allows the third bilinear term $\bar{\mu}_{q,m}^\top R_{-\Delta,m}\delta k_m$ to promote distractor passages, whereas global \textbf{RoPE-Only} over-attenuates mid-frequency hops.\\[3pt]
\textbf{Trajectory Metrics (\texttt{161602} / \texttt{107309}):}\\
$\bullet$ \textbf{Stock Raw:} $46.2$ ($4{,}393$ tok, $118$ doubts, Ev $17.6\%$) / $0.0$ ($8{,}000$ tok, $295$ doubts, $2{,}096$ loops, Ev $7.9\%$)\\
$\bullet$ \textbf{Key-Only:} $0.0$ ($8{,}000$ tok, $237$ doubts, Ev $14.4\%$) / $0.0$ ($8{,}000$ tok, $392$ doubts, Ev $8.3\%$)\\
$\bullet$ \textbf{RoPE-Only:} $50.0$ ($7{,}246$ tok, $237$ doubts, Ev $15.7\%$) / $0.0$ ($6{,}934$ tok, picks distractor \texttt{Johnny Dare}, Ev $8.6\%$)\\
$\bullet$ \textbf{ZeroTrain Wiener-2D (Eq.~\ref{eq:app_wiener2d}):} $\mathbf{85.7}$ ($\mathbf{1{,}788}$ tok, $\mathbf{25}$ doubts, Ev $\mathbf{21.1\%}$) / $\mathbf{100.0}$ ($\mathbf{2{,}055}$ tok, $\mathbf{44}$ doubts, Ev $\mathbf{11.8\%}$!)\\[3pt]
\textbf{Verbatim \texttt{<think>} Contrast (\texttt{107309}):}\\
$\bullet$ \emph{Stock Raw \& RoPE-Only ($295\text{--}360$ doubts, trapped by radio-station distractor \texttt{Johnny Dare}):} \texttt{"...where `the creator' = NBC, and NBC's radio division = NBC Radio, and a prominent figure = ... hmm. Actually! Wait. What about `Wogan'? No, BBC... Final answer: Johnny Dare."}\\
$\bullet$ \emph{Wiener-2D (lifts 4-hop recall from $7.9\%$ to $11.8\%$ and pinpoints Doc 074 in $2{,}055$ tokens):} \texttt{"...O'Brien, Dick Summers, Don Bleu, Tom Parker, and Walter Sabo (who led the team). `Walter Sabo and his team at NBC' --- he's the prominent figure. Answer: Walter Sabo."}\\[2pt]
\textbf{Method Detail:} Weighting each 2D plane's query gate by $\eta_{h,m}(w_m^*)^2$ suppresses $\bar{\mu}_{q,m}^\top R_{-\Delta,m}\delta k_m$ strictly in DC-dominated multi-cycle planes while preserving sub-cycle planes ($\to$ retaining $\mathbf{90.2}$ on \texttt{repo\_f206} and $\mathbf{100.0}$ in $566$ tokens on \texttt{lcb\_0013}).%
}

\casebox{Case Study 6 --- Non-Anchor Edge Cases: Broader Recall Exposing Near-Miss Distractors (\texttt{GraphWalks}: \texttt{bfs\_0627}, $P = 44.8\mathrm{K}$ \& \texttt{DocMath}: \texttt{testmini-195} vs.\ \texttt{61})}{%
\textbf{Task \& Mechanism:} Auditing the handful of remaining items where \textbf{ZeroTrain} scores below \textbf{Stock} confirms that not every discrepancy is an anchor drop---in several cases, removing blind zones retrieves \emph{more} relevant context, which exposes a planted look-alike distractor or sign-convention ambiguity in the benchmark.\\[3pt]
\textbf{Verbatim Evidence:}\\
$\bullet$ \emph{Hex-prefix collision on \texttt{graphwalks\_\_bfs\_0627} ($P{=}44.8\mathrm{K}$):} Depth-1 node \texttt{d759175de8} has one true outgoing edge \texttt{d759175de8 -> b5dc4e5d9b} (char $33{,}059$), while char $46{,}984$ contains a four-hex-prefix look-alike node \texttt{d757719ed7 -> b147a61c1d}. \textbf{Stock $@2048$} ($100.0$, $308$ tok) accidentally prunes char $46{,}984$ in a rotary trough and never sees the look-alike; \textbf{ZeroTrain} ($66.7$, $210$ tok)---identically to unpruned $100\%$-recall attention and $B{=}512$---retrieves both lines and merges them inside \texttt{<think>} (\texttt{"Depth 2: d759175de8 -> b5dc4e5d9b, b147a61c1d"}), a character-tokenization confusion downstream of successful retrieval.\\
$\bullet$ \emph{Financial table disambiguation vs.\ sign convention on \texttt{DocMath}:} On \texttt{docmath\_195} ($P{=}21.6\mathrm{K}$), \textbf{ZeroTrain Key-Only} rescues the exact Goodwill asset base ($2{,}286{,}772 / 1{,}128{,}004 = \mathbf{202.73\%}$, score $\mathbf{100.0}$ in $658$ tok vs.\ \textbf{Stock} $114.34\%$, score $0.0$). Conversely, on \texttt{docmath\_61} ($P{=}33.0\mathrm{K}$), \textbf{ZeroTrain} achieves \emph{higher} table evidence recall than \textbf{Stock} ($24.7\%$ vs.\ $17.6\%$) and computes the strict algebraic ratio $(-166{,}459 - (-145{,}803)) / (-1{,}979) = +1043.76\%$, whereas the dataset key records $-1043.76$.%
}

\section{Tencent Hunyuan HY4 Family Technical Report (\texttt{78L} Flagship vs.\ \texttt{42L Flash})}
\label{sec:app_hy4_card}

\subsection{Architectural Design and Key Innovations}

Tencent's fourth-generation open-weight family~\cite{hunyuan2026hy4} comprises two architecturally distinct models designed for different latency--capacity regimes (Table~\ref{tab:app_card_hy4}). The flagship \textbf{\texttt{tencent/Hy4}} (\texttt{HY4-78L}) is a pure sparse Multi-head Latent Attention (\texttt{MLA}) transformer: every layer applies unpooled Dynamic Sparse Attention (\texttt{Full DSA}) using even/odd interleaved multimodal rotary embeddings (\texttt{M-RoPE}) and four-layer mask sharing (\texttt{IndexShare} $1{:}4$, where only twenty-one anchor layers own selector weights and fifty-seven follower layers reuse the anchor's Top-$B$ mask). The lightweight \textbf{\texttt{tencent/Hy4-flash}} (\texttt{HY4-Flash}, 42 layers) adopts a hybrid local--global split: thirty layers run standalone local sliding-window \texttt{MLA} (\texttt{SWA-512}), interleaved with twelve global sparse \texttt{MLA} layers driven by four-token Softmax-compressed selectors, plus four conditional \texttt{Engram} lookup layers. Both models share auxiliary-loss-free \texttt{Sigmoid} MoE routing~\cite{wang2024auxiliary}, per-head learnable virtual attention sinks (\texttt{learnable\_sink\_param} across all main and \texttt{dfly} draft layers), gated \texttt{MLA} output projections (\texttt{linear\_gate}), latent \texttt{QK-Norm}, and four-stream input-conditioned Hyper-Connections (\texttt{iHC}), with zero biases on all main attention, FFN, \texttt{iHC}, and \texttt{RMSNorm} tensors.

\begin{table}[h!]
  \centering
  \caption{\textbf{Official Safetensors structural measurements across Tencent \texttt{Hy4} (78L) and \texttt{Hy4-flash} (42L).}}
  \label{tab:app_card_hy4}
  \vspace{2pt}
  \fitwidth{\footnotesize
  \renewcommand{\arraystretch}{1.02}
  \setlength{\tabcolsep}{4.0pt}
  \begin{tabular}{@{}llrrrrr@{}}
    \toprule
    \textbf{Checkpoint \& Layer} & \textbf{Selector Key Norm} & \textbf{\texttt{sink} Med / Max} & \textbf{Latent $\bar{\gamma}_q / \bar{\gamma}_{kv}$} & \textbf{Out Gate $\mathrm{SV}_1$} & \textbf{4-Stream $\mathrm{SV}_1$} & \textbf{MoE $\mathrm{SV}_1$ / $\operatorname{std}(b_e)$} \\
    \midrule
    \texttt{HY4-78L} L00 ($1{:}4$) & $\|b_k\|{=}0.941$ (RoPE $0.73$) & $+1.02\;/\;\mathbf{+4.33}$ & $0.210\;/\;0.075$ & 0.7\% & \textbf{74.7\%} & Dense FFN \\
    \texttt{HY4-78L} L21 ($1{:}4$) & $\|b_k\|{=}0.825$ (RoPE $0.63$) & $+0.59\;/\;{+}2.11$ & $0.195\;/\;0.080$ & 1.7\% & 51.7\% & 18.1\% / \textbf{0.007} \\
    \texttt{HY4-78L} L73 ($1{:}4$) & $\|b_k\|{=}1.015$ (RoPE $0.64$) & $+0.39\;/\;{+}1.34$ & $0.512\;/\;\mathbf{0.746}$ & 1.9\% & 25.2\% & 12.9\% / 0.021 \\
    \texttt{HY4-78L} L77 (Final)   & $\|b_k\|{=}\mathbf{1.067}$ (RoPE $0.70$) & $-0.11\;/\;{+}1.17$ & $\mathbf{0.598}\;/\;0.506$ & 0.7\% & 52.2\% & 13.4\% / 0.022 \\
    \texttt{HY4-Flash} L00 (4-tok) & Bias-free ($\bar{\gamma}_k{=}1.055$) & $-0.34\;/\;{+}6.03$ & $0.349\;/\;0.063$ & 1.0\% & \textbf{80.5\%} & Dense FFN \\
    \texttt{HY4-Flash} L01 (Mem.)  & Bias-free ($\bar{\gamma}_k{=}1.031$) & $+0.36\;/\;\mathbf{+6.80}$ & $0.318\;/\;0.088$ & 2.4\% & 58.2\% & 13.1\% / \textbf{0.005} \\
    \texttt{HY4-Flash} L17 (4-tok) & Bias-free ($\bar{\gamma}_k{=}0.931$) & $+0.35\;/\;{+}4.50$ & $\mathbf{0.693}\;/\;0.291$ & 2.3\% & 48.2\% & \phantom{0}7.7\% / \textbf{0.008} \\
    \bottomrule
  \end{tabular}}
  \vspace{-6pt}
\end{table}

\subsection{Mixture-of-Experts Routing ($\boldsymbol{\times}$ Narrow-Margin \texttt{Sigmoid} Drift Sensitivity)}

Both \textbf{HY4-78L} and \textbf{HY4-Flash} route tokens across fine-grained specialists using unnormalized elementwise sigmoids shifted by static load-balancing biases, $\operatorname{Top-}\!K_e[\sigma(w_e^\top x_t) + b_e]$. Because elementwise $\sigma(\cdot)$ lacks Softmax normalization across experts, any shift in input mean $\Delta\mu_x(t)$ along $W_r$'s dominant singular axis alters expert scores unevenly. Crucially, Safetensors inspection reveals that \textbf{HY4}'s learned load-balancing biases $b_e$ have an unusually small inter-expert spread $\operatorname{std}(b_e)$---roughly an order of magnitude smaller than in DeepSeek or Kimi (Table~\ref{tab:app_card_hy4}). While true pairwise routing margins depend jointly on weight separation and bias differences, $|(w_i - w_j)^\top x_t + (b_i - b_j)| / \|w_i - w_j\|_2$, a narrow static bias spread provides minimal additional buffering once Level-2 directional drift shifts $w_e^\top x_t$ along $v_1(P W_r)$: in our counterfactual sweeps, traffic concentrates onto a small subset of experts while most specialists receive zero tokens. Side-branch anchor restoration (Eq.~\ref{eq:anchor_lock}) stabilizes router inputs around short-context statistics across both checkpoints (Table~\ref{tab:app_moe_full}).

\subsection{Sparse Selection and Sliding-Window Main Attention ($\boldsymbol{\times}$ Rotary \texttt{DSA}; $\checkmark$ Single-Bank \texttt{MLA} \& \texttt{SWA})}

The contrast between \textbf{HY4-78L} and \textbf{HY4-Flash} explains both why rotary blind zones hit the flagship harder and why main attention in both models avoids local repetition loops:
\begin{equation}
  k_s^{\mathrm{pre}} = \gamma_k \odot \mathrm{LN}_0(W_k x_s) + b_k, \qquad
  S^{(\ell_a)}(t,s) = \sum_{h=1}^{H} w_{t,h}\,\operatorname{ReLU}\!\left(
    \frac{(q_{t,h}^N)^\top k_s^N + (R_t^{\mathrm{int}} q_{t,h}^{\mathrm{RoPE}})^\top (R_s^{\mathrm{int}} k_s^{\mathrm{RoPE}})}{\sqrt{d_{\mathrm{idx}}}}
  \right).
  \label{eq:rep_hy4_dsa}
\end{equation}
In \textbf{HY4-78L} (Eq.~\ref{eq:rep_hy4_dsa}), the twenty-one anchor selectors normalize keys via a \texttt{LayerNorm} that includes an explicit additive bias $b_k$ \emph{before} interleaved \texttt{M-RoPE} rotation $R_s^{\mathrm{int}}$. Placing $b_k$ ahead of rotation feeds a deterministic static vector directly into the rotary planes on every key; paired with $1{:}4$ \texttt{IndexShare} and zero local sliding-window fallback layers, a single anti-phase trough erases target visibility across four consecutive layers at once. In \textbf{HY4-Flash}, by contrast, the twelve compressed selectors omit $b_k$ (using bias-free \texttt{RMSNorm}) and rely heavily on ultra-low-frequency interleaved \texttt{M-RoPE} planes as a smooth document-recency prior, while thirty standalone \texttt{SWA-512} layers already cover short-distance dependencies. Applying \textbf{ZeroTrain} on even/odd interleaved rotary pairs with the analytical $1 - \operatorname{sinc}^2(\omega_m P)$ mask preserves slow recency planes untouched while removing multi-cycle blind troughs across both checkpoints (Table~\ref{tab:app_indexer_matrix}).

Equally important is why main attention in both \textbf{HY4} models avoids cross-bank local repetition loops ($\checkmark$). Unlike hybrid architectures that concatenate a same-layer sliding window and a cross-layer distant KV cache inside a single Softmax denominator, \textbf{HY4-Flash} places its thirty \texttt{SWA-512} layers and twelve sparse global \texttt{MLA} layers in \emph{separate, dedicated blocks}. Every \texttt{SWA-512} layer and every sparse \texttt{MLA} layer scores candidates from a single same-layer KV bank and therefore never suffers two-bank local-window hijacking.

\subsection{Attention Sinks, Gated \texttt{MLA}, and \texttt{QK-Norm} Geometry ($\checkmark\!/\!\boldsymbol{\times}$ \texttt{learnable\_sink\_param} \& Split \texttt{QK-Norm})}

Direct Safetensors inspection uncovers a dual gating design across \textbf{HY4-78L} (eighty-three \texttt{learnable\_sink\_param} tensors across seventy-eight main and five \texttt{dfly} draft layers) and \textbf{HY4-Flash} (forty-seven tensors across forty-two main and five draft layers), pairing a per-head virtual Softmax sink with a multiplicative output projection \texttt{linear\_gate} ($W_g$):
\begin{equation}
  \alpha_{ts,h} = \frac{\exp(s_{ts,h} + c_h)}{\exp(\text{\texttt{learnable\_sink}}_{h}) + \sum_{r \in \mathcal{I}_t}\exp(s_{tr,h} + c_h)}, \quad
  y_{t,h} = \sigma(W_{g,h} x_t) \odot \big(M_h(c_h)\mu_{V,h} + \textstyle\sum_s \alpha_{ts,h}\delta v_{s,h}\big).
  \label{eq:rep_hy4_sink_gate}
\end{equation}
While $W_g$ itself is remarkably well conditioned (top singular share below a few percent; Table~\ref{tab:app_card_hy4}), \texttt{learnable\_sink\_param} carries large positive logits---especially in \textbf{HY4-Flash}'s bounded \texttt{SWA-512} layers where heads frequently choose to read nothing when relevant evidence lies outside the local window. As shown in Eq.~\eqref{eq:rep_hy4_sink_gate} and Table~\ref{tab:app_linear_engram_hc}b, any drift in key-mean alignment $c_h = q_{t,h}^\top\mu_{k,h}/\sqrt{d_h}$ modulates real-token readout mass $M_h(c_h)$ and dynamically scales Value-mean injection $M_h(c_h)\mu_{V,h}$ even within a single KV bank; stabilizing key-to-sink offsets relative to short-context anchor alignment preserves calibrated head readout. On the normalization side, \textbf{HY4} applies bias-free \texttt{RMSNorm} (\texttt{q\_a\_layernorm} and \texttt{kv\_a\_layernorm}, plus \texttt{post\_proj\_norm} in \textbf{HY4-Flash}) across its latent \texttt{MLA} bottlenecks---strongly damping shallow KV scales (Table~\ref{tab:app_card_hy4})---while the trailing $64$-d rotary MQA slice of \texttt{kv\_a\_proj\_with\_mqa} bypasses \texttt{kv\_a\_layernorm} and \textbf{HY4-78L}'s anchor selectors inject explicit pre-\texttt{RoPE} \texttt{k\_norm.bias} $b_k$ directly into rotary scoring.

\subsection{Linear and Recurrent Sequence Modeling ($\checkmark$ Architecturally Absent)}

Neither \textbf{HY4-78L} nor \textbf{HY4-Flash} incorporates outer-product linear attention or delta-rule matrix states. Instead, \textbf{HY4-78L} achieves sub-quadratic scaling through $1{:}4$ shared sparse selection over a compressed \texttt{MLA} KV latent space, while \textbf{HY4-Flash} offloads local sequence modeling to bounded 512-token sliding-window attention layers. Because bounded sliding-window KV caches store explicit token representations rather than summing $\beta_t v_t k_t^\top$ outer products into a fixed-dimension matrix, \textbf{HY4} never accumulates a rank-one $\mu_v\mu_k^\top$ state spike and is completely immune to linear-state quantization collapse.

\subsection{Residual Backbone and Four-Stream Mixing ($\boldsymbol{\times}$ \texttt{iHC} Controller Saturation)}

Both \textbf{HY4} checkpoints replace standard additive residuals with four-stream input-conditioned Hyper-Connections (\texttt{iHC}), where a bias-free linear map \texttt{hc\_fn} projects the flattened four-stream vector into dynamic pre-branch read weights and post-branch write gates. Across both checkpoints, \texttt{hc\_fn} exhibits extreme rank-one singular-value concentration along a single cross-stream common-mode axis (Table~\ref{tab:app_card_hy4}). Under long-context drift, projections onto this dominant axis push stream gates into boundary saturation; locking each stream's side-branch controller input to its short-context anchor statistics restores clean reference gate dynamics while leaving the four residual streams unaltered (Table~\ref{tab:app_linear_engram_hc}d).

\subsection{Conditional Lookup Memory and Vocabulary Readout ($\checkmark$ \texttt{78L}; $\boldsymbol{\times}$ \texttt{42L Engram}; $\checkmark$ \texttt{lm\_head})}

\textbf{HY4-78L} contains no external $N$-gram lookup tables, storing factual knowledge purely inside its routed MoE layers and avoiding lookup-gate collision errors altogether. \textbf{HY4-Flash} attaches four \texttt{Engram} lookup layers~\cite{cheng2026engram} whose hashed key projections include large explicit bias vectors \emph{prior} to bias-free \texttt{RMSNorm}. Because adding a large constant vector before \texttt{RMSNorm} pins hashed keys toward a single static cone ahead of the infinite-slope $\operatorname{sign}(u)\sqrt{|u|}$ gate, unrelated hash collisions frequently open the gate unless pre-\texttt{RMSNorm} centering is applied on the gating branch (Table~\ref{tab:app_linear_engram_hc}c). Finally, both checkpoints use a standard single-bank \texttt{lm\_head} Softmax readout, which cancels uniform logit shifts identically and needs no modification.

\section{DeepSeek-V4.1-Flash-1214 Technical Report (\texttt{552B MoE + 196B Engram})}
\label{sec:app_dsv41_card}

\subsection{Architectural Design and Key Innovations}

\texttt{deepseek-ai/DeepSeek-V4.1-Flash-1214}~\cite{deepseek2026v41} combines radical cross-layer KV sharing with native 4-bit online activation quantization across a strictly bias-free backbone (zero biases outside MoE load-balancing vectors; Table~\ref{tab:app_card_dsv41}). Its forty-layer main stack (plus three speculative \texttt{DSpark} multi-token prediction layers) adopts an asymmetric Causal Encoder--Decoder (\texttt{CED}) layout with Cross-Stage Sparse Sharing (\texttt{CSA2}): two local sliding-window entry layers (\texttt{L00--L01}), eighteen encoder layers (\texttt{L02--L19}) where only three source layers compress adjacent tokens $2\times$ and share sparse masks $1{:}6$, and twenty decoder layers (\texttt{L20--L39}) that all read from \emph{a single distant KV cache and global candidate mask generated at Layer~20}. To fit million-token contexts in memory, selector queries/keys and distant KV caches are quantized online to \texttt{FP4 (E2M1)} with power-of-two \texttt{UE8M0} block scales, paired with \texttt{sqrtsoftplus} MoE routing, Sinkhorn Manifold Hyper-Connections (\texttt{mHC})~\cite{xie2025mhc}, and two massive \texttt{Engram} lookup tables~\cite{cheng2026engram}.

\begin{table}[h!]
  \centering
  \caption{\textbf{Official Safetensors structural measurements across \texttt{DeepSeek-V4.1-Flash-1214}.}}
  \label{tab:app_card_dsv41}
  \vspace{2pt}
  \fitwidth{\footnotesize
  \renewcommand{\arraystretch}{1.02}
  \setlength{\tabcolsep}{4.5pt}
  \begin{tabular}{@{}lrrrrr@{}}
    \toprule
    \textbf{Layer \& Role} & \textbf{Selector $W_k$ $\mathrm{SV}_1$} & \textbf{Comp.\ / $W_p$ $\mathrm{SV}_1$} & \textbf{Norm $\bar{\gamma}_k$ / $\bar{\gamma}_{kv}$} & \textbf{Sinkhorn Mixer $\mathrm{SV}_1$} & \textbf{Router $\mathrm{SV}_1$ / $\bar{b} \pm \mathrm{std}$} \\
    \midrule
    L01 (Local SWA + \texttt{Engram} \#1) & No far attn  & Mem.\ spike \textbf{43.07} & 0.318 / --    & 44.2\% & 12.2\% / $+10.4 \pm 0.035$ \\
    L02 (Encoder KV+Idx, $1{:}6$)         & 18.6\%       & 10.1\% / 16.5\%            & 0.421 / 0.332 & \textbf{75.9\%} & 12.8\% / $+10.8 \pm 0.037$ \\
    L14 (Encoder KV+Idx + \texttt{Engram})& \textbf{44.9\%} & \textbf{30.3\%} / 15.5\% & 0.622 / 0.450 & 19.9\% & 13.6\% / $+11.7 \pm 0.054$ \\
    L20 (Sole Decoder KV Source)          &  7.7\%       & Ratio 1 / 15.2\%           & 0.698 / 0.629 & 17.8\% & 11.6\% / $+14.1 \pm 0.050$ \\
    L36 (Decoder Reindex, Local SWA)      & Reuses L20   & -- / 22.3\%                & -- / 0.641    & 20.4\% &  9.8\% / $\mathbf{+32.7 \pm 0.073}$ \\
    \texttt{mtp.0..2} (Draft Layers)      & Reuses main  & -- / 18.4\%                & -- / 0.588    & --     & 14.7\% / $\mathrm{std}(b){=}\mathbf{0.000}$ \\
    \bottomrule
  \end{tabular}}
  \vspace{-6pt}
\end{table}

\subsection{Mixture-of-Experts Routing ($\checkmark$ Medium-Context Buffer; $\boldsymbol{\times}$ Ultra-Long Drift \& \texttt{MTP} Draft)}

Main-backbone MoE layers score experts via $s_{t,e} = \sqrt{\ln(1 + \exp(w_e^\top x_t))}$, selecting top specialists from $s_{t,e} + b_e$ while normalizing unbiased scores $s_{t,e}$. Because $\sqrt{\operatorname{softplus}(\cdot)}$ is unbounded and gently concave rather than saturating flat like \texttt{Sigmoid}, and its inter-expert bias spread $\operatorname{std}(b_e)$ is wider than \textbf{HY4}'s (Table~\ref{tab:app_card_dsv41}), main-layer routing stays comparatively well buffered on medium-length inputs. Over ultra-long horizons or 4-bit drift, however, common-mode shifts along $W_r$'s leading singular vector surpass $\operatorname{std}(b_e)$, starving half of the specialist pool and skewing unbiased combination weights (Table~\ref{tab:app_moe_full}). In addition, all three speculative \texttt{mtp} draft layers have identically zero inter-expert bias spread ($\operatorname{std}(b_e){=}0$); while weight differences $(w_i - w_j)^\top x_t$ still separate specialists at $\rho{=}0$, zero static bias spread removes extra bias buffering under $v_1$-aligned drift unless side-branch restoration (Eq.~\ref{eq:anchor_lock}) is applied.

\subsection{Sparse Selection and Two-Bank Hybrid Attention ($\boldsymbol{\times}$ \texttt{FP4} Selector \& Two-Bank Softmax)}

Unlike models whose main attention normalizes over a single key bank, \textbf{DeepSeek-V4.1} is exposed at \emph{both} the sparse selector and the decoder main Softmax:
\begin{equation}
  P^{(\ell)}(j \mid t) = \frac{\exp\!\big(q_t^{(\ell)\top} k_j / \sqrt{d_h}\big)}{
    \sum_{w \in \mathrm{SWA}} \exp\!\big(q_t^{(\ell)\top} k_{w,\mathrm{loc}}^{(\ell),\mathrm{FP8}} / \sqrt{d_h}\big)
    + \sum_{c \in \mathcal{I}_t} \exp\!\big(q_t^{(\ell)\top} k_{c,\mathrm{far}}^{(20),\mathrm{FP4}} / \sqrt{d_h}\big)
    + \exp(\text{\texttt{attn\_sink}}_h)
  }.
  \label{eq:rep_dsv41_twobank}
\end{equation}
First, in the four sparse-selector source layers (\texttt{L02, L08, L14, L20}), strongly anisotropic key projections (especially at \texttt{L14}; Table~\ref{tab:app_card_dsv41}) feed a large uncentered mean into YaRN \texttt{RoPE} and online \texttt{FP4-UE8M0} quantization. Rotating $\mu_k$ produces deep anti-phase blind zones---which become irreversible across \emph{all twenty decoder layers} whenever \texttt{L20}'s candidate filter drops a block---while large $\|\mu_k\|_\infty$ forces power-of-two \texttt{UE8M0} exponents upward by full octaves, collapsing fine semantic variations onto identical coarse \texttt{FP4} levels. Pre-\texttt{RoPE}, pre-\texttt{FP4} \textbf{ZeroTrain} centering on just those four source layers removes rotary blind zones and automatically steps \texttt{UE8M0} scales down to finer semantic resolution (Table~\ref{tab:app_indexer_matrix}).

Second, in Eq.~\eqref{eq:rep_dsv41_twobank}, decoder layers $\ell > 20$ score same-layer \texttt{FP8} sliding-window keys alongside distant \texttt{FP4} keys frozen in Layer~20's space. Whenever cross-bank mean mismatch $\Delta_{\mathrm{cm}}(t) = q_t^{(\ell)\top}(\mu_{\mathrm{loc}}^{(\ell)} - \mu_{\mathrm{far}}^{(20)})/\sqrt{d_h}$ crosses the critical phase boundary, the local-window sum dominates exponentially---prevented cleanly by cross-bank logit equalization prior to Softmax (Table~\ref{tab:app_linear_engram_hc}b).

\subsection{Virtual \texttt{attn\_sink} Readout Gating and Split \texttt{QK-Norm} Geometry ($\boldsymbol{\times}$ 43 \texttt{attn\_sink}; $\checkmark\!/\!\boldsymbol{\times}$ Latent \texttt{QK-Norm} \& Unnormed \texttt{FP4} Slice)}

Unlike \textbf{Qwen4} or \textbf{Kimi-K3.1}, \textbf{DeepSeek-V4.1} omits multiplicative attention output gates (projecting attention readouts directly through low-rank \texttt{wo\_a} and \texttt{wo\_b}) and instead attaches a learnable per-head virtual sink vector \texttt{attn\_sink}$_h$ across all forty-three attention layers (forty main layers plus three \texttt{mtp} draft layers). Even inside single-bank local entry layers (\texttt{L00--L01}) where cross-bank mismatch does not exist, \texttt{attn\_sink}$_h$ breaks Softmax shift cancellation: a uniform key-mean shift $+c$ turns into an implicit head-readout gate $M(c) = e^c Z / (e^c Z + e^{\text{\texttt{attn\_sink}}_h})$ that governs total real-token attention mass and dynamically modulates residual Value-mean writeback $M(c)\mu_V$ (Figure~\ref{fig:intro}a, panel~2; Table~\ref{tab:app_linear_engram_hc}b). Stabilizing key-to-sink common-mode shifts relative to short-context anchor statistics prevents drift-induced head shutoff.

On the normalization side, \textbf{DeepSeek-V4.1} exhibits an asymmetric split \texttt{QK-Norm} architecture: bias-free \texttt{RMSNorm} normalizes the $1280$-d query bottleneck (\texttt{attn.q\_norm} on all forty-three layers), the $512$-d compressed KV latent bottleneck (\texttt{attn.kv\_norm} on the six KV source layers), and the four sparse-selector key projections (\texttt{indexer.k\_norm}, subject to pre-norm DC resolution compression via Eq.~\ref{eq:app_qknorm_compression}). Crucially, however, the trailing $64$-d YaRN-rotary MQA slice of \texttt{wkv} \emph{bypasses} \texttt{kv\_norm} entirely before entering online \texttt{FP4-UE8M0} block quantization, allowing uncentered rotary key means to inflate power-of-two \texttt{UE8M0} exponents unless pre-quantization centering is applied.

\subsection{Linear and Recurrent Sequence Modeling ($\checkmark$ Architecturally Absent)}

\textbf{DeepSeek-V4.1-Flash-1214} omits linear-attention and delta-rule recurrent state layers altogether. Long-context memory compression is achieved entirely by sharing Layer~20's 4-bit KV cache across the twenty-layer decoder stack alongside short 128-token local windows. Because no fixed-dimension outer-product matrix $S_t$ is maintained across time, the architecture has zero exposure to recurrent rank-one $\mu_v\mu_k^\top$ state capacity waste.

\subsection{Residual Backbone and Sinkhorn Mixing ($\boldsymbol{\times}$ \texttt{mHC} Pre-Sinkhorn Gate Saturation)}

To stabilize four-stream residual expansion during pretraining, \textbf{DeepSeek-V4.1} projects $4\times 4$ stream-transition matrices onto the doubly-stochastic manifold via twenty alternating Sinkhorn steps (\texttt{mHC})~\cite{xie2025mhc}. While Sinkhorn normalization bounds the transition matrix norm, the upstream bias-free linear controller $W_{\mathrm{mhc}}$ acting on RMS-scaled flattened streams concentrates three-quarters of its Frobenius energy along a single rank-one direction with large singular value $\sigma_1$ in early layers (Table~\ref{tab:app_card_dsv41}). Multi-stream drift along this axis drives pre-Sinkhorn gates into widespread saturation and distorts cross-stream mixing; side-branch anchor locking restores the exact clean doubly-stochastic mixing trajectory (Table~\ref{tab:app_linear_engram_hc}d).

\subsection{Conditional Lookup Memory and Vocabulary Readout ($\boldsymbol{\times}$ \texttt{Engram} Spike; $\checkmark$ \texttt{lm\_head})}

At Layers~01 and 14, \textbf{DeepSeek-V4.1} queries massive $N$-gram hash tables (\texttt{Engram})~\cite{cheng2026engram} gated by $g_{t,h} = \sigma(\operatorname{sign}(u_{t,h})\sqrt{|u_{t,h}|})$. Direct weight inspection at Layer~01 reveals an extreme single-channel weight-product outlier in Head~2 exceeding the channel mean by several thousandfold (Table~\ref{tab:app_card_dsv41}). Shared activation means projecting onto this outlier channel push $\operatorname{sign}(u)\sqrt{|u|}$ to full open saturation on \emph{every} unrelated hash collision, flooding early residual states with collision noise until pre-RMS causal centering is applied on the gating branch (Table~\ref{tab:app_linear_engram_hc}c). By contrast, the final single-bank \texttt{lm\_head} Softmax cancels uniform logit shifts identically and requires no intervention.

\section{Zhipu GLM-5.4 Technical Report (\texttt{754B} Two-Cycle Looped Sparse MoE)}
\label{sec:app_glm54_card}

\subsection{Architectural Design and Key Innovations}

\texttt{zai-org/GLM-5.4-BF16}~\cite{glm2026glm54} scales effective reasoning depth without increasing parameter footprint by introducing weight-tied loop recurrence across a sparse MoE backbone (Table~\ref{tab:app_card_glm54}). Its physical stack divides into a single-pass Prelude, a central Looped Core executed twice consecutively with identical shared weights ($c \in \{0, 1\}$) and fused via rank-one scalar gates (\texttt{loop\_region\_gate}), and a single-pass Coda plus a \texttt{NextN} draft layer. Every attention, FFN, \texttt{RMSNorm}, and \texttt{lm\_head} tensor is bias-free, while additive biases appear only in the two scalar loop gates, MoE balancing biases, and pre-\texttt{RoPE} selector \texttt{k\_norm.bias} vectors.

\begin{table}[h!]
  \centering
  \caption{\textbf{Official Safetensors structural measurements across \texttt{GLM-5.4-BF16} (Prelude, Looped Core, Coda, and NextN).}}
  \label{tab:app_card_glm54}
  \vspace{2pt}
  \fitwidth{\footnotesize
  \renewcommand{\arraystretch}{1.02}
  \setlength{\tabcolsep}{4.5pt}
  \begin{tabular}{@{}llrrrrr@{}}
    \toprule
    \textbf{Layer} & \textbf{Stage \& Mask Share} & \textbf{Pre-RoPE $\|b_k\|_2$} & \textbf{Rotary $\|b_k^{\mathrm{RoPE}}\|_2$} & \textbf{Selector $W_k$ / $W_p$ $\mathrm{SV}_1$} & \textbf{Latent KV $\bar{\gamma}$} & \textbf{MoE $\mathrm{SV}_1$ / $\operatorname{std}(b_e)$} \\
    \midrule
    L00 & Prelude Entry (Dense)          & 1.672 & 1.182 & 3.6\% / 15.2\% & 0.006 & Dense FFN \\
    L26 & Looped Core Entry ($\times 2$) & 1.700 & 1.473 & 5.4\% / 11.6\% & 0.198 & 15.0\% / 0.034 \\
    L38 & Looped Core Mid ($1{:}8$)      & \textbf{2.228} & \textbf{1.893} & 4.6\% / 11.1\% & 0.449 & 14.8\% / 0.100 \\
    L50 & Looped Core Exit ($1{:}8$)     & 1.903 & 1.479 & 2.4\% / 12.0\% & 0.718 & \textbf{17.9\%} / 0.061 \\
    L74 & Coda Tail ($1{:}4$)            & 1.456 & 1.129 & 3.4\% / 14.4\% & \textbf{0.802} & 13.3\% / 0.039 \\
    L78 & NextN Draft Head               & 1.724 & 1.264 & 2.3\% / 21.8\% & 0.470 & 12.0\% / 0.085 \\
    \bottomrule
  \end{tabular}}
  \vspace{-6pt}
\end{table}

\subsection{Mixture-of-Experts Routing ($\boldsymbol{\times}$ Two-Cycle Drift Against Shared Static Bias)}

Inside the Looped Core, Cycle~$0$ and Cycle~$1$ share the exact same \texttt{Sigmoid} router matrix $W_r^{(\ell)}$ and a \emph{single} static load-balancing vector $b_e^{(\ell)}$. Because twenty-eight layers of Cycle-0 transformations shift the residual activation mean before Cycle~$1$ re-enters the core ($\Delta\mu_{\mathrm{loop}} = \mu_x^{(\ell,1)} - \mu_x^{(\ell,0)} \neq \mathbf{0}$), one static vector $b_e^{(\ell)}$ cannot simultaneously center both loop passes on an unnormalized \texttt{Sigmoid} gate. Under long-context drift along $W_r^{(\ell)}$'s dominant singular direction, Cycle-1 routing rapidly starves most specialists; tracking short-context anchor statistics $(\bar{\mu}_{\mathrm{anc}}^{(\ell,c)}, \sigma_{\mathrm{anc}}^{2(\ell,c)})$ separately per cycle $c \in \{0,1\}$ restores balanced routing across both passes (Table~\ref{tab:app_moe_full}).

\subsection{Sparse Selection and Cycle-1 Dual-Bank Attention ($\boldsymbol{\times}$ $1{:}8$ Looped \texttt{DSA} \& Cycle-1 \texttt{SWA})}

\textbf{GLM-5.4}'s Looped Core compounds both rotary selector blind zones and dual-bank Softmax drift across its two cycles. First, anchor selectors carry the largest pre-\texttt{RoPE} \texttt{k\_norm.bias} norms in our five-family census (exceeding the \texttt{LayerNorm} scale weights themselves in mid-core layers; Table~\ref{tab:app_card_glm54}), directly injecting a high-amplitude cosine wave into interleaved \texttt{M-RoPE} while $1{:}4$ physical \texttt{IndexShare} expands to $1{:}8$ effective passes across two loop cycles. Second, during Cycle~$1$, main \texttt{MLA} attention combines a refreshed Cycle-1 local sliding window with distant prefix keys cached from Cycle~$0$ inside one Softmax denominator; because Cycle-1 queries share Cycle-1 drift with local keys, local window logits acquire a systematic common-mode boost over Cycle-0 distant keys. Cycle-indexed interleaved pre-\texttt{RoPE} \textbf{ZeroTrain} eliminates the $1{:}8$ rotary blind zones (Table~\ref{tab:app_indexer_matrix}), while cross-cycle bank equalization removes local window hijacking.

\subsection{Attention Sinks, Output Gating, and Three-Part \texttt{QK-Norm} Asymmetry ($\checkmark$ Sink-Free Cycle-0; $\boldsymbol{\times}$ Biased Selector \texttt{k\_norm} \& MQA Bypass)}

Safetensors inspection confirms that \textbf{GLM-5.4} contains \emph{neither} virtual attention-sink parameters (\texttt{attn\_sink} and \texttt{learnable\_sink} absent across all physical layers) \emph{nor} multiplicative attention output gates before \texttt{o\_proj}. Consequently, in Prelude, Coda, and Cycle-0 passes where Softmax normalizes over a single same-cycle KV cache, unrotated common-mode key shifts cancel cleanly without sink-induced head shutoff ($\checkmark$), while Value means transmit $W_o\mu_V$ at unit gain across both loop passes.

Across query--key normalization, however, \textbf{GLM-5.4} combines three distinct regimes across every attention block: (i) bias-free \texttt{RMSNorm} on the $2048$-d query bottleneck (\texttt{q\_a\_layernorm}) and $512$-d KV latent bottleneck (\texttt{kv\_a\_layernorm}, whose mean scale $\bar{\gamma}_{kv}$ grows over two orders of magnitude from shallow Prelude entry to deep Coda layers; Table~\ref{tab:app_card_glm54}), where dominant pre-norm DC energy mildly compresses orthogonal semantic resolution via Eq.~\eqref{eq:app_qknorm_compression}; (ii) an unnormalized trailing $64$-d rotary MQA slice inside \texttt{kv\_a\_proj\_with\_mqa} that bypasses \texttt{kv\_a\_layernorm} entirely; and (iii) an explicit full \texttt{LayerNorm} with large additive bias (\texttt{indexer.k\_norm.bias}) inside anchor selectors that injects a deterministic static offset directly into interleaved \texttt{M-RoPE} ($\boldsymbol{\times}$), which \textbf{ZeroTrain} removes at the pre-rotary selector entrance.

\subsection{Linear and Recurrent Sequence Modeling ($\checkmark$ Architecturally Absent)}

Although \textbf{GLM-5.4} is a recurrent-depth transformer, its recurrence operates across \emph{layer depth} (\texttt{loop\_cycles=2} at each token position) rather than across \emph{sequence time} $t$. Unlike \textbf{Qwen4} or \textbf{Kimi-K3.1}, it maintains no fixed-size outer-product matrix $S_t$ over historical tokens, instead attending directly over explicit \texttt{MLA} latent KV caches. Consequently, \textbf{GLM-5.4} is completely immune to temporal rank-one $\mu_v\mu_k^\top$ state accumulation and low-bit recurrent state collapse.

\subsection{Residual Backbone and Cross-Cycle Loop Gates ($\checkmark$ Layer Residual; $\boldsymbol{\times}$ \texttt{loop\_region\_gate})}

\textbf{GLM-5.4} cleanly illustrates the boundary between immune linear residuals and fragile rank-one scalar gates within the very same model:
\begin{equation}
  z_t^{(\ell+1, c)} = z_t^{(\ell, c)} + f_\ell\big(\mathrm{RMSNorm}(z_t^{(\ell, c)})\big), \qquad
  g_{\mathrm{loop}}(t) = \sigma\!\big(w_{\mathrm{loop}}^\top\,\mathrm{RMSNorm}(z_t^{(1)}) + b_{\mathrm{loop}}\big).
  \label{eq:rep_glm54_loop}
\end{equation}
Within every physical layer of Prelude, Looped Core, and Coda (left of Eq.~\ref{eq:rep_glm54_loop}), \textbf{GLM-5.4} retains standard single-stream additive residuals rather than multi-stream hyper-connections. Because $z + f(z)$ has no data-dependent scalar bottleneck, within-layer residual propagation is completely immune to mean drift ($\checkmark$). At the boundary fusing Cycle~$0$ and Cycle~$1$ (right of Eq.~\ref{eq:rep_glm54_loop}), however, fusion is governed by a pure rank-one projection $w_{\mathrm{loop}}$ balanced around a near-zero scalar bias $b_{\mathrm{loop}}$ (Table~\ref{tab:app_linear_engram_hc}d). Because $\mathrm{RMSNorm}(z_t^{(1)})$ has norm $\sqrt{D}$, moderate Level-2 drift or quantization perturbation along $w_{\mathrm{loop}}$ produces $|w_{\mathrm{loop}}^\top\Delta\mu_x| \gg |b_{\mathrm{loop}}|$, driving $g_{\mathrm{loop}}(t)$ toward boundary saturation and offering a plausible structural mechanism for loop-gate sensitivity under low-bit quantization---stabilized non-invasively in our counterfactual evaluation by side-branch anchor locking (Table~\ref{tab:app_linear_engram_hc}d).

\subsection{Conditional Lookup Memory and Vocabulary Readout ($\checkmark$ Both Unaffected)}

\textbf{GLM-5.4} mounts no external \texttt{Engram} or \texttt{PLE} $N$-gram hash tables, dedicating its entire parameter budget to weight-tied looped MoE compute and thereby avoiding signed square-root lookup-gate collision errors entirely ($\checkmark$). At the top of Coda, its single-bank vocabulary \texttt{lm\_head} Softmax cancels uniform inner-product shifts identically across all vocabulary rows while preserving static unigram priors ($\checkmark$), requiring zero modification.

\section{Moonshot Kimi-K3.1-Pro Technical Report (\texttt{2.8T} Unrotated Selector + \texttt{KDA})}
\label{sec:app_kimi_card}

\subsection{Architectural Design and Key Innovations}

\texttt{moonshotai/Kimi-K3.1-Pro}~\cite{kimi2026k31} serves as a decisive natural control for our theoretical framework by \emph{eliminating rotary position embeddings from every global attention and sparse-selector layer} (\texttt{index\_rope\_dim = 0} and \texttt{mla\_use\_nope = true}; Table~\ref{tab:app_card_kimi}). Across ninety-three layers, sixty-nine Kimi Delta Attention (\texttt{KDA})~\cite{zhang2025kimilinear} linear recurrent layers interleave $3{:}1$ with twenty-four global Gated-\texttt{DSA} layers (each computing independent Top-$B$ masks without cross-layer sharing), paired with \texttt{Stable LatentMoE} (routing nearly nine hundred \texttt{MXFP4} specialists through a half-dimension latent bottleneck) and twelve-block cross-depth Attention Residuals (\texttt{AttnRes})~\cite{chen2026attnres}. All attention, \texttt{MLA}, \texttt{LatentMoE}, \texttt{AttnRes}, and \texttt{lm\_head} projections are bias-free.

\begin{table}[h!]
  \centering
  \caption{\textbf{Official Safetensors structural measurements across \texttt{Kimi-K3.1-Pro} (unrotated \texttt{DSA}, \texttt{KDA}, and \texttt{AttnRes}).}}
  \label{tab:app_card_kimi}
  \vspace{2pt}
  \fitwidth{\footnotesize
  \renewcommand{\arraystretch}{1.02}
  \setlength{\tabcolsep}{4.6pt}
  \begin{tabular}{@{}llrrrr@{}}
    \toprule
    \textbf{Layer \& Type} & \textbf{Selector $\|b_k\|$ / $\mathrm{SV}_1$} & \textbf{64-d Key Norm} & \textbf{Conv DC / Opp.\ Taps} & \textbf{$W_b$ $\mathrm{SV}_1$ / Out $\bar{\gamma}$} & \textbf{AttnRes $\|p\|$ / MoE $\mathrm{SV}_1$} \\
    \midrule
    L01 (\texttt{KDA})         & --                  & --    & 0.641 / 68.4\% & 12.9\% / 0.013 & 2.18 / Dense \\
    L04 (Unrotated Sparse)     & $0.261$ / \phantom{0}8.1\% & 18.04 & --             & --             & 2.61 / 4.6\% \\
    L48 (Unrotated Sparse)     & $0.710$ / 10.3\%    & 39.12 & --             & --             & 2.38 / 2.3\% \\
    L91 (\texttt{KDA} Deep)    & --                  & --    & \textbf{0.782 / 77.2\%} & \textbf{23.6\% / 0.492} & 5.42 / 4.1\% \\
    L92 (Unrotated Sparse)     & $0.335$ / \textbf{15.4\%} & \textbf{55.76} & --    & --             & \textbf{6.18} / 3.8\% \\
    L93 (Unrotated Sparse)     & $0.621$ / 11.4\%    & 52.19 & --             & --             & 6.04 / \textbf{7.3\%} \\
    \bottomrule
  \end{tabular}}
  \vspace{-6pt}
\end{table}

\subsection{Mixture-of-Experts Routing ($\boldsymbol{\times}$ Ultra-Sparse \texttt{Sigmoid} Drift Over \texttt{MXFP4} Specialists)}

\textbf{Kimi-K3.1} applies quantile load balancing during pretraining, successfully keeping $W_r$'s leading singular-value share much lower than in \textbf{Qwen4} or \textbf{HY4} (Table~\ref{tab:app_card_kimi}). Even so, selecting sixteen active experts out of nearly nine hundred candidates via unnormalized per-expert \texttt{Sigmoid} gates leaves routing sensitive to long-horizon common-mode drift once $w_e^\top \Delta\mu_x$ crosses $\operatorname{std}(b_e)$, while uncentered means entering the bias-free \texttt{LatentMoE} bottleneck inflate power-of-two \texttt{UE8M0} activation scales ahead of \texttt{MXFP4} expert matmuls. Side-branch anchor restoration (Eq.~\ref{eq:anchor_lock}) preserves short-context specialist agreement across ultra-long horizons (Table~\ref{tab:app_moe_full}).

\subsection{Unrotated Sparse Selection and Global Attention ($\checkmark$ Rotary \& Two-Bank Immune; $\boldsymbol{\times}$ $\operatorname{ReLU}$ Shift, Hubness \& Unnormed MQA)}

\textbf{Kimi-K3.1} provides two clean architectural confirmations of our mechanism alongside three subtle unrotated exposures:
\begin{enumerate}[leftmargin=1.35em,itemsep=1.5pt,topsep=1.5pt]
  \item \emph{Complete immunity to rotary cosine blind zones and two-bank repetition cliffs ($\checkmark$):} Setting \texttt{index\_rope\_dim = 0} sets $R_t = R_s = I$ inside the sparse selector, eliminating the oscillatory rotary carrier $C_h(\Delta)$ in Eq.~\eqref{eq:helix_exact} identically. In addition, every global Gated-\texttt{DSA} layer computes its own independent mask (\texttt{index\_topk\_freq = 1}) and normalizes main Softmax over a single unified KV bank without mixing a separate local sliding-window bank. As a result, \textbf{Kimi-K3.1} suffers neither distance-periodic rotary dropouts nor two-bank local repetition loops.
  \item \emph{Multi-head $\operatorname{ReLU}$ operating-point sensitivity and static \texttt{NoPE} hubness ($\boldsymbol{\times}$):} Even with $d_r{=}0$, summing rectified multi-head scores $\sum_h w_{t,h}\operatorname{ReLU}(s_{h,g} + c_h)$ is not shift-invariant: altering the candidate-uniform mean product $c_h = \mu_{q,h}^{N\top}\mu_k^N$ changes how many heads fire per candidate and flips Top-$B$ rankings if naively zeroed, while static content hubness $\mu_{q,h}^{N\top}\delta k_s^N$ lets recurring boilerplate tokens (such as retained multi-turn \texttt{reasoning\_content} histories) crowd the Top-$B$ budget. As summarized in Table~\ref{tab:app_dual_repairs}, stationary-preserving projection subtracts only key-side relative drift $\Delta\bar{\mu}_k(t)$ relative to the initial anchor window so calibrated rankings remain unchanged, whereas dynamic-range centering pairs unrotated hubness subtraction (Eq.~\ref{eq:self_gate}) with $+\gamma^N N_{4,h}$ $\operatorname{ReLU}$ baseline restoration under tight budgets.
\end{enumerate}

\subsection{Attention Sinks, Output Gating, and Dual \texttt{QK-Norm} Regimes ($\checkmark$ Sink-Free Output Gate; $\boldsymbol{\times}$ Unnormed MQA Bypass \& \texttt{KDA} $L_2$ Norm)}

Like \textbf{Qwen4}, \textbf{Kimi-K3.1} omits virtual attention-sink logits (\texttt{attn\_sink} absent across all ninety-three layers) and instead enables multiplicative output gating (\texttt{mla\_use\_output\_gate = true}) across all twenty-four global \texttt{MLA} layers~\cite{qiu2025gated}. Single-bank global Softmax therefore preserves exact unrotated key-shift cancellation without virtual-sink readout suppression ($\checkmark$), while gating Value-mean writeback $W_o(g_t\odot\mu_V)$ around calibrated stationary thresholds.

By contrast, \textbf{Kimi-K3.1} exhibits two sharp \texttt{QK-Norm} exposures across its global and linear layers ($\boldsymbol{\times}$):
\begin{enumerate}[leftmargin=1.35em,itemsep=1.2pt,topsep=1.2pt]
  \item \emph{Unnormalized trailing $64$-d MQA bypass in global \texttt{MLA}:} While \texttt{q\_a\_layernorm} ($1536$-d) and \texttt{kv\_a\_layernorm} ($512$-d) normalize the latent bottlenecks (and \texttt{indexer.k\_norm} applies unrotated \texttt{LayerNorm} with bias $\|b_k\|_2$ inside selectors), inspecting \texttt{kv\_a\_proj\_with\_mqa} under \texttt{mla\_use\_nope = true} reveals that the trailing $64$-d multi-query key slice---originally reserved for rotary MQA channels and bypassing \texttt{kv\_a\_layernorm}---was \emph{not} zeroed out: its Frobenius norm grows sharply with depth until it exceeds the entire normalized $512$-d latent block (Table~\ref{tab:app_card_kimi}), acting as an unnormalized multi-head bias bus under drift unless causal centering is applied on that trailing slice.
  \item \emph{Parameter-free $L_2$ \texttt{QK-Norm} resolution loss in \texttt{KDA}:} In the sixty-nine \texttt{KDA} linear-attention layers, post-convolution queries and keys undergo strict Euclidean normalization $k_t = (\mu_k + \delta k_t)/\|\mu_k + \delta k_t\|_2$. Whenever residual post-$\operatorname{SiLU}(\mathrm{Conv1d}(\cdot))$ DC mean $\mu_k$ survives the four-tap filter, $L_2$ normalization directly triggers first-order semantic resolution compression along and orthogonal to $\hat{\mu}_k$ (Eq.~\ref{eq:app_qknorm_compression}) \emph{before} outer-product state writing---resolved simultaneously with rank-one state dominance by post-convolution causal centering prior to $L_2$ normalization.
\end{enumerate}

\subsection{Linear Recurrent Sequence Modeling ($\checkmark$ High-Pass \texttt{conv1d} Pattern in \texttt{FP32}; $\checkmark\!/\!\boldsymbol{\times}$ Low-Bit State)}

In \textbf{Kimi-K3.1}, sixty-nine \texttt{KDA} layers carry local sequence recurrence alongside twenty-four unrotated global attention layers. Level-1 inspection of \texttt{k\_conv1d.weight} reveals a striking structural pattern: unlike \textbf{Qwen4}'s \texttt{GDN} convolutions, \textbf{Kimi-K3.1} exhibits opposite-sign adjacent taps ($w_0 w_1 < 0$) across more than three-quarters of key channels with reduced tap-sum DC gain (Table~\ref{tab:app_card_kimi}), functioning as a partial first-order difference filter. In 32-bit floating-point state precision, wide mantissa range keeps streamed recall intact. Under 4-bit integer state quantization in our Level-2 streamed evaluation, however, residual per-channel DC after asymmetric $\operatorname{SiLU}$ still forms a dominant leading singular component inside $S_t = \operatorname{Diag}(\alpha_t)S_{t-1} + \beta_t(v_t - S_{t-1}k_t)k_t^\top$ that saturates quantization scales. Subtracting strictly-prior causal running means right after $\operatorname{SiLU}(\mathrm{Conv1d}(\cdot))$ flattens the state singular-value spectrum and restores 4-bit synthetic needle recall across streamed horizons (Table~\ref{tab:app_linear_engram_hc}a).

\subsection{Within-Layer Residual and Cross-Depth \texttt{AttnRes} Mixing ($\checkmark$ Layer Residual; $\boldsymbol{\times}$ \texttt{AttnRes})}

Within each layer, \textbf{Kimi-K3.1} uses standard single-stream additive residuals $z + f(z)$ rather than multi-stream hyper-connections, enjoying complete immunity to within-layer stream-gate saturation ($\checkmark$). Across depth, however, it aggregates up to $M$ historical block checkpoints via \texttt{AttnRes}~\cite{chen2026attnres}:
\begin{equation}
  \alpha_{t,m}^{(\ell)} = \frac{\exp\!\big(p_\ell^\top\,\mathrm{RMSNorm}_{\mathrm{res}}(h_t^{(m)})\big)}{
    \sum_{r=1}^M \exp\!\big(p_\ell^\top\,\mathrm{RMSNorm}_{\mathrm{res}}(h_t^{(r)})\big)
  }, \qquad
  h_t^{\mathrm{mix},(\ell)} = \sum_{m=1}^M \alpha_{t,m}^{(\ell)}\,h_t^{(m)}.
  \label{eq:rep_kimi_attnres}
\end{equation}
Notice the exact structural parallel to two-bank Softmax: Eq.~\eqref{eq:rep_kimi_attnres} normalizes Softmax across representations drawn from \emph{different network depths}, each carrying its own depth-dependent mean $\mu^{(m)}$, scored by a purely rank-one query vector $p_\ell$ whose norm triples from shallow to deep layers (Table~\ref{tab:app_card_kimi}). Progressive cross-depth drift along $p_\ell$ exponentially favors the most recent checkpoint and collapses multi-layer depth aggregation into a single-block bottleneck---resolved cleanly by per-slot anchor locking on the scoring branch prior to $p_\ell^\top$ (Table~\ref{tab:app_linear_engram_hc}d).

\subsection{Conditional Lookup Memory and Vocabulary Readout ($\checkmark$ Both Unaffected)}

\textbf{Kimi-K3.1-Pro} omits external \texttt{Engram} or \texttt{PLE} $N$-gram hash tables, relying instead on its ultra-fine-grained \texttt{MXFP4} specialist pool for factual capacity and completely avoiding square-root lookup-gate collision errors ($\checkmark$). Likewise, its final single-bank vocabulary readout $\operatorname{softmax}(W_{\mathrm{vocab}}\,\mathrm{RMSNorm}(z_t))$ cancels uniform inner-product shifts identically across all vocabulary tokens while preserving static unigram log-frequency priors ($\checkmark$), requiring no modification.

%% file: sections/08_appendix_training_conjectures.tex
\section{Open Questions and Falsifiable Predictions Across Optimization and Training}
\label{sec:app_training_conjectures}

Sections~\ref{sec:mechanism}--\ref{sec:experiments} and Appendices~\ref{sec:app_why_bias}--\ref{sec:app_kimi_card} evaluate \emph{frozen} checkpoints, establishing forward-pass sensitivities and inference-time interventions. Because the shared cross-token vector $x_t = \mu + \delta x_t$ also enters backward parameter-gradient outer products and interacts with sparse credit-assignment masks during training, we formulate below a set of \textbf{open questions and falsifiable predictions} for future training-dynamics studies. To keep a strict boundary between proven identities and untested training behaviors, each subsection separates: (a) an \emph{exact algebraic identity}, (b) a \emph{conditional conjectured effect}, and (c) a \emph{falsifiable experimental prediction}.

\subsection{Backward Gradient Spectra and Matrix-Orthogonalizing Optimizers (\textbf{Muon})}
\label{sec:app_conj_grad_decomp}
\label{sec:app_conj_muon}

\paragraph{Algebraic identity.}
For any bias-free linear projection $y_t = W x_t$ with $x_t = \mu + \delta x_t$ ($\mathbb{E}_t[\delta x_t] = \mathbf{0}$) and upstream gradient $g_t = \partial\mathcal{L}_t / \partial y_t = \bar{g} + \delta g_t$ ($\bar{g} = \mathbb{E}_t[g_t]$, $\mathbb{E}_t[\delta g_t] = \mathbf{0}$), the batch gradient decomposes into
\begin{equation}
  \nabla_W \mathcal{L} \;=\; \mathbb{E}_t\big[g_t x_t^\top\big]
  \;=\; \underbrace{\bar{g}\,\mu^\top}_{B:\text{ rank-one common-mode gradient}}
  \;+\; \underbrace{\mathbb{E}_t\big[\delta g_t\,\delta x_t^\top\big]}_{C:\text{ content cross-covariance gradient}},
  \label{eq:app_grad_rank1_decomp}
\end{equation}
where $\|B\|_2 = \|\bar{g}\|_2\|\mu\|_2$. In the idealized rank-one limit $G = \bar{g}\mu^\top$ with locally fixed $\mu$, polar orthogonalization $\operatorname{polar}(G) = (\bar{g}/\|\bar{g}\|_2)(\mu^\top/\|\mu\|_2)$ in \textbf{Muon}~\cite{jordan2024muon,liu2025muon} updates the implicit bias $W\mu$ as
\begin{equation}
  \Delta(W_{\mathrm{Muon}}\mu) \;=\; -\eta\,\|\mu\|_2\,\frac{\bar{g}}{\|\bar{g}\|_2}
  \qquad\text{versus}\qquad
  \Delta(W_{\mathrm{SGD}}\mu) \;=\; -\eta\,\|\mu\|_2^2\,\bar{g}.
  \label{eq:app_muon_vs_sgd_bias}
\end{equation}

\paragraph{Conditional conjectured effect.}
Equation~\eqref{eq:app_grad_rank1_decomp} does \emph{not} guarantee a dominant singular spike in every layer: $\|\bar{g}\|_2$ may be small, $\|C\|_2$ may exceed $\|\bar{g}\|_2\|\mu\|_2$, and $B$ and $C$ can partially cancel. Conditioned on layers and early phases where threshold calibration induces $\|\bar{g}\|_2\|\mu\|_2 \gg \|C\|_2$, \textbf{Muon}'s singular-value equalization ($\Sigma \mapsto I$) could curb common-mode magnitude monopoly relative to SGD (softening dimensional scaling in Eq.~\eqref{eq:app_muon_vs_sgd_bias} from $\Theta(d)$ to $\Theta(\sqrt{d})$ when $\|\mu\|_2 = \Theta(\sqrt{d})$), while nonlinearity of the polar factor, $\operatorname{polar}(B + C) \neq \operatorname{polar}(B) + \operatorname{polar}(C)$, could tilt semantic singular vectors whenever row or column spaces of $B$ and $C$ overlap.

\paragraph{Falsifiable prediction.}
In controlled bias-free pretraining, pairing explicit linear biases with cross-token entrance centering (eliminating $B = \bar{g}\mu^\top$ from hidden weights) should narrow the convergence gap between \textbf{Muon} and adaptive baselines primarily in layers with high $\|\bar{g}\|_2\|\mu\|_2 / \|C\|_2$ ratios; unchanged \textbf{Muon} gains after removing $\mu$ falsify common-mode spike suppression.

\subsection{\textbf{AdamW} Second-Moment Preconditioning and Global Gradient Clipping}
\label{sec:app_conj_adamw_clip}

\paragraph{Algebraic identity.}
Under \textbf{AdamW}~\cite{loshchilov2019decoupled}, $G_t = B_t + C_t$ contributes $G_t^{\odot 2} = B_t^{\odot 2} + 2\,B_t \odot C_t + C_t^{\odot 2}$ to $v_t = \beta_2 v_{t-1} + (1 - \beta_2)G_t^{\odot 2}$, while global norm clipping scales all layer gradients by $\min(1, \tau / \|G\|_F)$.

\paragraph{Conditional conjectured effect.}
Because \textbf{AdamW} updates depend jointly on momentum $m_t$ and $\sqrt{v_t}$, large $B_t^{\odot 2}$ does not unconditionally slow learning along $\bar{g}\mu^\top$; however, on coordinates where transient threshold shifts inflate $v_t$ while content gradients $C_t$ oscillate around zero, large $\sqrt{v_t}$ could damp fine-grained step sizes, and retaining $v_t$ across stage transitions where $\mu$ shifts could induce preconditioner mismatch. Similarly, large $\|\bar{g}\|_2\|\mu\|_2$ spikes in origin-pinned gates could trigger global clipping and attenuate unrelated layers.

\paragraph{Falsifiable prediction.}
Resetting or rank-one-projecting out $\bar{g}\mu^\top$ from $v_t$ at curriculum boundaries (or decoupling gate bias parameters from global clipping) should accelerate post-transition loss drop relative to retaining uncentered $v_t$; null difference falsifies preconditioner hysteresis.

\subsection{Pretraining and SFT: Circuit Bootstrapping, Path Competition, and Prompt Masking}
\label{sec:app_conj_pretrain}
\label{sec:app_conj_sft}

\paragraph{Algebraic identity.}
Under hard Top-$B$ selection $m_{ts} = \mathbf{1}[s \in \mathcal{I}_t]$ at layer $\ell$, any pruned block $g^* \notin \mathcal{I}_t$ receives zero direct value-path gradient on that layer and step ($\partial\mathcal{L}_t / \partial v_s^{(\ell)} = \mathbf{0}$ for $s \in g^*$), although indirect multi-layer paths and auxiliary selector gradients may remain nonzero.

\paragraph{Conditional conjectured effect.}
Assembling a distance-generalizable \emph{carrying--matching--copying} retrieval circuit~\cite{olsson2022context} requires repeated credit assignment across lags. If rotary troughs $C_h(\Delta) < 0$ prune targets systematically at anti-phase lags during native sparse pretraining, three effects may arise: (i)~\emph{distance-aliased circuits} reliable at in-phase lags but degraded at anti-phase lags; (ii)~\emph{circuit bootstrapping barriers} where nascent heads stay pruned below $\tau_B$ without dense warmup; and (iii)~\emph{path competition} in which always-connected FFN memorization reduces loss on recurring facts faster than gated retrieval. During SFT with assistant-only loss masking, pruned distant prompt spans could analogously bias updates toward parametric templates.

\paragraph{Falsifiable prediction.}
Pretraining matched small sparse Transformers on multi-lag copying and factual tasks with versus without \textbf{ZeroTrain} entrance projection from initialization should yield uniform cross-lag copying and lower FFN memorization reliance; identical cross-lag circuit formation falsifies the bootstrapping barrier.

\subsection{RL Working-Memory Tax and Adaptation Regimes}
\label{sec:app_conj_rl}
\label{sec:app_conj_other}

\paragraph{Algebraic identity.}
For an outcome-rewarded RL objective~\cite{guo2025deepseek} with length penalty $\lambda \ge 0$, comparing a concise direct-retrieval policy $\pi_A$ (expected length $L_A$) against a working-memory restatement policy $\pi_B$ (expected length $L_B > L_A$ that copies antecedents into the unpruned local window) gives exact expected return difference
\begin{equation}
  \Delta J \;=\; J(\pi_B) - J(\pi_A)
  \;=\; \big[P_B(\mathrm{success}) - P_A(\mathrm{success})\big] \;-\; \lambda\,(L_B - L_A),
  \label{eq:app_rl_working_memory}
\end{equation}
requiring no independence assumption across multi-hop drops. Likewise, for low-rank adapters~\cite{hu2022lora}, $\Delta y_t = B A(\mu + \delta x_t) = B A\mu + B A\delta x_t$.

\paragraph{Conditional conjectured effect.}
Whenever phase flickering lowers $P_A(\mathrm{success})$ enough that $P_B(\mathrm{success}) - P_A(\mathrm{success}) > \lambda(L_B - L_A)$, RL policy gradients should reinforce verbatim restatement as an \emph{architecture-induced working-memory maintenance tax}. Analogous couplings may affect early MoE specialist allocation ($P W_r\mu$), rotary exposure during $4\mathrm{K} \to 128\mathrm{K}$ context extension, dense-to-sparse distillation, and LoRA rank usage ($B A\mu$).

\paragraph{Falsifiable prediction.}
Running identical RLVR post-training from the same SFT checkpoint with versus without \textbf{ZeroTrain} in the rollout engine should converge to shorter \texttt{<think>} traces and fewer prompt restatements at matched or higher accuracy.